\documentclass[twocolumn,3p,times]{elsarticle}

\usepackage[utf8]{inputenc}
\usepackage[T1]{fontenc}
\usepackage{natbib}\let\cite\citep
\usepackage{amsmath,amssymb,amsthm,mathtools,bm}
\usepackage{graphicx}
\usepackage{booktabs,multirow,array}
\usepackage{tabularx,makecell}
\usepackage[ruled,vlined,linesnumbered]{algorithm2e}
\usepackage{xcolor}
\usepackage{enumitem}
\usepackage{tikz}
\usetikzlibrary{arrows.meta,positioning,calc,decorations.pathreplacing,patterns}
\tikzset{evenfill/.style={fill=orange!30, postaction={pattern=north east lines, pattern color=orange!50!black!35}},
  cplfill/.style={fill=violet!14, postaction={pattern=dots, pattern color=violet!45}}}
\usepackage{hyperref}
\usepackage{url}
\usepackage{xurl}
\usepackage{cleveref}
\crefname{appendix}{}{} % appendix labels use \label[appendix]{...}
\crefformat{appendix}{#2#1#3}\Crefformat{appendix}{#2#1#3}
\crefmultiformat{appendix}{#2#1#3}{ and~#2#1#3}{, #2#1#3}{ and~#2#1#3}
\Crefmultiformat{appendix}{#2#1#3}{ and~#2#1#3}{, #2#1#3}{ and~#2#1#3}
\crefname{equation}{Eq.}{Eqs.}\Crefname{equation}{Eq.}{Eqs.}
\crefname{algocf}{Algorithm}{Algorithms}\Crefname{algocf}{Algorithm}{Algorithms}
\crefname{assumption}{Assumption}{Assumptions}\Crefname{assumption}{Assumption}{Assumptions}
\crefname{example}{Example}{Examples}\Crefname{example}{Example}{Examples}
\crefname{remark}{Remark}{Remarks}\Crefname{remark}{Remark}{Remarks}

\usepackage{titlesec} % heading spacing
\titleformat{\paragraph}[runin]{\normalfont\bfseries}{\theparagraph}{1em}{}
\setlist{noitemsep, topsep=0pt, partopsep=0pt, parsep=0pt, left=15pt}
\titlespacing*{\section}{0pt}{1.5ex plus 1ex minus .2ex}{1.5ex plus .2ex}
\titlespacing*{\subsection}{0pt}{1.5ex plus 1ex minus .2ex}{1.5ex plus .2ex}
\titlespacing*{\subsubsection}{0pt}{1.5ex plus 1ex minus .2ex}{1.5ex plus .2ex}

\newtheorem{theorem}{Theorem}
\newtheorem{proposition}{Proposition}

\newtheorem{corollary}{Corollary}
\theoremstyle{definition}
\newtheorem{definition}{Definition}

\newtheorem{example}{Example}
\theoremstyle{remark}
\newtheorem{remark}{Remark}

\newcommand{\R}{\mathbb{R}}
\newcommand{\E}{\mathbb{E}}
\newcommand{\F}{\mathcal{F}}
\newcommand{\Ecal}{\mathcal{E}}
\newcommand{\kron}{\otimes}
\newcommand{\fro}[1]{\left\|#1\right\|_F}
\newcommand{\nrm}[1]{\left\|#1\right\|_2}
\DeclareMathOperator{\rank}{rank}
\DeclareMathOperator{\tr}{tr}
\DeclareMathOperator{\vect}{vec}
\DeclareMathOperator*{\argmin}{arg\,min}

\title{Expressivity of Lightweight Decompose-and-Share Time-Series Forecasters: From Error Analysis to Kronecker Lifting}

\journal{Applied Soft Computing}

\begin{document}

\begin{frontmatter}

\author[aff1,aff2]{Hoang-Thang Ta\corref{cor1}}
\ead{thangth@uit.edu.vn}
\cortext[cor1]{Corresponding author.}

\address[aff1]{University of Information Technology, Ho Chi Minh City, Vietnam}
\address[aff2]{Vietnam National University Ho Chi Minh City, Ho Chi Minh City, Vietnam}

\begin{abstract}
Decompose-and-share forecasters such as SparseTSF and SWIFT split the look-back window into components, forecast each with one shared linear predictor, and recombine them. This paper asks whether their accuracy depends on the decomposition or on how components exchange information. All such linear models share one structured matrix form, which shows that changing the decomposition does not increase expressivity: a transform followed by its inverse, such as the DCT or SWIFT's Haar wavelet, gives the SparseTSF class. The approximation error splits into two parts: cross-phase leakage, the information from other phases that a shared predictor cannot use, and phase dispersion, the cost of sharing. $K$ Kronecker terms remove a known share of the leakage. We propose the Kronecker-lifted shared forecaster (KL-SF), which keeps one shared predictor and learns to combine phases, with variants matched to the budgets of SparseTSF and SWIFT-Linear. On seven benchmarks, leakage dominates dispersion. Fitted by least squares, KL-SF beats the linear cores and SWIFT-Linear in almost all settings. Trained end-to-end, it improves on the SparseTSF and SWIFT cores, is on par with SparseTSF at equal size, matches SWIFT-Linear on three of six datasets, and trails it slightly on the rest. It clearly beats DLinear, matches CycleNet with several times fewer parameters, and trails FITS, mainly on Weather. Gains are largest where leakage is high and at short horizons, and come mostly from a small coupling that links all phases. At a larger budget, several Kronecker terms work better than a single term with a full coupling matrix.
\end{abstract}

%%Graphical abstract (encouraged by Applied Soft Computing)
%\begin{graphicalabstract}
%\includegraphics{grabs}
%\end{graphicalabstract}

%\begin{highlights}
%\item Decompose-and-share forecasters are written as one structured matrix form.
%\item A transform followed by its exact inverse adds no expressivity to the model.
%\item Cross-phase leakage, not parameter sharing, causes most approximation error.
%\item KL-SF adds a small learnable coupling between phases to one shared predictor.
%\item KL-SF matches larger lightweight forecasters with fewer parameters and latency.
%\end{highlights}

\begin{keyword}
Time-series forecasting \sep Lightweight models \sep Parameter sharing \sep Model expressivity \sep Kronecker product
\end{keyword}

\end{frontmatter}

% ============================
\section{Introduction}
% ============================
Long-term time-series forecasting (LTSF) under tight memory and compute budgets requires models with very few parameters. SparseTSF~\citep{lin2024sparsetsf} reaches this regime by splitting the look-back window into period-aligned subsequences and forecasting all of them with one shared linear predictor, which needs fewer than $10^3$ parameters. SWIFT~\citep{xie2025swift} keeps the shared predictor but replaces the periodic split with a Haar wavelet transform and a cross-band convolution. Both follow the same template: decompose the window, apply one shared predictor to every component, and recombine. We call such models decompose-and-share forecasters. They differ mainly in the decomposition, which is where most design effort in this family goes.

It is unclear whether the decomposition is what drives accuracy. Two other explanations are possible. A decompose-and-share forecaster may be limited by the cost of forcing one predictor on all components, which matters when the components follow different dynamics. It may also be limited by how little information passes between components, since a shared predictor sees each component in isolation and cannot combine them. Published results cannot separate these explanations, because the methods also differ in normalization, nonlinearities, and training procedures. This paper therefore asks how decomposition transforms affect the expressivity and approximation accuracy of decompose-and-share forecasters, and whether cross-component interactions can improve forecasting while preserving parameter efficiency.

To answer this question, we focus on decompose-and-share forecasters that act linearly on the mean-removed window, including the bias-free linear versions of SparseTSF and SWIFT. All such models share one structured matrix form, so their model classes can be compared exactly, independently of training. This comparison shows that changing the decomposition alone does not increase expressivity. Splitting the approximation error into cross-phase leakage and phase dispersion separates the cost of restricted interaction from the cost of sharing. The Kronecker structure of the problem then shows how much of the leakage $K$ coupled terms can remove. From this analysis, we derive a Kronecker-lifted shared forecaster (KL-SF) that keeps one shared predictor and adds learnable cross-phase coupling, with variants matched to the parameter budgets of SparseTSF and SWIFT-Linear.

On seven benchmarks (ETTh1, ETTh2, ETTm1, ETTm2, Weather, Electricity, and Traffic), we test the claim that these forecasters are limited by restricted interaction between components rather than by parameter sharing. On all of them, leakage is far larger than dispersion, and a small coupling between phases improves on the SparseTSF and SWIFT cores. Our main contributions are:
\begin{enumerate}
\item \textbf{Unified framework:} we write decompose-and-share forecasters as one structured matrix form and show that a decomposition followed by its exact inverse adds no expressivity; in particular, the linear core of SWIFT is exactly the SparseTSF core with period $2$.
\item \textbf{Error analysis:} we split the approximation error of a shared predictor into cross-phase leakage, which no shared predictor can remove, and phase dispersion, the only cost of sharing. Both terms can be measured on a fitted dense forecaster, which shows whether a budget should go to the coupling or to the predictor. Using the Kronecker rearrangement of Van Loan and Pitsianis~\cite{vanloan1993kron}, we give the leakage that $K$ coupled terms can remove, and we characterize the cost of sharing under correlated inputs.
\item \textbf{Kronecker-lifted shared forecasters:} guided by this analysis, we propose KL-SF, which keeps one shared predictor and learns how phases interact, with variants matched to the budgets of SparseTSF and SWIFT-Linear, trainable by alternating least squares or end-to-end.
\item \textbf{Controlled evaluation:} a two-track protocol that separates the decompose--share--synthesize structure from convolutions, normalization, and training settings, applied on seven benchmarks against SparseTSF, SWIFT, and other popular lightweight forecasters.
\end{enumerate}

The rest of the paper is organized as follows. \Cref{sec:related} reviews lightweight forecasters, filter banks, and periodic and matrix-valued time-series models, and positions our work among them. \Cref{sec:framework} introduces the decompose--share--synthesize framework, fixes the notation, and expresses SparseTSF and SWIFT in it. \Cref{sec:theory} develops the analysis: it shows which transforms do and do not increase expressivity, decomposes the approximation error into leakage and dispersion, and characterizes the cost of sharing under correlated inputs. \Cref{sec:method} turns this analysis into the Kronecker-lifted shared forecaster and describes how it is fitted. \Cref{sec:exp} verifies the theory on synthetic data, evaluates all models on seven benchmarks under two protocols and two tracks, and compares KL-SF with other lightweight forecasters in accuracy and cost. \Cref{sec:discussion} discusses the findings and their limitations, and \Cref{sec:conclusion} concludes. \Cref{app:notation} lists the notation, \Cref{app:proofs} gives the proofs, \Cref{app:extparam} the extensions and parameter counts, \Cref{app:als} the details of the least-squares fitting, and \Cref{app:expdetails} further experimental details.

% ============================
\section{Related Work}\label{sec:related}
% ============================

\paragraph{Lightweight forecasters.} Linear models such as DLinear~\citep{zeng2023dlinear}, RLinear~\citep{li2023rlinear}, and FITS~\citep{xu2024fits} rival Transformer forecasters~\citep{zhou2021informer,wu2021autoformer,zhou2022fedformer,nie2023patchtst,liu2024itransformer} and other deep models~\citep{oreshkin2020nbeats,wu2023timesnet} with far fewer parameters. Toner and Darlow~\citep{toner2024analysis} show that several of these linear variants are functionally equivalent to unconstrained linear regression, whose closed-form solution often forecasts better than the trained models. The present analysis compares model classes in the same way, but for decompose-and-share forecasters, whose shared predictor restricts the class. DLinear, FITS, and CycleNet~\citep{lin2024cyclenet} apply a linear map or a shallow MLP to the whole window or its spectrum rather than one predictor shared across components, so they fall outside the class studied here. We compare them empirically in \Cref{sec:sota}. MixLinear~\citep{ma2024mixlinear} combines a segment-wise linear pathway close to SparseTSF with a low-rank spectral filter of the whole window, and TimeBase~\citep{huang2025timebase} forecasts segments from a few learned basis components; neither is compared. SparseTSF~\citep{lin2024sparsetsf,lin2026sparsetsf} splits the window into period-aligned subsequences and SWIFT-Linear~\citep{xie2025swift} into Haar wavelet bands; each adds a convolution before its shared linear predictor. Two recent models also extend the periodic split of SparseTSF with interaction. UltraSTF~\citep{yeh2025ultrastf} notes that SparseTSF misses dependencies within a period and adds an attention-based shape bank. PhaseFormer~\citep{niu2026phaseformer} applies one shared predictor to all phases and lets the phases interact through a small routing module based on cross-attention, with about $10^3$ parameters. PhaseFormer is the closest to KL-SF in design, but its interaction is nonlinear and motivated empirically, whereas the coupling of KL-SF is linear, follows from our analysis, and can be fitted by least squares. Our analysis also measures how much interaction a shared predictor misses, which explains why such additions help. We use SparseTSF and SWIFT-Linear as baselines because both are linear decompose-and-share forecasters with released code. They set the parameter budgets of our comparisons, and each is compared in two forms: the full released model, with its convolution, and its core without convolution (SparseTSF core and SWIFT core). Nonlinear decompose-and-share forecasters, such as SWIFT-MLP~\citep{xie2025swift}, FEATHer~\citep{lee2026feather}, and PhaseFormer, lie outside our theory. Among them we include only SWIFT-MLP, as a nonlinear reference, because it keeps the decomposition and training settings of SWIFT-Linear and thus isolates the effect of nonlinearity.

\paragraph{Filter banks and wavelets.} Analysis/synthesis filter banks with perfect reconstruction (PR) and their polyphase representation are classical~\citep{vaidyanathan1993multirate,strang1996wavelets}. A filter bank splits a signal into $M$ subbands and the synthesis bank recombines them; in polyphase form, both banks become $M\times M$ matrices of filters acting on the $M$ phases of the signal. A periodic rearrangement is the simplest case, the order-zero polyphase decomposition with identity polyphase matrix, and a one-level Haar transform is an order-zero decomposition with $M=2$. Filter banks have long been used to extract seasonal components for forecasting~\citep{li2002filterbank}, and recent neural forecasters use multi-level wavelets~\citep{murad2025wpmixer} or learnable lifting schemes~\citep{yu2024adawavenet} to obtain richer decompositions. These works treat the decomposition as the main design choice. Our analysis qualifies this view: with a shared predictor, an order-zero PR pair leaves the model class unchanged (\Cref{cor:matched}), and any gain must come from unmatched synthesis or from polyphase matrices with memory.

\paragraph{Periodic and matrix-valued time series.} Stacking the phases of a periodically correlated series gives a stationary multivariate process indexed by cycle~\citep{gladyshev1961periodically,pagano1978periodic}, and periodic autoregressions let the coefficients depend on the phase~\citep{pagano1978periodic}. Folding a series by period gives a matrix, with phases along one axis and cycles along the other, which links periodic series to matrix-valued time series. Matrix autoregression~\citep{chen2021mar} models such a series with two small coefficient matrices acting on its rows and columns, instead of one large matrix acting on the vectorized series. It can be estimated through a nearest-Kronecker-product projection~\citep{vanloan1993kron} or by iterative least squares. In our setting, one predictor per phase removes the cost of sharing but not the lack of interaction between phases. KL-SF has the bilinear form of matrix autoregression; our contribution is to derive this form from the analysis and to give its exact error for $K$ terms. The same bilinear form, applied at a seasonal lag, has also been used to model the residuals of deep traffic forecasters~\citep{zheng2025dr}.

% ============================
\section{The Decompose--Share--Synthesize Framework}\label{sec:framework}
% ============================
\Cref{tab:notation} in \Cref{app:notation} lists the symbols used throughout the paper.

\subsection{Mathematical preliminaries}\label{sec:prelim}
\paragraph{Kronecker product.} For $G\in\R^{m\times m'}$ and $W\in\R^{r\times n}$, $G\kron W\in\R^{mr\times m'n}$ is the block matrix whose $(i,j)$ block is $G_{ij}W$:
\begin{equation}\label{eq:kron-def}
\begin{gathered}
G\kron W=\begin{bmatrix}G_{11}W&\cdots&G_{1m'}W\\ \vdots&\ddots&\vdots\\ G_{m1}W&\cdots&G_{mm'}W\end{bmatrix},\\
I_M\kron W=\begin{bmatrix}W&&\\&\ddots&\\&&W\end{bmatrix}.
\end{gathered}
\end{equation}
Applying the same $W$ to each of $M$ components is exactly the block-diagonal matrix $I_M\kron W$. We use two standard facts~\citep{horn2013matrix}:
\begin{align}
&\text{(K1) mixed product:}\notag\\
&\qquad(G\kron W)(G'\kron W')=(GG')\kron(WW'), \label{eq:K1}\\
&\text{(K2) rank:}\notag\\
&\qquad\rank(G\kron W)=\rank(G)\,\rank(W), \label{eq:K2}
\end{align}
for conformable matrices, where $\nrm{\cdot}$ is the Euclidean norm of a vector and the spectral norm of a matrix, and $\fro{\cdot}$ is the Frobenius norm. (K1) moves mixing matrices through the shared predictor, and (K2) bounds the rank of the models studied here.

\paragraph{Frobenius norm as forecasting risk.} If the input has second moment $\Sigma_X=\E[XX^\top]$, then
\begin{equation}\label{eq:frorisk}
\begin{aligned}
\E\nrm{A^\star X-AX}^2&=\tr\big((A^\star-A)\Sigma_X(A^\star-A)^\top\big)\\
&=\fro{(A^\star-A)\Sigma_X^{1/2}}^2 .
\end{aligned}
\end{equation}
Hence $\fro{A^\star-A}^2$ is exactly the expected squared error for isotropic inputs ($\Sigma_X=I$). The analysis uses this distribution-free measure of capacity, except where correlated inputs are treated explicitly.

\paragraph{Orthogonal invariance and Eckart--Young.} If $Q_1,Q_2$ are orthogonal (in particular permutations), $\fro{Q_1BQ_2}=\fro{B}$, so a model can be analyzed in the coordinates where its structure is simplest. For a matrix $B$ with singular values $\sigma_1\ge\sigma_2\ge\dots$ and leading singular vectors $u_1,v_1$, $\min_{\rank C\le1}\fro{B-C}^2=\sum_{k\ge2}\sigma_k^2$, attained by $C=\sigma_1u_1v_1^\top$~\citep{eckart1936approximation}; this solves the Kronecker fitting problem of the analysis.

\subsection{The model class}\label{sec:dsf}
A linear forecaster is $\widehat Y=AX$ with $A\in\R^{H\times L}$, which has $HL$ free parameters when dense ($69{,}120$ for $L=720$, $H=96$). With window-mean removal, the linear versions of SparseTSF~\citep{lin2024sparsetsf} and SWIFT~\citep{xie2025swift}, including their convolutions, act on the mean-removed window as a matrix $A$. Their expressivity is the set of matrices $A$ they can produce (normalization is discussed in \Cref{rem:revin}). As in these models, the same forecaster is applied to every channel separately, so the analysis concerns the map from the window of one channel to its forecast; interactions between channels are outside its scope. The class below captures their common structure. It adapts the analysis--processing--synthesis scheme of filter banks~\citep{vaidyanathan1993multirate} in two ways: one predictor is shared by all components, and synthesis outputs the forecast horizon instead of reconstructing the input.

\begin{definition}[Decompose--Share--Synthesize, DSF]\label{def:dsf}
Fix the number of components $M$, the input size $n$ and the output size $r$ of each component. A DSF operator is
\begin{equation}\label{eq:dsf}
A \;=\; S\,(I_M\kron W)\,E,
\end{equation}
with $E\in\Ecal\subseteq\R^{Mn\times L}$, $W\in\R^{r\times n}$, and $S\in\mathcal S\subseteq\R^{H\times Mr}$. With $E=[E_1;\dots;E_M]$ and $S=[S_1,\dots,S_M]$, the input components are $Z_i=E_iX\in\R^n$, the same $W$ maps each of them to an output component $WZ_i\in\R^r$, and $\widehat Y=\sum_i S_iWZ_i$. The input and the output thus have the same number $M$ of components, and $Mr$ need not equal $H$. The model class is
\[
\begin{aligned}
\F(\Ecal,\mathcal S)=\{&S(I_M\kron W)E:\\
&E\in\Ecal,\ W\in\R^{r\times n},\ S\in\mathcal S\}.
\end{aligned}
\]
\end{definition}

Read from right to left, $E$ decomposes the window, $I_M\kron W$ applies one rule to every component, and $S$ recombines the component forecasts:
\begin{equation}\label{eq:dsf-blocks}
\begin{aligned}
\widehat Y&=\underbrace{\begin{bmatrix}S_1&\cdots&S_M\end{bmatrix}}_{\substack{S\\ \text{synthesize}}}
\underbrace{\begin{bmatrix}W&&\\&\ddots&\\&&W\end{bmatrix}}_{\substack{I_M\kron W\\ \text{share}}}
\underbrace{\begin{bmatrix}E_1\\ \vdots\\ E_M\end{bmatrix}}_{\substack{E\\ \text{decompose}}}\!X\\
&=\sum_{i=1}^{M}S_i\,W\,(E_iX).
\end{aligned}
\end{equation}
Sharing reduces the predictor cost from $Mnr$ to $nr$ parameters. Since $W$ acts on one component at a time, every interaction between components must be supplied by $E$ or $S$; this observation runs through the rest of the paper. All components have the same length, as a shared $W$ requires; decompositions whose bands have different lengths, such as multi-level wavelets, are not covered. In the square case $L=H$ and $n=r$, a perfect-reconstruction pair ($SE=I_{Mn}$ with $E$ square) gives $S=E^{-1}$, and \Cref{eq:dsf} becomes the similarity form $E^{-1}(I_M\kron W)E$. We keep $E$ and $S$ separate because forecasting maps are rectangular ($L\neq H$ in general) and because tying $S$ to $E^{-1}$ can remove every benefit of mixing, as shown below.

\subsection{Periodic rearrangement}\label{sec:phaseblock}
Write $X=(x_1,\dots,x_L)^\top$, and let $w$ divide $L$ and $H$, with $n=L/w$, $r=H/w$, and $M=w$. Phase $j$ of the window is $(x_j,x_{j+w},\dots,x_{j+(n-1)w})$, the values at the same position $j$ of each cycle. The input rearrangement $P_{\rm in}\in\{0,1\}^{L\times L}$ is the permutation matrix that stacks the $w$ input phases one after another:
\begin{equation}\label{eq:perm}
\begin{gathered}
(P_{\rm in})_{(j-1)n+b,\;j+(b-1)w}=1,\quad\text{all other entries }0,\\
j=1,\dots,w,\quad b=1,\dots,n,
\end{gathered}
\end{equation}
so that $(P_{\rm in}X)_{(j-1)n+b}=x_{j+(b-1)w}$. The output rearrangement $P_{\rm out}\in\{0,1\}^{H\times H}$ is defined in the same way on the horizon $Y=(x_{L+1},\dots,x_{L+H})^\top$, with $r$ in place of $n$. Both are permutations, so $P_{\rm in}^{-1}=P_{\rm in}^\top$ and $P_{\rm out}^{-1}=P_{\rm out}^\top$. In code, $P_{\rm in}X$ is the reshaping of $X$ into a $w\times n$ matrix used by SparseTSF, read row by row. Since $w$ divides $L$, the future value $x_{L+i}$ has the same cycle position as $x_i$, so input phase $j$ and output phase $j$ refer to the same position in the cycle. For any forecaster $A$, the phase-block form
\begin{equation}\label{eq:phaseblock}
\begin{gathered}
\widetilde A=P_{\rm out}AP_{\rm in}^\top,\\
(\widetilde A_{ij})_{ab}=A_{\,i+(a-1)w,\;j+(b-1)w},
\end{gathered}
\end{equation}
splits $A$ into a $w\times w$ grid of blocks $\widetilde A_{ij}\in\R^{r\times n}$, where block $\widetilde A_{ij}$ maps input phase $j$ to output phase $i$, and $a$ and $b$ index positions within the output and input phases. It only permutes the entries, so $\fro{\widetilde A}=\fro{A}$. Throughout, $A$ denotes any linear forecaster and $\widetilde A$ its phase-block form. The subscript $P$ (for periodic) marks the SparseTSF core, the DSF operator with $E=P_{\rm in}$ and $S=P_{\rm out}^\top$:
\begin{equation}\label{eq:sparsecore}
\begin{gathered}
A_P=P_{\rm out}^\top(I_w\kron W)P_{\rm in},\qquad \widetilde A_P=I_w\kron W,\\
\F_P^{(w)}=\{A_P:\ W\in\R^{r\times n}\}.
\end{gathered}
\end{equation}
We write $\F_P$ when $w$ is clear. In phase-block form every diagonal block of $A_P$ equals $W$ and every off-diagonal block is zero, so any forecaster $A$ can be compared with $A_P$ block by block.

\subsection{A running example}\label{sec:example}
Let $L=6$, $H=4$, $w=2$, so each phase has $n=3$ inputs and $r=2$ outputs, and there are $M=2$ phases. \Cref{fig:dsf-toy}a shows the SparseTSF core as the product $\widehat Y=S(I_2\kron W)EX$, with each factor drawn as a matrix and the vector it produces. The decomposition $E=P_{\rm in}$ is a $6\times6$ permutation that groups the window by phase, $EX=(x_1,x_3,x_5,x_2,x_4,x_6)^\top$, whose two halves are the odd phase $Z_1$ and the even phase $Z_2$. The sharing step $I_2\kron W$, with $W\in\R^{2\times3}$, applies the same $W$ to each half and gives $(WZ_1;WZ_2)=(\hat x_7,\hat x_9,\hat x_8,\hat x_{10})^\top$. The synthesis $S=P_{\rm out}^\top$ is a $4\times4$ permutation that puts these forecasts back in time order, $\widehat Y=(\hat x_7,\hat x_8,\hat x_9,\hat x_{10})^\top$. Multiplying the three factors gives the SparseTSF core matrix $A_P=S(I_2\kron W)E$ in time order,
\begin{equation}\label{eq:toy}
A_P=\begin{bmatrix}
w_{11}&0&w_{12}&0&w_{13}&0\\
0&w_{11}&0&w_{12}&0&w_{13}\\
w_{21}&0&w_{22}&0&w_{23}&0\\
0&w_{21}&0&w_{22}&0&w_{23}
\end{bmatrix}\quad\begin{matrix}\leftarrow \hat x_7\\ \leftarrow \hat x_8\\ \leftarrow \hat x_9\\ \leftarrow \hat x_{10}\end{matrix},
\end{equation}
shown on the left of \Cref{fig:dsf-toy}b. This matrix has two restrictions.
\begin{itemize}
\item First, half of its entries are zero, because every forecast uses only the values of its own phase: $\hat x_7$ and $\hat x_9$ never see $x_2,x_4,x_6$, and $\hat x_8$ and $\hat x_{10}$ never see $x_1,x_3,x_5$. For example, $\hat x_7$ cannot use the immediately preceding value $x_6$ (dashed cell). This is a restriction on cross-phase interaction.
\item Second, the two phases follow the same rule: rows $\hat x_7$ and $\hat x_8$ use the same weights $w_{11},w_{12},w_{13}$, and rows $\hat x_9$ and $\hat x_{10}$ use $w_{21},w_{22},w_{23}$. This is a restriction from sharing.
\end{itemize}
Reordering rows and columns by phase gives its phase-block form on the right of \Cref{fig:dsf-toy}b, $\widetilde A_P=P_{\rm out}A_PP_{\rm in}^\top=I_2\kron W$. The zeros of the first restriction now fill the two off-diagonal blocks, and the repeated weights of the second become two identical diagonal blocks. The analysis below measures the first restriction as leakage and the second as dispersion.

% Figure: running example (L=6, H=4, w=2). Generated by mkfig.py.
\begin{figure*}[!tp]
\centering
\begin{tikzpicture}[
  font=\small,
  cell/.style={draw=black!60, minimum size=5.2mm, inner sep=0pt, anchor=center},
  odd/.style={cell, fill=blue!18},
  even/.style={cell, evenfill},
  wbox/.style={draw=black!70, rounded corners=2pt, fill=green!12, minimum width=9mm, minimum height=8mm},
  mc/.style={draw=black!40, minimum size=6.2mm, inner sep=0pt, anchor=center, font=\scriptsize},
  wc/.style={mc, fill=green!12},
  zc/.style={mc, fill=white, text=black!45},
  arr/.style={-{Stealth[length=2mm]}, black!70},
  lab/.style={font=\footnotesize},
]
\node[lab] at (6.3,0.6) {$L=6,\ H=4,\ w=2$:\quad $n=L/w=3$ inputs and $r=H/w=2$ outputs per phase, $M=w=2$ phases};

\begin{scope}[xshift=0.75cm, yshift=-1.9cm]
\node[odd] (x1) at (0,1.300) {$x_1$};
\node[even] (x2) at (0,0.780) {$x_2$};
\node[odd] (x3) at (0,0.260) {$x_3$};
\node[even] (x4) at (0,-0.260) {$x_4$};
\node[odd] (x5) at (0,-0.780) {$x_5$};
\node[even] (x6) at (0,-1.300) {$x_6$};
\node[odd] (z1) at (3.85,1.300) {$x_1$};
\node[odd] (z2) at (3.85,0.780) {$x_3$};
\node[odd] (z3) at (3.85,0.260) {$x_5$};
\node[even] (z4) at (3.85,-0.260) {$x_2$};
\node[even] (z5) at (3.85,-0.780) {$x_4$};
\node[even] (z6) at (3.85,-1.300) {$x_6$};
\node[odd] (v1) at (7.55,0.780) {$\hat x_7$};
\node[odd] (v2) at (7.55,0.260) {$\hat x_9$};
\node[even] (v3) at (7.55,-0.260) {$\hat x_8$};
\node[even] (v4) at (7.55,-0.780) {$\hat x_{10}$};
\node[odd] (y1) at (11.1,0.780) {$\hat x_7$};
\node[even] (y2) at (11.1,0.260) {$\hat x_8$};
\node[odd] (y3) at (11.1,-0.260) {$\hat x_9$};
\node[even] (y4) at (11.1,-0.780) {$\hat x_{10}$};
\node[above=0.5mm of x1] {$X$};
\node[above=0.5mm of z1] {$EX$};
\node[above=0.5mm of v1] {$(I_2\kron W)EX$};
\node[above=0.5mm of y1] {$\widehat Y$};
\draw[decorate, decoration={brace, amplitude=3pt}] ($(z1.north east)+(0.06,-0.02)$) -- ($(z3.south east)+(0.06,0.02)$) node[midway, right=2pt, lab] {$Z_1$};
\draw[decorate, decoration={brace, amplitude=3pt}] ($(z4.north east)+(0.06,-0.02)$) -- ($(z6.south east)+(0.06,0.02)$) node[midway, right=2pt, lab] {$Z_2$};
\draw[decorate, decoration={brace, amplitude=3pt}] ($(v1.north east)+(0.06,-0.02)$) -- ($(v2.south east)+(0.06,0.02)$) node[midway, right=2pt, lab] {$WZ_1$};
\draw[decorate, decoration={brace, amplitude=3pt}] ($(v3.north east)+(0.06,-0.02)$) -- ($(v4.south east)+(0.06,0.02)$) node[midway, right=2pt, lab] {$WZ_2$};
\node[draw=black!40, fill=blue!18, draw=none, minimum size=0.26cm, inner sep=0pt, font=\tiny] at (1.300,0.650) {1};
\node[draw=black!40, fill=blue!18, draw=none, minimum size=0.26cm, inner sep=0pt, font=\tiny] at (1.820,0.390) {1};
\node[draw=black!40, fill=blue!18, draw=none, minimum size=0.26cm, inner sep=0pt, font=\tiny] at (2.340,0.130) {1};
\node[draw=black!40, evenfill, draw=none, minimum size=0.26cm, inner sep=0pt, font=\tiny] at (1.560,-0.130) {1};
\node[draw=black!40, evenfill, draw=none, minimum size=0.26cm, inner sep=0pt, font=\tiny] at (2.080,-0.390) {1};
\node[draw=black!40, evenfill, draw=none, minimum size=0.26cm, inner sep=0pt, font=\tiny] at (2.600,-0.650) {1};
\draw[black!15] (1.430,0.780) -- (1.430,-0.780);
\draw[black!15] (1.690,0.780) -- (1.690,-0.780);
\draw[black!15] (1.950,0.780) -- (1.950,-0.780);
\draw[black!15] (2.210,0.780) -- (2.210,-0.780);
\draw[black!15] (2.470,0.780) -- (2.470,-0.780);
\draw[black!15] (1.170,0.520) -- (2.730,0.520);
\draw[black!15] (1.170,0.260) -- (2.730,0.260);
\draw[black!15] (1.170,0.000) -- (2.730,0.000);
\draw[black!15] (1.170,-0.260) -- (2.730,-0.260);
\draw[black!15] (1.170,-0.520) -- (2.730,-0.520);
\draw[black!60] (1.170,0.780) rectangle (2.730,-0.780);
\coordinate (EW) at (1.170,0); \coordinate (EE) at (2.730,0);
\node[lab] at (1.95,1.230) {$E=P_{\rm in}$};
\node[lab, black!70] at (1.95,-1.030) {$6\times6$};
\node[lab] at (1.95,-1.380) {decompose};
\node[draw=black!40, fill=green!12, draw=none, minimum size=0.26cm, inner sep=0pt, font=\tiny] at (5.100,0.390) {};
\node[draw=black!40, fill=green!12, draw=none, minimum size=0.26cm, inner sep=0pt, font=\tiny] at (5.360,0.390) {};
\node[draw=black!40, fill=green!12, draw=none, minimum size=0.26cm, inner sep=0pt, font=\tiny] at (5.620,0.390) {};
\node[draw=black!40, fill=green!12, draw=none, minimum size=0.26cm, inner sep=0pt, font=\tiny] at (5.100,0.130) {};
\node[draw=black!40, fill=green!12, draw=none, minimum size=0.26cm, inner sep=0pt, font=\tiny] at (5.360,0.130) {};
\node[draw=black!40, fill=green!12, draw=none, minimum size=0.26cm, inner sep=0pt, font=\tiny] at (5.620,0.130) {};
\node[draw=black!40, fill=green!12, draw=none, minimum size=0.26cm, inner sep=0pt, font=\tiny] at (5.880,-0.130) {};
\node[draw=black!40, fill=green!12, draw=none, minimum size=0.26cm, inner sep=0pt, font=\tiny] at (6.140,-0.130) {};
\node[draw=black!40, fill=green!12, draw=none, minimum size=0.26cm, inner sep=0pt, font=\tiny] at (6.400,-0.130) {};
\node[draw=black!40, fill=green!12, draw=none, minimum size=0.26cm, inner sep=0pt, font=\tiny] at (5.880,-0.390) {};
\node[draw=black!40, fill=green!12, draw=none, minimum size=0.26cm, inner sep=0pt, font=\tiny] at (6.140,-0.390) {};
\node[draw=black!40, fill=green!12, draw=none, minimum size=0.26cm, inner sep=0pt, font=\tiny] at (6.400,-0.390) {};
\draw[black!15] (5.230,0.520) -- (5.230,-0.520);
\draw[black!15] (5.490,0.520) -- (5.490,-0.520);
\draw[black!15] (5.750,0.520) -- (5.750,-0.520);
\draw[black!15] (6.010,0.520) -- (6.010,-0.520);
\draw[black!15] (6.270,0.520) -- (6.270,-0.520);
\draw[black!15] (4.970,0.260) -- (6.530,0.260);
\draw[black!15] (4.970,0.000) -- (6.530,0.000);
\draw[black!15] (4.970,-0.260) -- (6.530,-0.260);
\draw[black!60] (4.970,0.520) rectangle (6.530,-0.520);
\coordinate (KW) at (4.970,0); \coordinate (KE) at (6.530,0);
\node[font=\scriptsize] at (5.360,0.260) {$W$};
\node[font=\scriptsize] at (6.140,-0.260) {$W$};
\draw[black!60] (5.75,0.520) -- (5.75,-0.520); \draw[black!60] (4.970,0) -- (6.530,0);
\node[lab] at (5.75,0.970) {$I_2\kron W$};
\node[lab, black!70] at (5.75,-0.770) {$4\times6$};
\node[lab] at (5.75,-1.120) {share};
\node[draw=black!40, fill=blue!18, draw=none, minimum size=0.26cm, inner sep=0pt, font=\tiny] at (9.010,0.390) {1};
\node[draw=black!40, evenfill, draw=none, minimum size=0.26cm, inner sep=0pt, font=\tiny] at (9.530,0.130) {1};
\node[draw=black!40, fill=blue!18, draw=none, minimum size=0.26cm, inner sep=0pt, font=\tiny] at (9.270,-0.130) {1};
\node[draw=black!40, evenfill, draw=none, minimum size=0.26cm, inner sep=0pt, font=\tiny] at (9.790,-0.390) {1};
\draw[black!15] (9.140,0.520) -- (9.140,-0.520);
\draw[black!15] (9.400,0.520) -- (9.400,-0.520);
\draw[black!15] (9.660,0.520) -- (9.660,-0.520);
\draw[black!15] (8.880,0.260) -- (9.920,0.260);
\draw[black!15] (8.880,0.000) -- (9.920,0.000);
\draw[black!15] (8.880,-0.260) -- (9.920,-0.260);
\draw[black!60] (8.880,0.520) rectangle (9.920,-0.520);
\coordinate (SW) at (8.880,0); \coordinate (SE) at (9.920,0);
\node[lab] at (9.4,0.970) {$S=P_{\rm out}^\top$};
\node[lab, black!70] at (9.4,-0.770) {$4\times4$};
\node[lab] at (9.4,-1.120) {synthesize};
\draw[arr] (0.3,0) -- (EW);
\draw[arr] (EE) -- (3.55,0);
\draw[arr] (4.3,0) -- (KW);
\draw[arr] (KE) -- (7.25,0);
\draw[arr] (8.0,0) -- (SW);
\draw[arr] (SE) -- (10.8,0);
\node[lab] at (5.55,-2.35) {(a) $\widehat Y=S\,(I_2\kron W)\,E\,X$, applied from left to right: decompose, share, synthesize.};
\end{scope}
\node[lab, fill=blue!18, inner sep=1pt, minimum width=5mm] at (1.520,-5.660) {$x_{1}$};
\node[lab, evenfill, inner sep=1pt, minimum width=5mm] at (2.140,-5.660) {$x_{2}$};
\node[lab, fill=blue!18, inner sep=1pt, minimum width=5mm] at (2.760,-5.660) {$x_{3}$};
\node[lab, evenfill, inner sep=1pt, minimum width=5mm] at (3.380,-5.660) {$x_{4}$};
\node[lab, fill=blue!18, inner sep=1pt, minimum width=5mm] at (4.000,-5.660) {$x_{5}$};
\node[lab, evenfill, inner sep=1pt, minimum width=5mm] at (4.620,-5.660) {$x_{6}$};
\node[lab, fill=blue!18, inner sep=1pt, minimum width=6mm] at (0.400,-6.220) {$\hat x_{7}$};
\node[wc] (A11) at (1.520,-6.220) {$w_{11}$};
\node[zc] (A12) at (2.140,-6.220) {$0$};
\node[wc] (A13) at (2.760,-6.220) {$w_{12}$};
\node[zc] (A14) at (3.380,-6.220) {$0$};
\node[wc] (A15) at (4.000,-6.220) {$w_{13}$};
\node[zc] (A16) at (4.620,-6.220) {$0$};
\node[lab, evenfill, inner sep=1pt, minimum width=6mm] at (0.400,-6.840) {$\hat x_{8}$};
\node[zc] (A21) at (1.520,-6.840) {$0$};
\node[wc] (A22) at (2.140,-6.840) {$w_{11}$};
\node[zc] (A23) at (2.760,-6.840) {$0$};
\node[wc] (A24) at (3.380,-6.840) {$w_{12}$};
\node[zc] (A25) at (4.000,-6.840) {$0$};
\node[wc] (A26) at (4.620,-6.840) {$w_{13}$};
\node[lab, fill=blue!18, inner sep=1pt, minimum width=6mm] at (0.400,-7.460) {$\hat x_{9}$};
\node[wc] (A31) at (1.520,-7.460) {$w_{21}$};
\node[zc] (A32) at (2.140,-7.460) {$0$};
\node[wc] (A33) at (2.760,-7.460) {$w_{22}$};
\node[zc] (A34) at (3.380,-7.460) {$0$};
\node[wc] (A35) at (4.000,-7.460) {$w_{23}$};
\node[zc] (A36) at (4.620,-7.460) {$0$};
\node[lab, evenfill, inner sep=1pt, minimum width=6mm] at (0.400,-8.080) {$\hat x_{10}$};
\node[zc] (A41) at (1.520,-8.080) {$0$};
\node[wc] (A42) at (2.140,-8.080) {$w_{21}$};
\node[zc] (A43) at (2.760,-8.080) {$0$};
\node[wc] (A44) at (3.380,-8.080) {$w_{22}$};
\node[zc] (A45) at (4.000,-8.080) {$0$};
\node[wc] (A46) at (4.620,-8.080) {$w_{23}$};
\draw[red!75!black, very thick, dash pattern=on 2.2pt off 1.4pt] (A16.north west) rectangle (A16.south east);
\node[lab] at (3.070,-5.150) {$A_P\in\R^{4\times6}$, time order};
\node[lab, fill=blue!18, inner sep=1pt, minimum width=5mm] at (8.820,-5.660) {$x_{1}$};
\node[lab, fill=blue!18, inner sep=1pt, minimum width=5mm] at (9.440,-5.660) {$x_{3}$};
\node[lab, fill=blue!18, inner sep=1pt, minimum width=5mm] at (10.060,-5.660) {$x_{5}$};
\node[lab, evenfill, inner sep=1pt, minimum width=5mm] at (10.680,-5.660) {$x_{2}$};
\node[lab, evenfill, inner sep=1pt, minimum width=5mm] at (11.300,-5.660) {$x_{4}$};
\node[lab, evenfill, inner sep=1pt, minimum width=5mm] at (11.920,-5.660) {$x_{6}$};
\node[lab, fill=blue!18, inner sep=1pt, minimum width=6mm] at (7.700,-6.220) {$\hat x_{7}$};
\node[wc] (B11) at (8.820,-6.220) {$w_{11}$};
\node[wc] (B12) at (9.440,-6.220) {$w_{12}$};
\node[wc] (B13) at (10.060,-6.220) {$w_{13}$};
\node[zc] (B14) at (10.680,-6.220) {$0$};
\node[zc] (B15) at (11.300,-6.220) {$0$};
\node[zc] (B16) at (11.920,-6.220) {$0$};
\node[lab, fill=blue!18, inner sep=1pt, minimum width=6mm] at (7.700,-6.840) {$\hat x_{9}$};
\node[wc] (B21) at (8.820,-6.840) {$w_{21}$};
\node[wc] (B22) at (9.440,-6.840) {$w_{22}$};
\node[wc] (B23) at (10.060,-6.840) {$w_{23}$};
\node[zc] (B24) at (10.680,-6.840) {$0$};
\node[zc] (B25) at (11.300,-6.840) {$0$};
\node[zc] (B26) at (11.920,-6.840) {$0$};
\node[lab, evenfill, inner sep=1pt, minimum width=6mm] at (7.700,-7.460) {$\hat x_{8}$};
\node[zc] (B31) at (8.820,-7.460) {$0$};
\node[zc] (B32) at (9.440,-7.460) {$0$};
\node[zc] (B33) at (10.060,-7.460) {$0$};
\node[wc] (B34) at (10.680,-7.460) {$w_{11}$};
\node[wc] (B35) at (11.300,-7.460) {$w_{12}$};
\node[wc] (B36) at (11.920,-7.460) {$w_{13}$};
\node[lab, evenfill, inner sep=1pt, minimum width=6mm] at (7.700,-8.080) {$\hat x_{10}$};
\node[zc] (B41) at (8.820,-8.080) {$0$};
\node[zc] (B42) at (9.440,-8.080) {$0$};
\node[zc] (B43) at (10.060,-8.080) {$0$};
\node[wc] (B44) at (10.680,-8.080) {$w_{21}$};
\node[wc] (B45) at (11.300,-8.080) {$w_{22}$};
\node[wc] (B46) at (11.920,-8.080) {$w_{23}$};
\draw[thick] (8.510,-5.910) rectangle (12.230,-8.390);
\draw[thick] (10.370,-5.910) -- (10.370,-8.390);
\draw[thick] (8.510,-7.150) -- (12.230,-7.150);
\draw[red!75!black, very thick, dash pattern=on 2.2pt off 1.4pt] (B16.north west) rectangle (B16.south east);
\node[lab] at (10.370,-5.150) {$\widetilde A_P=P_{\rm out}A_PP_{\rm in}^\top=I_2\kron W$};
\draw[arr] (5.054,-7.150) -- node[above, lab, align=center]{reorder rows\\ and columns} node[below, lab]{by phase} (7.250,-7.150);
\node[lab, align=left, anchor=north west] at (8.510,-8.510) {diagonal blocks: the same $W$ $\to$ dispersion\\ off-diagonal blocks: zero $\to$ leakage};
\node[lab, align=left, anchor=north west] at (1.210,-8.510) {dashed cell: weight of $x_6$ in $\hat x_7$};
\node[lab] at (6.3,-9.690) {(b) The same operator as a matrix: time order (left) and phase-block form (right).};
\end{tikzpicture}
\caption{The SparseTSF core on the running example ($L=6$, $H=4$, $w=2$). Blue (plain) and orange (hatched) mark the odd and even phases; green marks the weights of the shared $W$. (a) The three factors as matrices, with the vector after each step: $E=P_{\rm in}$ groups the window by phase, $I_2\kron W$ applies one $W$ to each phase, and $S=P_{\rm out}^\top$ returns each forecast to its time slot. (b) The product $A_P=S(I_2\kron W)E$, before and after reordering by phase. White cells are cross-phase weights forced to zero; for example, the dashed cell is the weight of $x_6$ in $\hat x_7$.}
\label{fig:dsf-toy}
\end{figure*}

\subsection{Models in DSF form}\label{sec:instances}
\Cref{tab:instances} writes two kinds of model in DSF form: the two published decompose-and-share forecasters and their cores.
\begin{itemize}
\item \textbf{SparseTSF}~\citep{lin2024sparsetsf}. Before downsampling, SparseTSF adds a residual aggregation convolution to the window. With zero padding, this convolution is a banded Toeplitz matrix $\Gamma$ of width $2\lfloor w/2\rfloor+1$, so $E=P_{\rm in}(I+\Gamma)$, $S=P_{\rm out}^\top$, and $M=w$.
\item \textbf{SWIFT-Linear}~\citep{xie2025swift}. SWIFT-Linear applies a one-level Haar transform ($M=2$), written as the $2\times2$ Haar matrix $\Psi_2$ acting on the period-$2$ rearrangement $P_{\rm in}^{(2)}$, so $n=L/2$ and $r=H/2$. It then applies a residual cross-band convolution $\Gamma_{\rm b}$ with kernel size $\kappa$ to the two Haar bands, a shared linear predictor, and the inverse transform. Because the taps of $\Gamma_{\rm b}$ reach neighboring cycles, $E$ is a polyphase matrix with memory.
\item \textbf{SparseTSF core and SWIFT core.} The two published models without their convolutions ($\Gamma=0$ and $\Gamma_{\rm b}=0$). They are not separate published models; we use them only to isolate the effect of the decomposition. The SparseTSF core is the operator $A_P$, and the SWIFT core equals the SparseTSF core at $w=2$, as shown in the analysis.
\end{itemize}
In the analysis and in track A of the experiments, all models act on the mean-removed window without bias terms. This matches the released SparseTSF code. The released SWIFT code adds a bias to the shared predictor, which makes the forecast affine rather than linear in $X$, and uses RevIN and dropout on some datasets. These components are excluded from the analysis and restored in track B.

\begin{table*}[!tp]
\centering
\caption{Published decompose-and-share forecasters and their cores (without convolution) as DSF operators $A=S(I_M\kron W)E$; they differ only in $E$ and $S$. All use one shared predictor ($K=1$). Parameter counts exclude normalization and bias. $\Gamma$: aggregation convolution of SparseTSF; $\Gamma_{\rm b}$: cross-band convolution of SWIFT with kernel size $\kappa$; $\Psi_2$: $2\times2$ Haar matrix; $P^{(2)}_{\rm in}$, $P^{(2)}_{\rm out}$: periodic rearrangements with period $2$.}\label{tab:instances}
\footnotesize
\renewcommand{\arraystretch}{1.35}
\setlength{\tabcolsep}{4.5pt}
\begin{tabularx}{\textwidth}{@{}>{\raggedright\arraybackslash}p{2.45cm}cc>{\raggedright\arraybackslash}p{2.8cm}>{\raggedright\arraybackslash}X>{\raggedright\arraybackslash}p{2.3cm}>{\raggedright\arraybackslash}p{2.4cm}@{}}
\toprule
\textbf{Model} & $\bm{M}$ & $\bm{K}$ & \textbf{Analysis} $\bm{E}$ & \textbf{Synthesis} $\bm{S}$ & \textbf{Parameters} & \textbf{Model class}\\
\midrule
\multicolumn{7}{@{}l}{\textbf{Published models}}\\[2pt]
SparseTSF~\citep{lin2024sparsetsf} & $w$ & $1$ & $P_{\rm in}(I+\Gamma)$ & $P_{\rm out}^\top$ & $nr+2\lfloor w/2\rfloor+1$ & $\supseteq\F_P^{(w)}$\\
SWIFT-Linear~\citep{xie2025swift} & $2$ & $1$ & $(I+\Gamma_{\rm b})(\Psi_2\kron I_n)P_{\rm in}^{(2)}$ & $P_{\rm out}^{(2)\top}(\Psi_2^\top\kron I_r)$ & $nr+4\kappa$ & $\supseteq\F_P^{(2)}$\\
\midrule
\multicolumn{7}{@{}l}{\textbf{Cores (convolution removed)}}\\[2pt]
SparseTSF core & $w$ & $1$ & $P_{\rm in}$ & $P_{\rm out}^\top$ & $nr$ & $\F_P^{(w)}$\\
SWIFT core & $2$ & $1$ & $(\Psi_2\kron I_n)P_{\rm in}^{(2)}$ & $P_{\rm out}^{(2)\top}(\Psi_2^\top\kron I_r)$ & $nr$ & $=\F_P^{(2)}$ (\Cref{cor:swift})\\
\bottomrule
\end{tabularx}
\end{table*}

% ============================
\section{Analysis: Decomposition versus Interaction}\label{sec:theory}
% ============================
This section first asks whether changing the transform alone increases expressivity. It then splits the approximation error of the SparseTSF core into a part caused by restricted interaction and a part caused by sharing. Finally, it derives the transform that removes the first part and measures the second under correlated inputs. Proofs are in \Cref{app:proofs}. These results give the design rules of the proposed forecaster.

\subsection{Changing the transform does not increase expressivity}\label{sec:basic}

For fixed $E$ and $S$, $\F_{E,S}$ is the image of the linear map $W\mapsto S(I_M\kron W)E$, hence a linear subspace of $\R^{H\times L}$ of dimension at most $nr$, with equality when $S$ has full column rank and $E$ full row rank. Replacing $P_{\rm in}$ by another fixed invertible $E$ only yields another $nr$-dimensional subspace; neither contains the other in general. A gain requires letting $E$ vary in a family, and the family cannot be arbitrary.

\begin{proposition}[Absorption]\label{prop:absorb}
For all $E$ and $S$, $\rank\big(S(I_M\kron W)E\big)\le Mr$. If $r\le n$, $\Ecal=\R^{Mn\times L}$ and $\mathcal S=\R^{H\times Mr}$, then $\F(\Ecal,\mathcal S)=\{A\in\R^{H\times L}:\rank A\le\min(H,L,Mr)\}$.
\end{proposition}

With a free $E$, the shared predictor contributes nothing: its role is absorbed into $E$, which carries $MnL$ parameters (proof in \Cref{app:absorb}). Transforms must therefore be structured. To decide which structure, we first locate the error.

\subsection{Leakage and dispersion}\label{sec:leakdisp}

\begin{theorem}[Leakage--dispersion decomposition]\label{thm:leak}
Let $\F_P$ be the SparseTSF core class. For every target $A^\star\in\R^{H\times L}$ with phase blocks $\widetilde A_{ij}$,
\begin{equation}\label{eq:leak}
\begin{aligned}
\min_{A\in\F_P}\fro{A^\star-A}^2
&=\underbrace{\sum_{i\neq j}\fro{\widetilde A_{ij}}^2}_{\text{cross-phase leakage}}\\
&\quad+\underbrace{\sum_{i=1}^{w}\fro{\widetilde A_{ii}-\overline A}^2}_{\text{phase dispersion}},
\end{aligned}
\end{equation}
where $\overline A=\frac1w\sum_{i=1}^{w}\widetilde A_{ii}$, and the minimizer is $W=\overline A$. The same identity holds for any square orthogonal $E$ and $S$, with $\widetilde A=S^\top A^\star E^\top$.
\end{theorem}
By \Cref{eq:frorisk}, the left-hand side is the smallest expected squared error of the SparseTSF core on isotropic inputs. The two terms are the two restrictions of the running example.
\begin{itemize}[leftmargin=*,itemsep=1pt]
\item \textbf{Cross-phase leakage} is the energy in the off-diagonal blocks. It is the cost of restricted interaction; no choice of $W$, shared or not, recovers it. Only $E$ or $S$ can.
\item \textbf{Phase dispersion} is the spread of the diagonal blocks around their mean. It is the only cost of sharing; per-phase predictors~\citep{pagano1978periodic} remove it at $w$ times the parameters.
\end{itemize}

\begin{example}[Persistence]\label{ex:persist}
For $A^\star=c\,e_L^\top$ ($\hat x_{L+h}=c_hx_L$), the relative error of $\F_P$ is at least $1-1/w$, and equals $1-1/w^2$ for persistence ($c=\mathbf 1_H$), almost all of it leakage (\Cref{app:persist}).
\end{example}

For $w=24$, the SparseTSF core thus recovers only a fraction $1/w^2\approx0.17\%$ of the persistence energy (\Cref{eq:rank1loss}; verified numerically in \Cref{sec:synthver}), which is why the full SparseTSF needs its aggregation convolution to inject cross-phase information. The result also holds with window-mean removal, with a negligible change (\Cref{rem:revin}). Both terms of \Cref{eq:leak} can be computed from a fitted dense reference forecaster, which we do on real data in \Cref{sec:diag}. We therefore look for structured $E$ and $S$ that remove leakage at the parameter count of the shared core.

\subsection{Matched and unmatched mixing}\label{sec:kronsec}

The cheapest structured transform that moves information across phases is order-zero polyphase mixing, $E=(U\kron I_n)P_{\rm in}$ and $S=P_{\rm out}^\top(V\kron I_r)$ with $U,V\in\R^{M\times M}$: $U$ replaces each phase by a mixture of all phases, $V$ mixes the $M$ component forecasts, and the cost is $M^2$ numbers instead of $(Mn)^2$. By the mixed-product rule (K1)~\citep{horn2013matrix},
\begin{equation}\label{eq:mix}
S\,(I_M\kron W)\,E=P_{\rm out}^\top\,\big((VU)\kron W\big)\,P_{\rm in},
\end{equation}
so the class depends on $U$ and $V$ only through $G=VU$.

\begin{corollary}[Perfect-reconstruction mixing adds no expressivity]\label{cor:matched}
Let $E=(U\kron I_n)P_{\rm in}$ mix the input phases with an invertible matrix $U$, and let $S=P_{\rm out}^\top(V\kron I_r)$ synthesize the per-phase forecasts with $V=U^{-1}$, so that $VU=I_M$. Then
\[
S(I_M\kron W)E=P_{\rm out}^\top(I_M\kron W)P_{\rm in}
\]
for every $W$: the model is exactly the SparseTSF core, and $\F_{E,S}=\F_P$. This applies to every order-zero perfect-reconstruction pair, orthogonal ($V=U^\top$, such as DCT, KLT, Hadamard, and Haar) or biorthogonal (non-orthogonal $U$). Consequently, the fitted forecasters also coincide when $W$ is fitted on the forecast error with the same procedure, initialization, and optimization settings.
\end{corollary}

\begin{proof}
By \Cref{eq:mix}, the model depends on $U$ and $V$ only through $G=VU=I_M$, so it is the same function of $W$ as the SparseTSF core. The same fitting procedure on the same forecast-error objective therefore produces the same forecaster.
\end{proof}

The reason is that $W$ acts within each phase, whereas $U$ and $V$ mix across phases. Since these operations commute, the synthesis cancels the initial mixing. Matched mixing thus adds no cross-phase interaction and no expressivity.

\begin{corollary}[The linear core of SWIFT is SparseTSF at period 2]\label{cor:swift}
For even $L$ and $H$, the one-level Haar DWT is $E_{\rm H}=(\Psi_2\kron I_{L/2})P_{\rm in}^{(2)}$ with $\Psi_2=\tfrac1{\sqrt2}\begin{bsmallmatrix}1&1\\1&-1\end{bsmallmatrix}$, and its inverse is $S_{\rm H}=P_{\rm out}^{(2)\top}(\Psi_2^\top\kron I_{H/2})$. A shared linear predictor on both Haar bands is therefore exactly the SparseTSF core with $w=2$; any accuracy difference between SWIFT-Linear and SparseTSF at $w=2$ comes from the cross-band convolution, normalization or training, not from the wavelet.
\end{corollary}
\begin{proof}
The coefficients $(x_{2t-1}\pm x_{2t})/\sqrt2$ are $\Psi_2$ applied to (odd phase, even phase) at cycle $t$. Apply \Cref{cor:matched} with $M=2$, $U=\Psi_2$.
\end{proof}

Perfect reconstruction is exactly what makes order-zero mixing useless: the synthesis undoes the analysis through the shared predictor, as the experiments of \Cref{sec:real} confirm. Gains require $VU\neq I$, or a polyphase matrix with memory. Dropping $VU=I$ makes $G$ a free cross-phase coupling.

\begin{theorem}[Kronecker lifting]\label{thm:kron}
With $U,V$ unconstrained, the class is
\[
\F_{\rm kron}=\{P_{\rm out}^\top(G\kron W)P_{\rm in}\}\supsetneq\F_P,
\]
over all $G\in\R^{M\times M}$ and $W\in\R^{r\times n}$. Let $\mathcal R(\widetilde A)\in\R^{M^2\times rn}$ have row $(i,j)$ equal to $\vect(\widetilde A_{ij})^\top$, with singular values $\sigma_1\ge\sigma_2\ge\dots$ and leading singular vectors $u_1,v_1$. Then
\begin{equation}\label{eq:kronerr}
\min_{A\in\F_{\rm kron}}\fro{A^\star-A}^2=\sum_{k\ge2}\sigma_k^2,
\end{equation}
attained by $\vect(G)\vect(W)^\top=\sigma_1u_1v_1^\top$. Persistence lies in $\F_{\rm kron}$.
\end{theorem}
In the running example ($w=2$), $\mathcal R(\widetilde A)$ has four rows, one per pair (output phase, input phase), and $\widetilde A$ is a Kronecker product exactly when all four rows are multiples $G_{ij}$ of one $\vect(W)^\top$. SparseTSF fixes $(G_{11},G_{21},G_{12},G_{22})=(1,0,0,1)$. A model that learns them keeps one shared predictor and learns only how phases interact; this is the idea of the proposed forecaster. The optimal AR(1) forecast, for instance, has $\rank\mathcal R(\widetilde A)=1$ and is represented exactly. In matrix form, $\widehat T=GZW^\top$ is the bilinear model of matrix autoregression~\citep{chen2021mar}; our contribution is to show that it is what unmatched mixing produces in the SparseTSF family. Low-rank and Kronecker-factored couplings, and further extensions, are in \Cref{rem:ext}.

\begin{corollary}[$K$ Kronecker terms]\label{cor:kronK}
Let $\F_{\rm kron}^{(K)}=\{P_{\rm out}^\top(\sum_{\ell=1}^{K}G_\ell\kron W_\ell)P_{\rm in}:G_\ell\in\R^{M\times M},W_\ell\in\R^{r\times n}\}$, so $\F_{\rm kron}^{(1)}=\F_{\rm kron}$. With $\sigma_k$ as above,
\begin{equation}\label{eq:kronK}
\min_{A\in\F_{\rm kron}^{(K)}}\fro{A^\star-A}^2=\sum_{k>K}\sigma_k^2,
\end{equation}
attained by the $K$ leading singular triplets of $\mathcal R(\widetilde A)$. Every member of $\F_{\rm kron}^{(K)}$ is a DSF operator with analysis $P_{\rm in}$, one shared predictor $W'=[W_1;\dots;W_K]\in\R^{Kr\times n}$, and synthesis $S=P_{\rm out}^\top\sum_{\ell}(G_\ell\kron e_\ell^\top\kron I_r)$.
\end{corollary}
Each term adds one predictor $W_\ell$, shared by all phases, and one coupling $G_\ell$; the terms together still form one shared predictor $W'$ with $Kr$ outputs per component. Restricting the predictors to rank $q$, $W_\ell=B_\ell A_\ell$, gives a subset of $\F_{\rm kron}^{(K)}$ at $K\big(q(n+r)+M^2\big)$ parameters. This gives a second axis of design beside the coupling: at a fixed budget, parameters can be spent on a richer coupling at $K=1$, which cannot go below $\sum_{k\ge2}\sigma_k^2$, or on more terms.

\subsection{The cost of sharing under correlated inputs}\label{sec:sharecost}

The results above assume isotropic inputs. For fixed $E$ and $S$, component $i$ receives $Z_i=E_iX\in\R^n$ and must produce $T_i\in\R^r$. Let $\mathcal R_i(W)=\E\nrm{T_i-WZ_i}^2$, $\Sigma_i=\E[Z_iZ_i^\top]\succ0$, $C_i=\E[T_iZ_i^\top]$, and $W_i^\star=C_i\Sigma_i^{-1}$.

\begin{proposition}[Price of sharing]\label{prop:share}
For every $W\in\R^{r\times n}$,
\begin{equation}\label{eq:share}
\sum_{i=1}^{M}\mathcal R_i(W)=\underbrace{\sum_{i=1}^{M}\mathcal R_i(W_i^\star)}_{\text{independent floor}}+\underbrace{\sum_{i=1}^{M}\fro{(W-W_i^\star)\Sigma_i^{1/2}}^2}_{\Delta(W):\ \text{sharing excess}} .
\end{equation}
The shared optimum is $\overline W=\big(\sum_iW_i^\star\Sigma_i\big)\big(\sum_i\Sigma_i\big)^{-1}$, and the same identities hold for empirical risks.
\end{proposition}

The sharing excess $\Delta$ vanishes exactly when the private optima agree on the directions that carry input energy. Components with different $W_i^\star$ do not conflict if their difference lies in directions where the inputs are nearly zero (proof, bounds and a scalar example in \Cref{app:share}). Together with \Cref{thm:leak}, this result accounts for both bottlenecks: interaction (leakage, reduced only through $E$ and $S$) and sharing (dispersion or $\Delta$, reduced only through the predictor).

% ============================
\section{Kronecker-Lifted Shared Forecaster}\label{sec:method}
% ============================
\subsection{Model}\label{sec:model}

% Figure: KL-SF on the running example (L=6, H=4, w=2). Generated by mkfig2.py.
\begin{figure*}[!tp]
\centering
\begin{tikzpicture}[
  font=\small,
  cell/.style={draw=black!60, minimum size=5.2mm, inner sep=0pt, anchor=center},
  odd/.style={cell, fill=blue!18},
  even/.style={cell, evenfill},
  mc/.style={draw=black!40, minimum width=8.6mm, minimum height=5.6mm, inner sep=0pt, anchor=center, font=\scriptsize},
  wc/.style={mc, fill=green!12},
  gc/.style={mc, cplfill},
  zc/.style={mc, fill=white, text=black!45},
  wct/.style={wc, font=\tiny},
  gct/.style={gc, font=\tiny},
  arr/.style={-{Stealth[length=2mm]}, black!70},
  lab/.style={font=\footnotesize},
]

\node[lab] at (6.3,0.55) {Running example: $L=6$, $H=4$, $w=M=2$, $n=3$, $r=2$};
\begin{scope}[xshift=0.55cm, yshift=-1.9cm]
\node[odd] (z1) at (0,1.300) {$x_1$};
\node[odd] (z2) at (0,0.780) {$x_3$};
\node[odd] (z3) at (0,0.260) {$x_5$};
\node[even] (z4) at (0,-0.260) {$x_2$};
\node[even] (z5) at (0,-0.780) {$x_4$};
\node[even] (z6) at (0,-1.300) {$x_6$};
\node[above=0.5mm of z1] {$EX$};
\draw[decorate, decoration={brace, amplitude=3pt}] ($(z1.north east)+(0.06,-0.02)$) -- ($(z3.south east)+(0.06,0.02)$) node[midway, right=2pt, lab] {$Z_1$};
\draw[decorate, decoration={brace, amplitude=3pt}] ($(z4.north east)+(0.06,-0.02)$) -- ($(z6.south east)+(0.06,0.02)$) node[midway, right=2pt, lab] {$Z_2$};
\node[fill=green!12, draw=none, minimum size=0.26cm, inner sep=0pt, font=\tiny] at (1.600,0.390) {};
\node[fill=green!12, draw=none, minimum size=0.26cm, inner sep=0pt, font=\tiny] at (1.860,0.390) {};
\node[fill=green!12, draw=none, minimum size=0.26cm, inner sep=0pt, font=\tiny] at (2.120,0.390) {};
\node[fill=green!12, draw=none, minimum size=0.26cm, inner sep=0pt, font=\tiny] at (1.600,0.130) {};
\node[fill=green!12, draw=none, minimum size=0.26cm, inner sep=0pt, font=\tiny] at (1.860,0.130) {};
\node[fill=green!12, draw=none, minimum size=0.26cm, inner sep=0pt, font=\tiny] at (2.120,0.130) {};
\node[fill=green!12, draw=none, minimum size=0.26cm, inner sep=0pt, font=\tiny] at (2.380,-0.130) {};
\node[fill=green!12, draw=none, minimum size=0.26cm, inner sep=0pt, font=\tiny] at (2.640,-0.130) {};
\node[fill=green!12, draw=none, minimum size=0.26cm, inner sep=0pt, font=\tiny] at (2.900,-0.130) {};
\node[fill=green!12, draw=none, minimum size=0.26cm, inner sep=0pt, font=\tiny] at (2.380,-0.390) {};
\node[fill=green!12, draw=none, minimum size=0.26cm, inner sep=0pt, font=\tiny] at (2.640,-0.390) {};
\node[fill=green!12, draw=none, minimum size=0.26cm, inner sep=0pt, font=\tiny] at (2.900,-0.390) {};
\draw[black!15] (1.730,0.520) -- (1.730,-0.520);
\draw[black!15] (1.990,0.520) -- (1.990,-0.520);
\draw[black!15] (2.250,0.520) -- (2.250,-0.520);
\draw[black!15] (2.510,0.520) -- (2.510,-0.520);
\draw[black!15] (2.770,0.520) -- (2.770,-0.520);
\draw[black!15] (1.470,0.260) -- (3.030,0.260);
\draw[black!15] (1.470,0.000) -- (3.030,0.000);
\draw[black!15] (1.470,-0.260) -- (3.030,-0.260);
\draw[black!60] (1.470,0.520) rectangle (3.030,-0.520);
\coordinate (KW) at (1.470,0); \coordinate (KE) at (3.030,0);
\node[font=\scriptsize] at (1.860,0.260) {$W$};
\node[font=\scriptsize] at (2.640,-0.260) {$W$};
\draw[black!60] (2.25,0.52) -- (2.25,-0.52); \draw[black!60] (1.470,0) -- (3.030,0);
\node[lab] at (2.25,0.97) {$I_2\kron W$};
\node[lab] at (2.25,-0.85) {share};
\node[odd] (q1) at (3.85,0.780) {$q_1$};
\node[odd] (q2) at (3.85,0.260) {$q_2$};
\node[even] (q3) at (3.85,-0.260) {$q_3$};
\node[even] (q4) at (3.85,-0.780) {$q_4$};
\node[above=0.5mm of q1] {$Q$};
\draw[decorate, decoration={brace, amplitude=3pt}] ($(q1.north east)+(0.06,-0.02)$) -- ($(q2.south east)+(0.06,0.02)$) node[midway, right=2pt, lab] {$WZ_1$};
\draw[decorate, decoration={brace, amplitude=3pt}] ($(q3.north east)+(0.06,-0.02)$) -- ($(q4.south east)+(0.06,0.02)$) node[midway, right=2pt, lab] {$WZ_2$};
\node[cplfill, draw=none, minimum size=0.46cm, inner sep=0pt, font=\tiny] at (5.460,0.690) {$G_{11}$};
\node[cplfill, draw=none, minimum size=0.46cm, inner sep=0pt, font=\tiny] at (6.380,0.690) {$G_{12}$};
\node[cplfill, draw=none, minimum size=0.46cm, inner sep=0pt, font=\tiny] at (5.920,0.230) {$G_{11}$};
\node[cplfill, draw=none, minimum size=0.46cm, inner sep=0pt, font=\tiny] at (6.840,0.230) {$G_{12}$};
\node[cplfill, draw=none, minimum size=0.46cm, inner sep=0pt, font=\tiny] at (5.460,-0.230) {$G_{21}$};
\node[cplfill, draw=none, minimum size=0.46cm, inner sep=0pt, font=\tiny] at (6.380,-0.230) {$G_{22}$};
\node[cplfill, draw=none, minimum size=0.46cm, inner sep=0pt, font=\tiny] at (5.920,-0.690) {$G_{21}$};
\node[cplfill, draw=none, minimum size=0.46cm, inner sep=0pt, font=\tiny] at (6.840,-0.690) {$G_{22}$};
\draw[black!15] (5.690,0.920) -- (5.690,-0.920);
\draw[black!15] (6.150,0.920) -- (6.150,-0.920);
\draw[black!15] (6.610,0.920) -- (6.610,-0.920);
\draw[black!15] (5.230,0.460) -- (7.070,0.460);
\draw[black!15] (5.230,0.000) -- (7.070,0.000);
\draw[black!15] (5.230,-0.460) -- (7.070,-0.460);
\draw[black!60] (5.230,0.920) rectangle (7.070,-0.920);
\coordinate (GW) at (5.230,0); \coordinate (GE) at (7.070,0);
\draw[black!60] (6.15,0.920) -- (6.15,-0.920); \draw[black!60] (5.230,0) -- (7.070,0);
\node[lab] at (6.15,1.3) {$G\kron I_2$};
\node[lab] at (6.15,-1.2) {couple phases};
\node[odd] (v1) at (8.2,0.780) {$\hat x_7$};
\node[odd] (v2) at (8.2,0.260) {$\hat x_9$};
\node[even] (v3) at (8.2,-0.260) {$\hat x_8$};
\node[even] (v4) at (8.2,-0.780) {$\hat x_{10}$};
\node[above=0.5mm of v1] {$(G\kron I_2)Q$};
\node[fill=blue!18, draw=none, minimum size=0.26cm, inner sep=0pt, font=\tiny] at (9.360,0.390) {1};
\node[evenfill, draw=none, minimum size=0.26cm, inner sep=0pt, font=\tiny] at (9.880,0.130) {1};
\node[fill=blue!18, draw=none, minimum size=0.26cm, inner sep=0pt, font=\tiny] at (9.620,-0.130) {1};
\node[evenfill, draw=none, minimum size=0.26cm, inner sep=0pt, font=\tiny] at (10.140,-0.390) {1};
\draw[black!15] (9.490,0.520) -- (9.490,-0.520);
\draw[black!15] (9.750,0.520) -- (9.750,-0.520);
\draw[black!15] (10.010,0.520) -- (10.010,-0.520);
\draw[black!15] (9.230,0.260) -- (10.270,0.260);
\draw[black!15] (9.230,0.000) -- (10.270,0.000);
\draw[black!15] (9.230,-0.260) -- (10.270,-0.260);
\draw[black!60] (9.230,0.520) rectangle (10.270,-0.520);
\coordinate (SW) at (9.230,0); \coordinate (SE) at (10.270,0);
\node[lab] at (9.75,0.97) {$P_{\rm out}^\top$};
\node[lab] at (9.75,-0.85) {synthesize};
\node[odd] (y1) at (11.15,0.780) {$\hat x_7$};
\node[even] (y2) at (11.15,0.260) {$\hat x_8$};
\node[odd] (y3) at (11.15,-0.260) {$\hat x_9$};
\node[even] (y4) at (11.15,-0.780) {$\hat x_{10}$};
\node[above=0.5mm of y1] {$\widehat Y$};
\draw[arr] (0.32,0) -- (KW);
\draw[arr] (KE) -- (3.53,0);
\draw[arr] (4.60,0) -- (GW);
\draw[arr] (GE) -- (7.88,0);
\draw[arr] (8.52,0) -- (SW);
\draw[arr] (SE) -- (10.83,0);
\node[lab] at (5.6,-2.25) {(a) KL-SF adds one $2\times2$ coupling $G$, applied to the per-phase forecasts $Q$ before synthesis.};
\end{scope}
\node[lab, fill=blue!18, inner sep=1pt, minimum width=5mm] at (1.520,-5.610) {$x_{1}$};
\node[lab, fill=blue!18, inner sep=1pt, minimum width=5mm] at (2.140,-5.610) {$x_{3}$};
\node[lab, fill=blue!18, inner sep=1pt, minimum width=5mm] at (2.760,-5.610) {$x_{5}$};
\node[lab, evenfill, inner sep=1pt, minimum width=5mm] at (3.380,-5.610) {$x_{2}$};
\node[lab, evenfill, inner sep=1pt, minimum width=5mm] at (4.000,-5.610) {$x_{4}$};
\node[lab, evenfill, inner sep=1pt, minimum width=5mm] at (4.620,-5.610) {$x_{6}$};
\node[lab, fill=blue!18, inner sep=1pt, minimum width=6mm] at (0.790,-6.170) {$\hat x_{7}$};
\node[wc, minimum width=0.62cm, minimum height=0.62cm] (P11) at (1.520,-6.170) {$w_{11}$};
\node[wc, minimum width=0.62cm, minimum height=0.62cm] (P12) at (2.140,-6.170) {$w_{12}$};
\node[wc, minimum width=0.62cm, minimum height=0.62cm] (P13) at (2.760,-6.170) {$w_{13}$};
\node[zc, minimum width=0.62cm, minimum height=0.62cm] (P14) at (3.380,-6.170) {$0$};
\node[zc, minimum width=0.62cm, minimum height=0.62cm] (P15) at (4.000,-6.170) {$0$};
\node[zc, minimum width=0.62cm, minimum height=0.62cm] (P16) at (4.620,-6.170) {$0$};
\node[lab, fill=blue!18, inner sep=1pt, minimum width=6mm] at (0.790,-6.790) {$\hat x_{9}$};
\node[wc, minimum width=0.62cm, minimum height=0.62cm] (P21) at (1.520,-6.790) {$w_{21}$};
\node[wc, minimum width=0.62cm, minimum height=0.62cm] (P22) at (2.140,-6.790) {$w_{22}$};
\node[wc, minimum width=0.62cm, minimum height=0.62cm] (P23) at (2.760,-6.790) {$w_{23}$};
\node[zc, minimum width=0.62cm, minimum height=0.62cm] (P24) at (3.380,-6.790) {$0$};
\node[zc, minimum width=0.62cm, minimum height=0.62cm] (P25) at (4.000,-6.790) {$0$};
\node[zc, minimum width=0.62cm, minimum height=0.62cm] (P26) at (4.620,-6.790) {$0$};
\node[lab, evenfill, inner sep=1pt, minimum width=6mm] at (0.790,-7.410) {$\hat x_{8}$};
\node[zc, minimum width=0.62cm, minimum height=0.62cm] (P31) at (1.520,-7.410) {$0$};
\node[zc, minimum width=0.62cm, minimum height=0.62cm] (P32) at (2.140,-7.410) {$0$};
\node[zc, minimum width=0.62cm, minimum height=0.62cm] (P33) at (2.760,-7.410) {$0$};
\node[wc, minimum width=0.62cm, minimum height=0.62cm] (P34) at (3.380,-7.410) {$w_{11}$};
\node[wc, minimum width=0.62cm, minimum height=0.62cm] (P35) at (4.000,-7.410) {$w_{12}$};
\node[wc, minimum width=0.62cm, minimum height=0.62cm] (P36) at (4.620,-7.410) {$w_{13}$};
\node[lab, evenfill, inner sep=1pt, minimum width=6mm] at (0.790,-8.030) {$\hat x_{10}$};
\node[zc, minimum width=0.62cm, minimum height=0.62cm] (P41) at (1.520,-8.030) {$0$};
\node[zc, minimum width=0.62cm, minimum height=0.62cm] (P42) at (2.140,-8.030) {$0$};
\node[zc, minimum width=0.62cm, minimum height=0.62cm] (P43) at (2.760,-8.030) {$0$};
\node[wc, minimum width=0.62cm, minimum height=0.62cm] (P44) at (3.380,-8.030) {$w_{21}$};
\node[wc, minimum width=0.62cm, minimum height=0.62cm] (P45) at (4.000,-8.030) {$w_{22}$};
\node[wc, minimum width=0.62cm, minimum height=0.62cm] (P46) at (4.620,-8.030) {$w_{23}$};
\draw[thick] (1.210,-5.860) rectangle (4.930,-8.340);
\draw[thick] (3.070,-5.860) -- (3.070,-8.340);
\draw[thick] (1.210,-7.100) -- (4.930,-7.100);
\draw[red!75!black, very thick, dash pattern=on 2.2pt off 1.4pt] (P16.north west) rectangle (P16.south east);
\node[lab] at (3.070,-5.100) {SparseTSF core: $\widetilde A_P=I_2\kron W$};
\node[lab, fill=blue!18, inner sep=1pt, minimum width=5mm] at (7.850,-5.610) {$x_{1}$};
\node[lab, fill=blue!18, inner sep=1pt, minimum width=5mm] at (8.800,-5.610) {$x_{3}$};
\node[lab, fill=blue!18, inner sep=1pt, minimum width=5mm] at (9.750,-5.610) {$x_{5}$};
\node[lab, evenfill, inner sep=1pt, minimum width=5mm] at (10.700,-5.610) {$x_{2}$};
\node[lab, evenfill, inner sep=1pt, minimum width=5mm] at (11.650,-5.610) {$x_{4}$};
\node[lab, evenfill, inner sep=1pt, minimum width=5mm] at (12.600,-5.610) {$x_{6}$};
\node[lab, fill=blue!18, inner sep=1pt, minimum width=6mm] at (6.955,-6.170) {$\hat x_{7}$};
\node[wct, minimum width=0.95cm, minimum height=0.62cm] (Q11) at (7.850,-6.170) {$G_{11}w_{11}$};
\node[wct, minimum width=0.95cm, minimum height=0.62cm] (Q12) at (8.800,-6.170) {$G_{11}w_{12}$};
\node[wct, minimum width=0.95cm, minimum height=0.62cm] (Q13) at (9.750,-6.170) {$G_{11}w_{13}$};
\node[gct, minimum width=0.95cm, minimum height=0.62cm] (Q14) at (10.700,-6.170) {$G_{12}w_{11}$};
\node[gct, minimum width=0.95cm, minimum height=0.62cm] (Q15) at (11.650,-6.170) {$G_{12}w_{12}$};
\node[gct, minimum width=0.95cm, minimum height=0.62cm] (Q16) at (12.600,-6.170) {$G_{12}w_{13}$};
\node[lab, fill=blue!18, inner sep=1pt, minimum width=6mm] at (6.955,-6.790) {$\hat x_{9}$};
\node[wct, minimum width=0.95cm, minimum height=0.62cm] (Q21) at (7.850,-6.790) {$G_{11}w_{21}$};
\node[wct, minimum width=0.95cm, minimum height=0.62cm] (Q22) at (8.800,-6.790) {$G_{11}w_{22}$};
\node[wct, minimum width=0.95cm, minimum height=0.62cm] (Q23) at (9.750,-6.790) {$G_{11}w_{23}$};
\node[gct, minimum width=0.95cm, minimum height=0.62cm] (Q24) at (10.700,-6.790) {$G_{12}w_{21}$};
\node[gct, minimum width=0.95cm, minimum height=0.62cm] (Q25) at (11.650,-6.790) {$G_{12}w_{22}$};
\node[gct, minimum width=0.95cm, minimum height=0.62cm] (Q26) at (12.600,-6.790) {$G_{12}w_{23}$};
\node[lab, evenfill, inner sep=1pt, minimum width=6mm] at (6.955,-7.410) {$\hat x_{8}$};
\node[gct, minimum width=0.95cm, minimum height=0.62cm] (Q31) at (7.850,-7.410) {$G_{21}w_{11}$};
\node[gct, minimum width=0.95cm, minimum height=0.62cm] (Q32) at (8.800,-7.410) {$G_{21}w_{12}$};
\node[gct, minimum width=0.95cm, minimum height=0.62cm] (Q33) at (9.750,-7.410) {$G_{21}w_{13}$};
\node[wct, minimum width=0.95cm, minimum height=0.62cm] (Q34) at (10.700,-7.410) {$G_{22}w_{11}$};
\node[wct, minimum width=0.95cm, minimum height=0.62cm] (Q35) at (11.650,-7.410) {$G_{22}w_{12}$};
\node[wct, minimum width=0.95cm, minimum height=0.62cm] (Q36) at (12.600,-7.410) {$G_{22}w_{13}$};
\node[lab, evenfill, inner sep=1pt, minimum width=6mm] at (6.955,-8.030) {$\hat x_{10}$};
\node[gct, minimum width=0.95cm, minimum height=0.62cm] (Q41) at (7.850,-8.030) {$G_{21}w_{21}$};
\node[gct, minimum width=0.95cm, minimum height=0.62cm] (Q42) at (8.800,-8.030) {$G_{21}w_{22}$};
\node[gct, minimum width=0.95cm, minimum height=0.62cm] (Q43) at (9.750,-8.030) {$G_{21}w_{23}$};
\node[wct, minimum width=0.95cm, minimum height=0.62cm] (Q44) at (10.700,-8.030) {$G_{22}w_{21}$};
\node[wct, minimum width=0.95cm, minimum height=0.62cm] (Q45) at (11.650,-8.030) {$G_{22}w_{22}$};
\node[wct, minimum width=0.95cm, minimum height=0.62cm] (Q46) at (12.600,-8.030) {$G_{22}w_{23}$};
\draw[thick] (7.375,-5.860) rectangle (13.075,-8.340);
\draw[thick] (10.225,-5.860) -- (10.225,-8.340);
\draw[thick] (7.375,-7.100) -- (13.075,-7.100);
\draw[red!75!black, very thick, dash pattern=on 2.2pt off 1.4pt] (Q16.north west) rectangle (Q16.south east);
\node[lab] at (10.225,-5.100) {KL-SF ($K=1$): $\widetilde A=G\kron W$};
\draw[arr] (5.080,-7.100) -- node[above, lab]{learn $G$} (6.455,-7.100);
\node[lab, align=center] at (3.070,-8.740) {off-diagonal blocks fixed at $0$};
\node[lab, align=center] at (10.225,-8.740) {every block is $G_{ij}W$: one shared $W$};
\node[lab] at (6.3,-9.340) {(b) Phase-block form: the coupling fills the off-diagonal blocks that carry the leakage.};
\end{tikzpicture}
\caption{KL-SF on the running example of \Cref{fig:dsf-toy}. Blue (plain) and orange (hatched) mark the odd and even phases, green the weights of the shared $W$, and violet (dotted) the coupling $G$; the dashed cell is the weight of $x_6$ in $\hat x_7$. (a) Data flow: the phases are forecast by one shared $W$ as in the SparseTSF core, and the resulting per-phase forecasts $Q=(WZ_1;WZ_2)$ are mixed by $G\kron I_2$ before synthesis. Here $I_2\kron W$ stands for $I_M\kron W$ and $G\kron I_2$ for $G\kron I_r$, with $M=r=2$. (b) Phase-block form of the SparseTSF core and of KL-SF with one term.}
\label{fig:klsf}
\end{figure*}

The analysis identified where the error of a decompose-and-share forecaster comes from. These findings give five design rules.
\begin{enumerate}[label=(P\arabic*),leftmargin=*,itemsep=2pt]
\item \textbf{Keep one shared predictor.} Sharing costs only the spread of the per-phase optima (dispersion), which is small (\Cref{prop:share}). Removing it would require one predictor per phase, that is, $M$ times the parameters.
\item \textbf{Let phases interact.} Most of the error comes from cross-phase dependencies that the model cannot represent (leakage). No predictor can recover them; only the decomposition $E$ or the synthesis $S$ can (\Cref{thm:leak}).
\item \textbf{Do not make the synthesis the exact inverse of the decomposition.} A transform followed by its exact inverse cancels out and adds nothing (\Cref{cor:matched}). Interaction must come from a synthesis that differs from the inverse.
\item \textbf{Give the interaction a structure.} If the transforms are unconstrained, they take over the role of the shared predictor (\Cref{prop:absorb}); and even a full coupling between phases costs $M^2$ parameters.
\item \textbf{Spend a larger budget on more terms.} With one coupling, the error cannot fall below a fixed floor, however rich the coupling is. Each additional coupled term lowers this floor by one singular value (\Cref{cor:kronK}).
\end{enumerate}
The Kronecker-lifted shared forecaster (KL-SF) follows all five rules:
\begin{equation}\label{eq:klsf}
\widehat Y=P_{\rm out}^\top\Big(\sum_{\ell=1}^{K}G_\ell\kron W_\ell\Big)P_{\rm in}X.
\end{equation}
Read from right to left, $P_{\rm in}$ splits the mean-removed window into phases, as in SparseTSF. Each term applies a shared predictor $W_\ell$ to every phase (P1) and mixes the resulting per-phase forecasts with a small coupling matrix $G_\ell$ (P2--P4). The $K$ terms are added (P5), and $P_{\rm out}^\top$ returns the forecasts to time order. With $K=1$ and $G_1=I$, KL-SF is exactly the SparseTSF core, so it departs from SparseTSF only as far as coupling reduces the training loss.

To see what the coupling changes, \Cref{fig:klsf} shows KL-SF with one full coupling on the running example. KL-SF keeps the decomposition $E=P_{\rm in}$ and the shared step $I_M\kron W$ of the SparseTSF core and changes only the synthesis, to $S=P_{\rm out}^\top(G\kron I_r)$, which is unmatched mixing with $U=I$ and $V=G$. By (K1), $(G\kron I_r)(I_M\kron W)=G\kron W$, which is \Cref{eq:klsf} with $K=1$. Compared with \Cref{fig:dsf-toy}a, the only new block is the $2\times2$ coupling $G$, which mixes the per-phase forecasts $Q=(WZ_1;WZ_2)$ before they are returned to time order (panel a). In phase-block form (panel b), the SparseTSF core is $I_2\kron W$, whose off-diagonal blocks are fixed at zero, whereas KL-SF is $G\kron W$, whose four blocks are multiples $G_{ij}W$ of one shared $W$. The off-diagonal blocks, which carry the leakage, are no longer zero; for example, the weight of $x_6$ in $\hat x_7$ (dashed cell) becomes $G_{12}w_{13}$. Here the full coupling costs $M^2=4$ extra parameters and the broadcast coupling $M+1=3$. With $K$ terms, the same construction is repeated $K$ times and the outputs are added.

\subsection{Variants}\label{sec:variants}

\begin{table*}[!tp]
\centering
\caption{KL-SF variants: coupling $G_\ell$, predictor $W_\ell\in\R^{r\times n}$, number of terms $K$, and period $w$ (``rel.'': period of the released SparseTSF scripts). Parameters exclude normalization and bias. Budget cells (S, W, light) and track B are defined in \Cref{sec:real} (+ST: SparseTSF convolution; +SW: SWIFT bias, RevIN, and dropout). Rank $q$: low-rank predictor $W_\ell=B_\ell A_\ell$; --: not used.}\label{tab:variants}
\footnotesize
\setlength{\tabcolsep}{5pt}
\renewcommand{\arraystretch}{1.15}
\begin{tabular}{@{}lllccccl@{}}
\toprule
Model & Coupling $G_\ell$ & Predictor $W_\ell$ & $K$ & $w$ & Parameters & Cell & Track B\\
\midrule
\multicolumn{8}{@{}l}{\textbf{Main variants}}\\
KL-SF-B & broadcast $cI+\mathbf 1v^\top$ & full & 1 & rel. & $nr+M+1$ & S & +ST\\
KL-SF-K2 & full & full & 2 & rel. & $2nr+2M^2$ & light & +SW\\
KL-SF-K8 & full & rank $q$ & 8 & 4 & $8\big(q(n+r)+16\big)$ & W & +SW\\
\midrule
\multicolumn{8}{@{}l}{\textbf{Ablation variants}}\\
KL-SF-banded & $I+{}$banded Toeplitz & full & 1 & rel. & $nr+2\lfloor w/2\rfloor+1$ & -- & --\\
KL-SF-R1 & $I+uv^\top$ & full & 1 & rel. & $nr+2M$ & -- & --\\
KL-SF-full & full & full & 1 & rel. & $nr+M^2$ & -- & --\\
\bottomrule
\end{tabular}
\end{table*}

KL-SF has two design choices: the coupling $G$, which sets how phases interact, and the number of terms $K$. To compare KL-SF fairly with each baseline, we give it the same number of parameters as that baseline. We therefore build one main variant for each baseline budget, instead of testing every combination, and three ablation variants that each change one choice (\Cref{tab:variants}). Unless stated otherwise, KL-SF uses the period of the released SparseTSF scripts ($w=24$ for the hourly ETTh, Electricity, and Traffic data; $w=4$ for ETTm and Weather). Names follow the code: single-term variants are named by their coupling, and multi-term variants by their number of terms.

KL-SF-B has the budget of SparseTSF. SparseTSF spends a few parameters on a convolution that mixes neighboring time steps of the input. KL-SF-B spends the same number on mixing the per-phase forecasts at the output instead. It uses the broadcast coupling $G=cI+\mathbf 1v^\top$: each output phase keeps a share $c$ of its own forecast and adds one weighted sum of all per-phase forecasts. This is the cheapest coupling that links every phase to every other. It contains both the SparseTSF core and persistence, which the core misses almost entirely. The budget leaves no room for a second term.

KL-SF-K8 has the budget of SWIFT-Linear. SWIFT-Linear spends a much larger budget on one dense predictor. Following P5, KL-SF-K8 spends it on eight terms with full couplings instead. At $w=4$, each coupling costs only 16 parameters, so nearly the whole budget goes to the predictors. With the daily period $w=24$ instead, each coupling would cost $576$ parameters, and filling the SWIFT budget at $H=96$ would take about $25$ full-rank terms whose couplings hold more than $80\%$ of the parameters. KL-SF-K8 therefore uses $w=4$ on every dataset. To fit eight predictors in the budget, each one is low rank, $W_\ell=B_\ell A_\ell$, with the largest rank $q$ that fits. The rank $q$ is therefore not tuned. The number of terms was chosen in the validation screening, where eight low-rank terms were compared with four full-rank terms at $w=4$, which also fit the budget.

KL-SF-K2 adds one term at a small cost. It uses two full terms at the released period. The second term removes the largest share of the error that one term leaves, so KL-SF-K2 shows what one extra term brings without a large budget.

Multi-term variants use full couplings, so that each term learns its own coupling; terms with the same coupling would merge into one, since $G\kron W_1+G\kron W_2=G\kron(W_1+W_2)$. The three ablation variants use one term each and change only the coupling. KL-SF-banded mixes only neighboring phases at the output ($G=I+\Gamma_G$, where $\Gamma_G$ is banded Toeplitz with taps $\gamma_d$, $|d|\le\lfloor w/2\rfloor$). It is the output-side counterpart of the SparseTSF convolution and has the same budget as KL-SF-B, so it tests local against global coupling. KL-SF-R1 uses a different global coupling, $G=I+uv^\top$. KL-SF-full uses an unrestricted coupling. Together with KL-SF-K2 and KL-SF-K8, it shows the effect of adding terms ($K=1,2,8$).

\paragraph{DSF form.} All variants keep the analysis $E=P_{\rm in}$ of the SparseTSF core and change only the synthesis, as unmatched mixing with $U=I$ and $V=G$. With one term ($K=1$), $S=P_{\rm out}^\top(G\kron I_r)$. With $K$ terms, the $K$ predictors can be stacked into one shared predictor with $Kr$ outputs, so the model is still a DSF operator with $S=P_{\rm out}^\top\sum_{\ell}(G_\ell\kron e_\ell^\top\kron I_r)$. KL-SF-B, KL-SF-banded, and KL-SF-R1 lie strictly between $\F_P^{(w)}$ and $\F_{\rm kron}$, KL-SF-full spans $\F_{\rm kron}$, KL-SF-K2 spans $\F_{\rm kron}^{(2)}$, and KL-SF-K8 is a subset of $\F_{\rm kron}^{(8)}$.

\subsection{Fitting KL-SF}\label{sec:training}

KL-SF can be trained in two ways, which match the two protocols of the experiments: by alternating least squares, or end-to-end by gradient descent.

\paragraph{Least-squares fitting.} The model is linear in $W_\ell$ for fixed $G_\ell$ and linear in $G_\ell$ for fixed $W_\ell$, so it can be fitted by alternating least squares (\Cref{alg:als} in \Cref{app:als}). The first coupling starts at $G_1=I$, so the first term is initially the SparseTSF core. Each sweep visits the terms one at a time and fits each term to the residual that the other terms leave. It first fits the predictor $W_\ell$ by ridge regression, which is the SparseTSF regression on phase-mixed inputs, and then the coupling $G_\ell$, a small problem with at most $M^2$ unknowns. Both updates have closed-form ridge solutions; \Cref{app:als} gives them for each coupling, with the convergence behavior and the cost.

\paragraph{End-to-end training.} The same parameterizations can also be trained by gradient descent on the mean squared error, which is how KL-SF is trained alongside the released baselines. Each predictor $W_\ell$ is a linear layer applied to every phase, with two factors $B_\ell,A_\ell$ for KL-SF-K8. Each coupling is a small parameter applied to the stacked per-phase forecasts and is stored in its structured form: $G_\ell$ for full couplings, $(c,v)$ for the broadcast coupling, the taps $\gamma$ for the banded coupling, and $(u,v)$ for the rank-one coupling. Unlike the ALS initialization, every coupling starts at the identity, so every KL-SF model starts as a SparseTSF core.

% ============================
\section{Experiments}\label{sec:exp}
% ============================
The experiments address five questions that follow from the analysis:
\begin{enumerate}[label=(E\arabic*),leftmargin=*,itemsep=1pt]
\item Do the closed-form results hold numerically (\Cref{sec:synthver}, and \Cref{sec:real} for the equivalences)?
\item On real data, which bottleneck dominates, cross-phase leakage or phase dispersion (\Cref{sec:diag})?
\item At a matched parameter budget, does structured cross-phase interaction improve accuracy over the pure DSF baselines, and which matters more, the coupling or the number of terms (\Cref{sec:acc,sec:ablation})?
\item Do the gains persist when the convolutions, normalization, and training settings of the released models are added (\Cref{sec:accB})?
\item How does KL-SF compare with lightweight forecasters outside the decompose-and-share family (\Cref{sec:sota})?
\end{enumerate}
The first experiments use synthetic data, for which the theory gives exact answers. The others use real benchmarks under two protocols: least-squares fitting on seven benchmarks and end-to-end training on six; the comparison with other lightweight forecasters uses end-to-end training only.

\subsection{Verification on synthetic data}\label{sec:synthver}

\begin{table*}[!tp]
\centering
\caption{Synthetic processes S1--S3 (\Cref{sec:synthver}): normalized test MSE and parameter count, with its formula in parentheses. Bold: best per process. $\downarrow$: lower is better.}\label{tab:synthetic}
\small
\begin{tabular}{@{}lrccc@{}}
\toprule
 & & \multicolumn{3}{c}{Normalized test MSE ($\downarrow$)}\\
\cmidrule(l){3-5}
Model & \#Params & S1 & S2 & S3\\
\midrule
Dense reference ($HL$) & 32{,}256 & 0.617 & 0.628 & 0.593\\
Per-phase predictors ($Mnr$) & 1{,}344 & 0.604 & 0.633 & 0.575\\
SparseTSF core, $\F_P$ ($nr$) & 56 & 0.604 & 0.632 & 0.575\\
KL-SF, $K=1$ ($nr+M^2$) & 632 & \textbf{0.558} & \textbf{0.597} & \textbf{0.531}\\
KL-SF, $K=2$ & 1{,}264 & 0.563 & 0.598 & 0.554\\
\midrule
Relative gain of KL-SF ($K=1$) over $\F_P$ & & $-7.6\%$ & $-5.6\%$ & $-7.7\%$\\
\bottomrule
\end{tabular}
\end{table*}

On synthetic data the answer is known in advance. We use it to check two things: whether the closed-form results hold numerically, and whether, on series whose structure we control, the error of a shared forecaster comes from sharing or from missing interaction between phases.

\paragraph{A target with a known answer.}\label{sec:closed} The persistence forecast repeats the last observed value. It is the simplest target that needs information from another phase, and the theory gives its exact error: the SparseTSF class $\F_P$ misses a fraction $1-1/w^2$ of it, whereas one Kronecker term represents it exactly. We computed both errors numerically for $L=336$, $H=96$, and $w\in\{2,4,8,12,24\}$, by least squares for $\F_P$ and by SVD for $\F_{\rm kron}$. Both results hold: the $\F_P$ error is $0.7500$, $0.9375$, $0.9844$, $0.9931$, and $0.9983$, equal to $1-1/w^2$ to four digits, and the Kronecker error is zero up to round-off for every $w$. A shared predictor alone thus fails on this target, and the failure comes only from the missing interaction between phases.

\paragraph{Synthetic processes.}\label{sec:synth} Persistence is an extreme case. To test more realistic series, we generate three processes of length $20{,}000$ that combine a daily seasonal component $s_t$ (two harmonics of period $24$) with an AR(1) component $u_t$ (coefficient $0.97$, innovation scale $0.3$):
\begin{itemize}[leftmargin=*,itemsep=1pt]
\item S1, the basic case: $x_t=s_t+u_t$;
\item S2, phases with different dynamics: $x_t=a_{t\bmod 24}s_t+b_{t\bmod 24}u_t$, with fixed per-phase factors $a_j$ and $b_j$; this is the case most favorable to separate predictors per phase;
\item S3, an additional weekly cycle: $x_t=s_t+0.8\sin(2\pi t/168)+u_t$.
\end{itemize}

\paragraph{Setup and findings.}\label{sec:shareexp} We use $L=336$, $H=96$, $w=24$ ($n=14$, $r=4$), ridge $\lambda=10^{-6}$, windows with stride $4$ and window-mean removal, and a chronological $70/30$ split. We report the test MSE normalized by the variance of the training targets. \Cref{tab:synthetic} points to the same conclusion as the persistence test. Separate predictors per phase, which remove the cost of sharing, do not improve on the shared core, even on S2, where the phases differ by construction. \Cref{prop:share} explains why: sharing costs only the spread of the per-phase optima, which is small here, so per-phase predictors and the shared core differ by at most $0.001$ in test MSE. In contrast, KL-SF, which keeps the shared predictor and adds a small coupling between phases, clearly reduces the error on all three processes, and one Kronecker term is already enough. The dense reference has many more parameters and still performs worse than KL-SF, so a few well-placed coupling parameters matter more than size.

\subsection{Real benchmarks: protocol and equivalences}\label{sec:real}

\paragraph{Data.} We use seven standard benchmarks~\citep{zhou2021informer,wu2021autoformer,lai2018lstnet}: ETTh1, ETTh2, ETTm1, ETTm2, Weather, Electricity, and Traffic, with the splits and normalization of the released code. All models use a look-back of $L=720$ and horizons $H\in\{96,192,336,720\}$, giving $28$ dataset--horizon settings. End-to-end training is too costly on Traffic, so it uses only the other six datasets ($24$ settings); Traffic is evaluated with least-squares fitting only.

\paragraph{Models.} We compare models in two tracks, without modifying the released baselines. Track A contains pure decompose--share--synthesize models: the SparseTSF core and the SWIFT core, which are the released modules with their convolutions switched off, and KL-SF-B, KL-SF-K2, and KL-SF-K8. Track B uses SparseTSF and SWIFT-Linear as released, and KL-SF variants with the same extra components (+ST: the convolution of SparseTSF; +SW: the bias, RevIN~\citep{kim2022revin}, and dropout of SWIFT-Linear). SWIFT-MLP serves as a nonlinear reference. Within each track, models are compared in three budget cells:
\begin{itemize}[leftmargin=*,itemsep=1pt]
\item S, the budget of SparseTSF: KL-SF-B against the SparseTSF core in track A and against SparseTSF in track B.
\item W, at most the budget of SWIFT-Linear plus $1\%$: KL-SF-K8 against the SWIFT core and SWIFT-Linear.
\item light, a budget well below that of SWIFT-Linear: KL-SF-K2 against both cores in track A, and against SparseTSF and SWIFT-Linear in track B.
\end{itemize}
All period-based models use the period of the released SparseTSF scripts ($w=24$ for hourly data and $w=4$ otherwise), except KL-SF-K8, which uses $w=4$ everywhere.

\paragraph{Training.} We use two protocols, least-squares fitting and end-to-end training. Least-squares fitting solves each linear baseline in closed form by ridge regression, and fits KL-SF by alternating least squares (ALS), whose updates have closed-form solutions. For KL-SF, ALS reaches a stationary point that need not be the global optimum (\Cref{app:als}). The ridge strength is chosen on validation data. With a fixed seed for the initialization of the extra terms, this protocol is deterministic, and it measures what each model class can achieve. End-to-end training follows the released scripts: Adam on the mean squared error, at most $30$ epochs with early stopping (patience $5$), and a learning rate that is constant for two epochs and then decays by a factor $0.8$ per epoch. The baselines keep the learning rate and batch size of their scripts (\Cref{app:hparams}). KL-SF is not tuned: it borrows the settings of SparseTSF, or of SWIFT-Linear for the +SW variants. Each configuration is run with five seeds, and we report the test MSE of the checkpoint with the lowest validation loss, averaged over seeds.

\paragraph{Sanity check.} Before comparing accuracy, we check two predictions of the theory. \Cref{cor:matched} says that transforming the phases before the shared predictor and transforming them back after it changes nothing. \Cref{cor:swift} says that the wavelet stage of SWIFT is such a transform, so the SWIFT core is the SparseTSF core with period $2$. In all $28$ settings, the models that these results predict to be identical give the same test MSE up to floating-point round-off: the SparseTSF core with a DCT or a KLT across phases and its inverse, and the SWIFT core and the SparseTSF core with $w=2$. Changing the decomposition changes nothing in practice either.

\paragraph{Statistics.} The KL-SF variants were selected by validation MSE only, in a screening run whose test MSE was recorded but not used. For each comparison, we report the number of settings in which KL-SF beats its reference and the mean relative change in test MSE. For end-to-end training, we add the number of settings with a significant difference over seeds (paired $t$-test, $p<0.05$) and a Wilcoxon signed-rank test over settings, also after Holm correction for the number of comparisons. The four horizons of a dataset share the same series, so the settings are not independent, and the $p$-values over settings are optimistic. We therefore also report the number of datasets on which the mean relative change over the horizons favors KL-SF, and we base our conclusions mainly on these counts and on the counts of settings. With six datasets, a Wilcoxon test over datasets cannot reach $p<0.031$, so we report only this count.

\subsection{Leakage and dispersion on real data}\label{sec:diag}

\begin{figure*}[!tp]
\centering
\includegraphics[width=\textwidth]{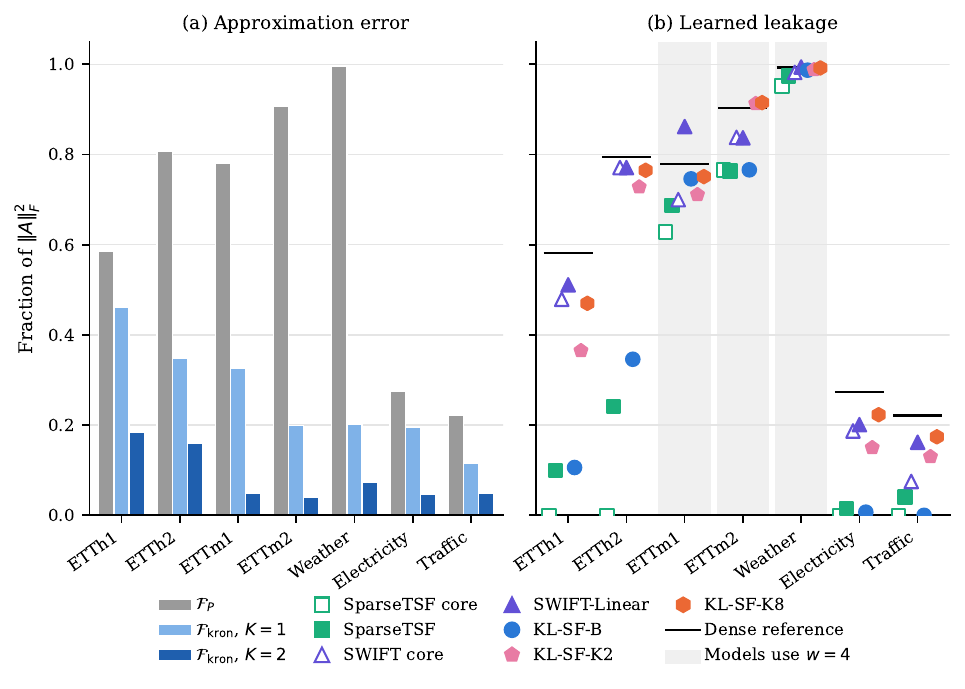}
\caption{Leakage on real data (daily period, $H=96$; $H=144$ on Weather; least-squares fitting), as fractions of $\fro{A}^2$. (a) Error of the dense reference forecaster in the SparseTSF class $\F_P$ and in the Kronecker classes ($\downarrow$). (b) Cross-phase leakage learned by each fitted forecaster; black lines: leakage of the dense reference. Open markers: cores without convolution. Shaded: the models use $w=4$, which differs from the daily period.}\label{fig:diag}
\end{figure*}

The synthetic experiments showed that missing interaction between phases, not sharing, causes most of the error. We now check this on real data. For each benchmark and horizon, we fit a dense forecaster without any structure and measure how much of it the SparseTSF class can represent, and which part of the remainder is leakage or dispersion. The diagnostic uses the daily period $w$, so the horizon is rounded up to whole cycles, $\lceil H/w\rceil w$ (for example, $144$ instead of $96$ on Weather). \Cref{fig:diag}(a) shows $H=96$, and \Cref{tab:diagH} gives the values at all four horizons. On every benchmark and at every horizon, leakage accounts for at least $98\%$ of the error of the SparseTSF class, whereas dispersion stays below $0.014$. Consistent with this, giving each phase its own predictor leaves the test MSE of the SparseTSF core practically unchanged in all $28$ settings (\Cref{sec:ablation}). The Kronecker columns of \Cref{tab:diagH} show how much of this gap KL-SF can close: at $H=96$, one Kronecker term removes about half of it on average, and two terms remove about $85\%$.

From $H=96$ to $H=720$, leakage decreases on six benchmarks, for example from $0.79$ to $0.66$ on ETTh2 and from $0.78$ to $0.56$ on ETTm1. On Traffic it stays near $0.2$. At every horizon, it still accounts for most of the error. Long forecasts need less information from other phases, which matches the smaller gains of KL-SF at long horizons. At the same time, the leakage that remains is harder to capture with one term: one Kronecker term removes $53\%$ of the error at $H=96$ but only $38\%$ at $H=720$, and two terms remove $85\%$ and $75\%$. Long horizons thus benefit more from additional terms.

The same measurement applies to every fitted model, since each is also a matrix: it shows how much interaction between phases the model has actually learned (\Cref{fig:diag}(b); values in \Cref{tab:diagmodels}). This comparison is meaningful on ETTh, Electricity, and Traffic, where the models use the daily period. On ETTm and Weather they use a shorter period, so even the SparseTSF core couples phases of the daily period. The SparseTSF core learns no interaction by construction, and its convolution adds only a little. KL-SF-K2 and KL-SF-K8 learn almost as much as SWIFT-Linear and the dense reference (black lines in \Cref{fig:diag}(b)). KL-SF-B learns at least as much as SparseTSF on ETTh but almost none on Electricity and Traffic, which are also the datasets where it gains least. Models that capture more of the leakage are thus the more accurate ones, as the analysis predicts. The same grouping holds at every horizon (\Cref{tab:diagmodelsH}).

\subsection{Accuracy of pure models (track A)}\label{sec:acc}

\begin{table*}[!tp]
\centering
\caption{Track A, least-squares fitting: test MSE averaged over $H\in\{96,192,336,720\}$, average rank over the $28$ settings among the nine models, and number of settings in which the model is best among the non-dense models. Bold: best non-dense model per dataset. Ties at the shown precision are resolved with more decimals. The second block is SparseTSF, SWIFT-Linear (without bias and dropout), and KL-SF-B +ST, fitted in their linear form. $\downarrow$: lower is better; $\uparrow$: higher is better.}\label{tab:accA}
\footnotesize
\setlength{\tabcolsep}{4pt}
\begin{tabular}{@{}lccccccccc@{}}
\toprule
 & \multicolumn{7}{c}{Test MSE ($\downarrow$)} & & \\
\cmidrule(lr){2-8}
Model & ETTh1 & ETTh2 & ETTm1 & ETTm2 & Weather & Elec. & Traffic & Rank$\downarrow$ & Best$\uparrow$\\
\midrule
SparseTSF core & 0.4131 & 0.3450 & 0.3588 & 0.2502 & 0.2420 & 0.1666 & 0.4151 & 8.86 & 0\\
SWIFT core & 0.4093 & 0.3313 & 0.3566 & 0.2484 & 0.2401 & 0.1627 & 0.4126 & 5.61 & 0\\
KL-SF-B & \textbf{0.4010} & 0.3356 & 0.3576 & 0.2494 & 0.2393 & 0.1654 & 0.4149 & 6.39 & 4\\
KL-SF-K2 & 0.4064 & \textbf{0.3303} & 0.3555 & 0.2483 & 0.2392 & 0.1623 & 0.4106 & 3.64 & 3\\
KL-SF-K8 & 0.4066 & 0.3309 & \textbf{0.3552} & \textbf{0.2481} & 0.2391 & \textbf{0.1619} & \textbf{0.4098} & 2.07 & 18\\
\midrule
SparseTSF & 0.4043 & 0.3381 & 0.3574 & 0.2495 & 0.2404 & 0.1651 & 0.4120 & 6.64 & 0\\
SWIFT-Linear & 0.4115 & 0.3314 & 0.3555 & 0.2483 & \textbf{0.2391} & 0.1621 & 0.4101 & 3.86 & 2\\
KL-SF-B +ST & 0.4046 & 0.3313 & 0.3567 & 0.2492 & 0.2392 & 0.1649 & 0.4121 & 5.29 & 1\\
\midrule
Dense reference & 0.4100 & 0.3306 & 0.3553 & 0.2478 & 0.2392 & 0.1620 & 0.4096 & 2.64 & 0\\
\bottomrule
\end{tabular}
\end{table*}

\begin{table*}[!tp]
\centering
\caption{Track A, least-squares fitting: comparisons within each budget cell over the $28$ settings. Parameters at $H=96$ for $w=24$ / $w=4$ datasets; Cells S, W, and light: budget cells defined in \Cref{sec:real}; --: outside the budget cells. SWIFT-Linear is fitted without bias and dropout. Wins: settings in which KL-SF is better; $\Delta$MSE: mean relative change. $\downarrow$: lower is better; $\uparrow$: higher is better.}\label{tab:cells}
\footnotesize
\begin{tabular}{@{}lllccc@{}}
\toprule
Cell & KL-SF & Reference & Parameters & Wins$\uparrow$ & $\Delta$MSE$\downarrow$\\
\midrule
S & KL-SF-B & SparseTSF core & $145$ vs.\ $120$ / $4{,}325$ vs.\ $4{,}320$ & $28/28$ & $-1.23\%$\\
S & KL-SF-B & SparseTSF & equal & $16/28$ & $-0.19\%$\\
S & KL-SF-B +ST & SparseTSF & $170$ vs.\ $145$ / $4{,}330$ vs.\ $4{,}325$ & $22/28$ & $-0.46\%$\\
W & KL-SF-K8 & SWIFT core & $16{,}448$ vs.\ $17{,}280$ & $26/28$ & $-0.44\%$\\
W & KL-SF-K8 & SWIFT-Linear & $16{,}448$ vs.\ $17{,}292$--$17{,}380$ & $26/28$ & $-0.25\%$\\
light & KL-SF-K2 & SWIFT core & $1{,}392$ / $8{,}672$ vs.\ $17{,}280$ & $26/28$ & $-0.38\%$\\
light & KL-SF-K2 & SWIFT-Linear & $1{,}392$ / $8{,}672$ vs.\ $17{,}292$--$17{,}380$ & $11/28$ & $-0.19\%$\\
light & KL-SF-K2 & SparseTSF & $1{,}392$ / $8{,}672$ vs.\ $145$ / $4{,}325$ & $26/28$ & $-0.84\%$\\
-- & KL-SF-K8 & Dense reference & $16{,}448$ vs.\ $69{,}120$ & $15/28$ & $-0.09\%$\\
\bottomrule
\end{tabular}
\end{table*}

\Cref{tab:params} gives the parameter counts. Within each cell the budgets match: KL-SF-B and SparseTSF have the same count, and KL-SF-K8 stays below the SWIFT core.

\Cref{tab:accA} gives the test MSE of least-squares fitting averaged over the four horizons, \Cref{tab:cells} the comparisons within each budget cell, and \Cref{tab:perH} every horizon. At each budget, the coupled model is better than the corresponding core. KL-SF-B beats the SparseTSF core in all $28$ settings, and KL-SF-K8 beats both the SWIFT core and SWIFT-Linear in $26$ of $28$ with slightly fewer parameters. KL-SF-K8 also has the best average rank of all models, ahead of the dense reference, which has about four times as many parameters. KL-SF-K2, with $8\%$ ($w=24$) or $50\%$ ($w=4$) of the SWIFT budget, beats the SWIFT core in $26$ of $28$ settings.

\begin{table*}[!tp]
\centering
\caption{End-to-end training: comparisons within each budget cell over the $24$ settings. Track and Cell: tracks and budget cells defined in \Cref{sec:real}; --: outside the budget cells. Wins: settings and (setting, seed) pairs; Datasets: datasets on which the mean relative change over the horizons favors KL-SF; $\Delta$MSE: mean relative change; Sig.: settings with a significant win/loss (paired $t$-test over seeds, $p<0.05$); $p$: Wilcoxon signed-rank test over settings; $p_{\rm Holm}$: the same $p$-values after Holm correction for the $11$ comparisons. $\downarrow$: lower is better; $\uparrow$: higher is better.}\label{tab:e2ecmp}
\footnotesize
\setlength{\tabcolsep}{3pt}
\begin{tabular}{@{}lllllcccccc@{}}
\toprule
Track & Cell & KL-SF & Reference & Wins$\uparrow$ & Datasets$\uparrow$ & $\Delta$MSE$\downarrow$ & Sig. & $p$ & $p_{\rm Holm}$\\
\midrule
A & S & KL-SF-B & SparseTSF core & $22/24$, $104/120$ & $5/6$ & $-1.60\%$ & $15/0$ & $4\times10^{-5}$ & $4\times10^{-4}$\\
A & S & KL-SF-B & SparseTSF & $17/24$, $82/120$ & $4/6$ & $-0.27\%$ & $7/1$ & $0.042$ & $0.20$\\
A & W & KL-SF-K8 & SWIFT core & $21/24$, $97/120$ & $6/6$ & $-1.22\%$ & $7/0$ & $3\times10^{-5}$ & $3\times10^{-4}$\\
A & W & KL-SF-K8 & SWIFT-Linear & $11/24$, $55/120$ & $2/6$ & $+0.28\%$ & $4/4$ & $0.32$ & $0.63$\\
A & light & KL-SF-K2 & SWIFT core & $20/24$, $92/120$ & $6/6$ & $-1.04\%$ & $6/0$ & $2\times10^{-4}$ & $0.002$\\
A & light & KL-SF-K2 & SparseTSF & $16/24$, $86/120$ & $5/6$ & $-0.74\%$ & $9/1$ & $0.039$ & $0.20$\\
\midrule
B & S & KL-SF-B +ST & SparseTSF & $16/24$, $77/120$ & $5/6$ & $+0.08\%$ & $5/0$ & $0.46$ & $0.63$\\
B & W & KL-SF-K8 +SW & SWIFT-Linear & $9/24$, $49/120$ & $3/6$ & $+0.43\%$ & $1/6$ & $0.016$ & $0.098$\\
B & light & KL-SF-K2 +SW & SparseTSF & $19/24$, $93/120$ & $5/6$ & $-0.86\%$ & $11/2$ & $0.004$ & $0.035$\\
B & light & KL-SF-K2 +SW & SWIFT-Linear & $5/24$, $31/120$ & $0/6$ & $+0.33\%$ & $0/6$ & $0.006$ & $0.041$\\
B & -- & KL-SF-K8 +SW & SWIFT-MLP & $14/24$, $70/120$ & $3/6$ & $-1.73\%$ & $12/8$ & $0.12$ & $0.36$\\
\bottomrule
\end{tabular}
\end{table*}

The gains are small, about $1\%$ or less on average, but they are consistent, and their size varies with the data. On the datasets where the model period equals the daily period, the gain of KL-SF-B over the SparseTSF core follows the leakage in \Cref{tab:diagH}. It is about $3\%$ on ETTh1 and ETTh2, where leakage is high, and below $1\%$ on Electricity and Traffic, where it is low. Against the full SparseTSF, which spends the same parameters on its convolution, KL-SF-B is better on ETTh and Weather and slightly worse on Electricity and Traffic. The two ways of spending this small budget are thus close, and the output coupling is preferable when leakage is large. The dense reference does not win either: it overfits on ETTh1, which suggests that a structured coupling generalizes better than unconstrained capacity.

End-to-end training confirms these results, and the gains over the cores become larger (\Cref{tab:e2eA,tab:e2ecmp}). KL-SF-B improves on the SparseTSF core in $22$ of $24$ settings, by $1.6\%$ on average, and KL-SF-K8 improves on the SWIFT core in $21$ of $24$, by $1.2\%$. Both differences are significant (Wilcoxon $p<10^{-4}$, and $p<10^{-3}$ after Holm correction). The same holds at the level of datasets: KL-SF-K8 is better than the SWIFT core on all $6$ datasets, and KL-SF-B is better than the SparseTSF core on $5$, all except Electricity. KL-SF-B also beats the released SparseTSF in $17$ of $24$ settings at the same parameter count, although this difference is not significant after Holm correction. It also has a lower average MSE than the SWIFT core on four of the six datasets, with at most a quarter of its parameters. The gains are larger at short horizons: with least-squares fitting, the gain of KL-SF-B over the SparseTSF core falls from $2.1\%$ at $H=96$ to $0.6\%$ at $H=720$ (\Cref{tab:perH}), which matches the decrease of leakage with the horizon. They also vary across datasets as in least-squares fitting: they are largest on ETTh and absent on Electricity, the dataset with the smallest leakage among those trained end-to-end. Finally, without bias, RevIN, and dropout, KL-SF-K8 is statistically on par with the released SWIFT-Linear, which has all three ($p=0.32$).

\subsection{Accuracy with full components (track B)}\label{sec:accB}

\begin{table*}[!tp]
\centering
\caption{Track B, end-to-end training: test MSE averaged over horizons and five seeds, average rank over the $24$ settings among the five linear models, and number of settings in which the model is best among them. Bold: best linear model per dataset. Ties at the shown precision are resolved with more decimals. SWIFT-MLP is a nonlinear reference and is not ranked. $\downarrow$: lower is better; $\uparrow$: higher is better.}\label{tab:e2eB}
\footnotesize
\setlength{\tabcolsep}{4pt}
\begin{tabular}{@{}lcccccccc@{}}
\toprule
 & \multicolumn{6}{c}{Test MSE ($\downarrow$)} & & \\
\cmidrule(lr){2-7}
Model & ETTh1 & ETTh2 & ETTm1 & ETTm2 & Weather & Elec. & Rank$\downarrow$ & Best$\uparrow$\\
\midrule
SparseTSF & 0.4055 & 0.3429 & 0.3628 & 0.2510 & 0.2412 & 0.1653 & 4.08 & 1\\
SWIFT-Linear & 0.4061 & \textbf{0.3358} & \textbf{0.3576} & 0.2487 & 0.2389 & 0.1633 & 2.00 & 9\\
KL-SF-B +ST & \textbf{0.3990} & 0.3426 & 0.3627 & 0.2501 & 0.2404 & 0.1702 & 3.62 & 4\\
KL-SF-K2 +SW & 0.4078 & 0.3383 & 0.3594 & 0.2490 & 0.2393 & 0.1634 & 2.75 & 1\\
KL-SF-K8 +SW & 0.4116 & 0.3390 & 0.3604 & \textbf{0.2487} & \textbf{0.2385} & \textbf{0.1629} & 2.54 & 9\\
\midrule
SWIFT-MLP & 0.4764 & 0.3558 & 0.3591 & 0.2605 & 0.2221 & 0.1597 & -- & --\\
\bottomrule
\end{tabular}
\end{table*}

Track B adds the components of the released code (\Cref{tab:e2eB}). With the SparseTSF convolution, KL-SF-B +ST and SparseTSF are on par ($16$ of $24$ settings, $p=0.46$). This is expected, since the convolution and the coupling both supply cross-phase information, so adding one to the other brings little. KL-SF-K2 +SW, which has the SWIFT components and far fewer parameters than SWIFT-Linear, beats SparseTSF in $19$ of $24$ settings, by $0.9\%$ on average.

Against SWIFT-Linear, KL-SF-K8 +SW does not win: it is better in $9$ of $24$ settings and worse by $0.4\%$ on average. The gap depends on the dataset. On ETTm2, Electricity, and Weather, the two models differ by less than $0.4\%$ on average, and KL-SF-K8 +SW has the lower average on Electricity and Weather. On ETTh1, ETTh2, and ETTm1, it is worse by $0.4$--$2.6\%$ per setting, and the gap is largest at $H=720$ on ETTh1 and ETTh2 (\Cref{tab:sotaH}). The gap does not come from expressivity: KL-SF-K8 +SW reaches a lower validation MSE than SWIFT-Linear in $21$ of $24$ settings (\Cref{tab:valtest}), and with least-squares fitting KL-SF-K8 beats SWIFT-Linear in $26$ of $28$. On these three datasets, the richer coupled model fits the validation split better, but this advantage does not carry over to the test split. Regularization designed for KL-SF, which we did not tune, is the natural next step. The nonlinear SWIFT-MLP is the best model on Weather and Electricity but overfits on ETTh1, ETTh2, and ETTm2. KL-SF-K8 +SW beats it in $14$ of $24$ settings with about a third of its parameters.

\subsection{Comparison with other lightweight forecasters}\label{sec:sota}

\begin{table*}[!tp]
\centering
\caption{Comparison with other lightweight forecasters (end-to-end training): test MSE averaged over horizons and five seeds, and the range of parameter counts over datasets and horizons. Avg.: mean over the six datasets. Rank: average rank over the $24$ settings among the nine models. Bold: best per dataset. $^\dagger$PatchTST/42 as reported by Nie et al.~\citep[Table~3]{nie2023patchtst} ($L=336$, other test windows); not run by us, not ranked, and not marked in bold. $\downarrow$: lower is better.}\label{tab:sota}
\footnotesize
\setlength{\tabcolsep}{3.5pt}
\begin{tabular}{@{}llcccccccc@{}}
\toprule
 & & \multicolumn{7}{c}{Test MSE ($\downarrow$)} & \\
\cmidrule(lr){3-9}
Model & Params & ETTh1 & ETTh2 & ETTm1 & ETTm2 & Weather & Elec. & Avg. & Rank$\downarrow$\\
\midrule
DLinear & 65k--485k & 0.439 & 0.468 & 0.360 & 0.279 & 0.245 & 0.167 & 0.3261 & 8.00\\
FITS & 11k--572k & 0.407 & \textbf{0.334} & \textbf{0.355} & 0.249 & \textbf{0.219} & 0.163 & 0.2879 & 3.25\\
CycleNet & 69k--573k & 0.433 & 0.349 & 0.359 & \textbf{0.248} & 0.238 & \textbf{0.157} & 0.2974 & 4.29\\
\midrule
SparseTSF & 145--32k & 0.405 & 0.343 & 0.363 & 0.251 & 0.241 & 0.165 & 0.2948 & 6.67\\
SWIFT-Linear & 17k--131k & 0.406 & 0.336 & 0.358 & 0.249 & 0.239 & 0.163 & 0.2917 & 3.58\\
\midrule
KL-SF-B & 145--32k & \textbf{0.401} & 0.341 & 0.363 & 0.250 & 0.240 & 0.167 & 0.2937 & 6.08\\
KL-SF-K2 +SW & 1.4k--65k & 0.408 & 0.338 & 0.359 & 0.249 & 0.239 & 0.163 & 0.2929 & 4.50\\
KL-SF-K8 & 16k--127k & 0.409 & 0.335 & 0.362 & 0.249 & 0.240 & 0.162 & 0.2927 & 4.33\\
KL-SF-K8 +SW & 17k--129k & 0.412 & 0.339 & 0.360 & 0.249 & 0.239 & 0.163 & 0.2935 & 4.29\\
\midrule
PatchTST$^\dagger$ & 82k--4.3M & 0.417 & 0.331 & 0.352 & 0.258 & 0.230 & 0.162 & 0.2915 & --\\
\bottomrule
\end{tabular}
\end{table*}

\begin{table*}[!tp]
\centering
\caption{KL-SF against the other lightweight forecasters over the $24$ end-to-end settings. Wins: settings in which KL-SF is better; $\Delta$MSE: mean relative change per setting (negative: KL-SF is better); w/o W.: without Weather. $\downarrow$: lower is better; $\uparrow$: higher is better.}\label{tab:sotacmp}
\footnotesize
\setlength{\tabcolsep}{4pt}
\begin{tabular}{@{}lccccccc@{}}
\toprule
 & \multicolumn{2}{c}{vs.\ DLinear} & \multicolumn{3}{c}{vs.\ FITS} & \multicolumn{2}{c}{vs.\ CycleNet}\\
\cmidrule(lr){2-3}\cmidrule(lr){4-6}\cmidrule(l){7-8}
Model & Wins$\uparrow$ & $\Delta$MSE$\downarrow$ & Wins$\uparrow$ & $\Delta$MSE$\downarrow$ & $\Delta$MSE w/o W.$\downarrow$ & Wins$\uparrow$ & $\Delta$MSE$\downarrow$\\
\midrule
KL-SF-B & $20$ & $-6.6\%$ & $5$ & $+2.8\%$ & $+1.2\%$ & $7$ & $+0.1\%$\\
KL-SF-K2 +SW & $21$ & $-7.2\%$ & $8$ & $+2.2\%$ & $+0.5\%$ & $13$ & $-0.5\%$\\
KL-SF-K8 & $22$ & $-7.2\%$ & $10$ & $+2.2\%$ & $+0.4\%$ & $10$ & $-0.6\%$\\
KL-SF-K8 +SW & $21$ & $-7.1\%$ & $8$ & $+2.3\%$ & $+0.7\%$ & $11$ & $-0.5\%$\\
\bottomrule
\end{tabular}
\end{table*}

\begin{figure*}[!tp]
\centering
\includegraphics[width=0.85\linewidth]{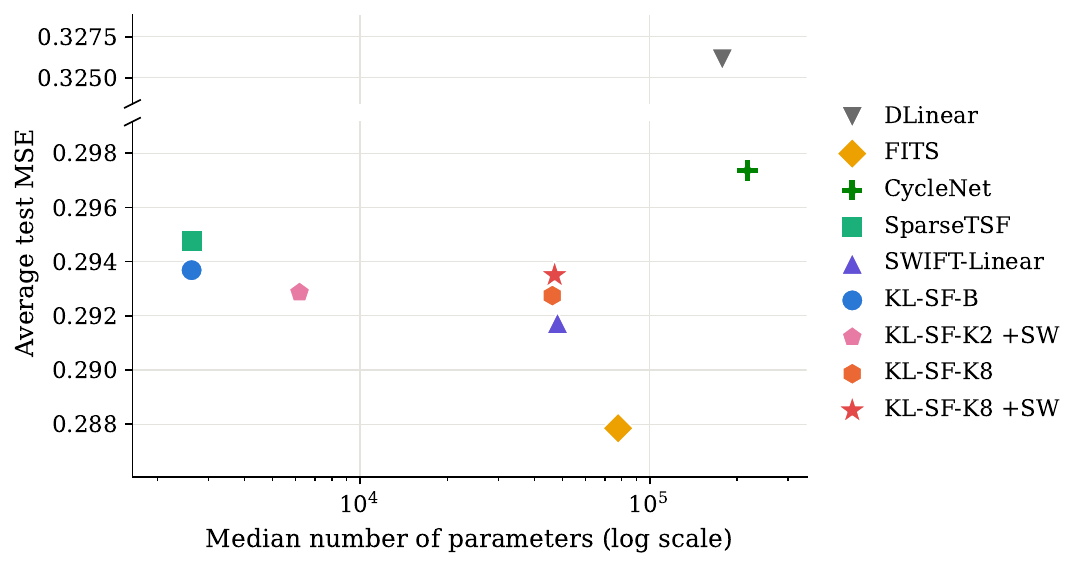}
\caption{Average test MSE over the $24$ end-to-end settings against the median number of parameters. The $y$-axis is broken to show DLinear.}\label{fig:sota}
\end{figure*}

To place KL-SF among lightweight forecasters outside the decompose-and-share family, we also train DLinear~\citep{zeng2023dlinear}, FITS~\citep{xu2024fits}, and the linear variant of CycleNet~\citep{lin2024cyclenet} end-to-end on the same six datasets, with the same splits, normalization, seeds, and test windows. Their modules are imported from the official repositories. All their settings are read from the released scripts: look-back window, learning rate, batch size, number of epochs, early-stopping patience, learning-rate schedule, and model-specific options such as the cut-off frequency of FITS and the cycle length of CycleNet. We use the scripts because the papers refer to the code for these settings. As a result, the look-back windows differ from ours: $336$ for DLinear, $360$ or $720$ for FITS, and $720$ for CycleNet.

\Cref{tab:sota} gives the average test MSE per dataset, \Cref{tab:sotacmp} the comparisons per setting, and \Cref{fig:sota} plots accuracy against size; \Cref{tab:sotaH} gives every setting. All decompose-and-share models lie in a narrow band: their average MSE differs by about $1\%$, although their median sizes differ by more than an order of magnitude. Every KL-SF variant clearly beats DLinear, in $20$ to $22$ of the $24$ settings and by about $7\%$ on average, with up to $525$ times fewer parameters. KL-SF matches CycleNet, whose median size is about $5$ times that of KL-SF-K8 and $80$ times that of KL-SF-B. KL-SF-K8 +SW and KL-SF-K2 +SW win $11$ and $13$ settings against it and are about $0.5\%$ better on average. CycleNet is best on Electricity, where its weekly cycle of $168$ steps fits the data, and KL-SF is better on ETTh1 and ETTh2. FITS is the most accurate model: it is $2.3\%$ better than KL-SF-K8 +SW on average and wins $16$ of the $24$ settings. Most of this gap comes from Weather, where FITS trains a separate model for each channel, with up to $572$k parameters. Without Weather, the gap falls to $0.7\%$. On ETTh1, KL-SF-B gives the best average with at most $925$ parameters. For reference, \Cref{tab:sota} also lists the results reported for the Transformer PatchTST~\citep{nie2023patchtst}, which we did not run. Its average is close to that of the decompose-and-share models, with $82$k to $4.3$M parameters and a latency up to $1{,}400$ times higher on Electricity (\Cref{sec:cost}). KL-SF does not set a new state of the art, but it reaches the accuracy of models that are one to two orders of magnitude larger.

\begin{table*}[!tp]
\centering
\caption{Ablation comparisons under both protocols. Wins: settings in which the first model is better; $\Delta$MSE: mean relative change; $p$: Wilcoxon signed-rank test over the $24$ end-to-end settings. $\downarrow$: lower is better; $\uparrow$: higher is better.}\label{tab:ablcmp}
\footnotesize
\setlength{\tabcolsep}{4pt}
\begin{tabular}{@{}llccccc@{}}
\toprule
 & & \multicolumn{2}{c}{Least-squares fitting} & \multicolumn{3}{c}{End-to-end}\\
\cmidrule(lr){3-4}\cmidrule(l){5-7}
Model & Reference & Wins$\uparrow$ & $\Delta$MSE$\downarrow$ & Wins$\uparrow$ & $\Delta$MSE$\downarrow$ & $p$\\
\midrule
KL-SF-banded & SparseTSF core & $27/28$ & $-0.66\%$ & $23/24$ & $-1.15\%$ & $5\times10^{-6}$\\
KL-SF-B & SparseTSF core & $28/28$ & $-1.23\%$ & $22/24$ & $-1.60\%$ & $4\times10^{-5}$\\
KL-SF-R1 & SparseTSF core & $28/28$ & $-1.18\%$ & $17/24$ & $-0.82\%$ & $0.029$\\
KL-SF-full & SparseTSF core & $28/28$ & $-1.49\%$ & $23/24$ & $-1.76\%$ & $1\times10^{-6}$\\
\midrule
KL-SF-B & KL-SF-banded & $24/28$ & $-0.59\%$ & $17/24$ & $-0.46\%$ & $0.027$\\
KL-SF-B & KL-SF-R1 & $8/28$ & $-0.06\%$ & $18/24$ & $-0.76\%$ & $0.003$\\
KL-SF-full & KL-SF-B & $23/28$ & $-0.26\%$ & $13/24$ & $-0.16\%$ & $0.88$\\
\midrule
KL-SF-K2 & KL-SF-full & $24/28$ & $-0.39\%$ & $16/24$ & $-0.31\%$ & $0.14$\\
KL-SF-K8 & KL-SF-full & $24/28$ & $-0.45\%$ & $19/24$ & $-0.48\%$ & $0.008$\\
\bottomrule
\end{tabular}
\end{table*}

\subsection{Computational cost}\label{sec:cost}

\begin{figure*}[!tp]
\centering
\includegraphics[width=\textwidth]{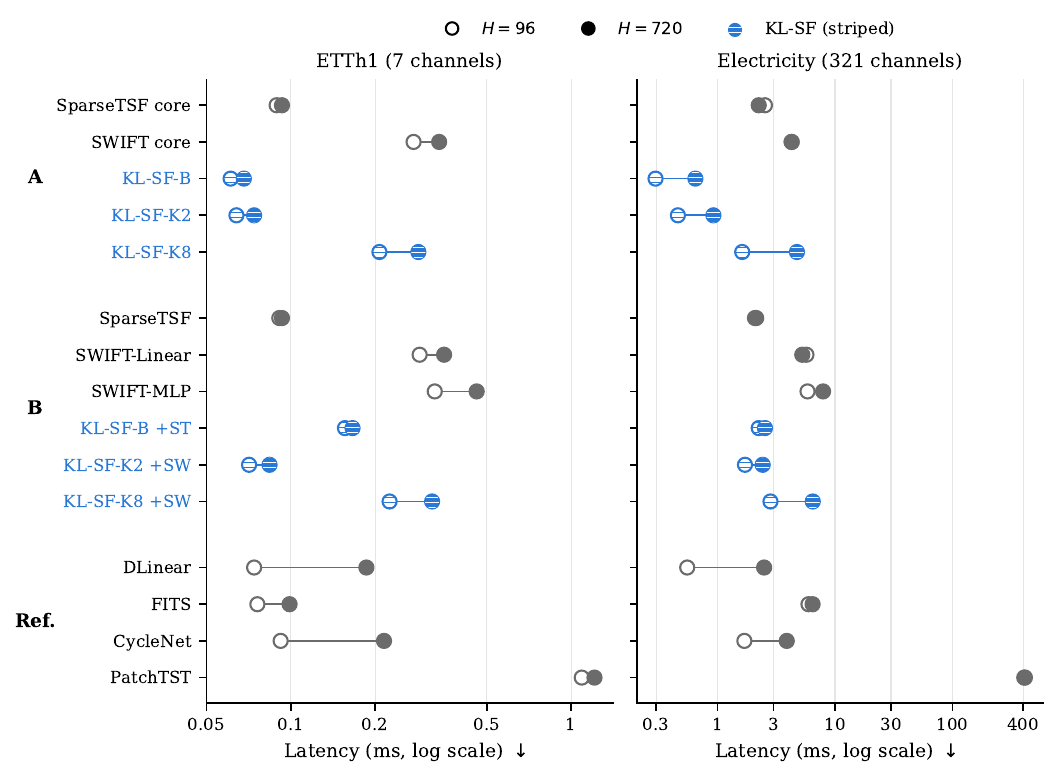}
\caption{CPU inference latency of one forecast of all channels (median over $200$ calls, batch $1$, one CPU thread; log scale, $\downarrow$). Open markers: $H=96$; filled markers: $H=720$; blue: KL-SF. The reference models use their released look-back windows.}\label{fig:latency}
\end{figure*}

\Cref{fig:latency} shows the CPU inference latency of all models (values in \Cref{tab:latency}), measured on one CPU thread of the machine used for training. \Cref{tab:cost} gives the MACs per forecast and the training time per epoch. KL-SF-B is the fastest model in all four cases: $0.06$--$0.07$\,ms on ETTh1 and $0.3$--$0.65$\,ms on Electricity. On Electricity it is three to seven times faster than SparseTSF with the same number of parameters, because its coupling acts on the $H$ outputs, whereas the SparseTSF convolution runs over the whole window of every channel. KL-SF-K8 +SW is faster than SWIFT-Linear except on Electricity at $H=720$. Among the reference models, DLinear and CycleNet stay below $4$\,ms, FITS needs about $6$\,ms on Electricity, and PatchTST about $410$\,ms, $600$ to $1{,}400$ times more than KL-SF-B. All decompose-and-share models forecast the $321$ Electricity channels in less than $8$\,ms on one thread. In MACs, KL-SF-B costs about the same as SparseTSF in both tracks; KL-SF-K8 and KL-SF-K8 +SW are the most expensive linear models, with about twice the MACs of the SWIFT core and $1.3$ to $2$ times those of SWIFT-Linear. The largest model, SWIFT-MLP, needs fewer than $0.8$ million MACs per channel.

\subsection{Ablation studies}\label{sec:ablation}

%{\color{blue}\Cref{tab:abl} varies the coupling at $K=1$ (exact fitting). Every coupling beats the SparseTSF core, in the order banded ($27/28$, $-0.66\%$), rank-one ($-1.18\%$), broadcast ($-1.23\%$), and full ($-1.49\%$, all $28/28$). At the same budget, KL-SF-B beats KL-SF-banded in $24$ of $28$ settings ($-0.59\%$): global coupling of all per-phase forecasts is better than coupling of neighboring phases. A full coupling gains only $0.26\%$ more than the broadcast one at $M^2$ instead of $M+1$ coupling parameters ($576$ vs.\ $25$ at $w=24$), whereas adding terms gains more: KL-SF-K2 and KL-SF-K8 beat KL-SF-full in $24$ of $28$ settings ($-0.39\%$ and $-0.45\%$), in line with P5. Per-phase predictors give the same MSE as the SparseTSF core, confirming that sharing costs nothing measurable. End-to-end training gives the same picture. Every coupling beats the SparseTSF core (banded $23/24$, $-1.15\%$; rank-one $17/24$, $-0.82\%$; broadcast $22/24$, $-1.60\%$; full $23/24$, $-1.76\%$). KL-SF-B beats KL-SF-banded in $17$ of $24$ settings ($-0.46\%$, $p=0.027$) and KL-SF-R1 in $18$ ($-0.76\%$). A full coupling does not improve on the broadcast one ($13/24$, $-0.16\%$, $p=0.88$), whereas adding terms helps: KL-SF-K8 beats KL-SF-full in $19$ of $24$ settings ($-0.48\%$, $p=0.008$) and KL-SF-K2 in $16$ ($-0.31\%$).

The ablation isolates the role of the coupling. All variants keep the shared predictor $W$, the period, the training procedure, and a single Kronecker term, and differ only in how the per-phase forecasts are combined: KL-SF-banded mixes neighboring phases, KL-SF-B broadcasts across all phases, KL-SF-R1 uses a rank-one coupling, and KL-SF-full an unrestricted one. They are compared with the SparseTSF core, which has no coupling, and with per-phase predictors, which drop the sharing of $W$ instead. KL-SF-K2 and KL-SF-K8 are also compared with KL-SF-full to see how a larger budget is best spent. \Cref{tab:ablcmp} gives the comparisons under both protocols, and \Cref{tab:abl} the test MSE of least-squares fitting per dataset.

Interaction between phases is what helps: every coupling improves on the SparseTSF core in $27$--$28$ of $28$ settings with least-squares fitting and in $17$--$23$ of $24$ with end-to-end training, whereas per-phase predictors change nothing. The interaction must also be global. At the same budget, KL-SF-B beats KL-SF-banded in $24$ of $28$ settings with least-squares fitting and $17$ of $24$ with end-to-end training ($p=0.027$). This may also explain why KL-SF-B tends to beat the local convolution of SparseTSF (\Cref{sec:acc}). A richer coupling, however, brings little: KL-SF-full uses $576$ coupling parameters instead of $25$ at $w=24$, yet gains only $0.26\%$ over KL-SF-B, and nothing significant with end-to-end training. More terms help more: KL-SF-K8 beats KL-SF-full in $24$ of $28$ and $19$ of $24$ settings ($p=0.008$), as \Cref{cor:kronK} predicts. Both training modes lead to the same conclusion: a good decompose-and-share forecaster needs a small, global coupling, and extra budget is better spent on more terms.

% ============================
\section{Discussion and Limitations}\label{sec:discussion}
% ============================
\paragraph{Answer to the research question.} Within decompose-and-share forecasters, accuracy is limited mainly by how components interact; the choice of decomposition and parameter sharing matter little. On the theory side, changing the basis does not enlarge the model class, matched perfect-reconstruction transforms leave it unchanged, and the wavelet stage of the SWIFT core is equivalent to period-$2$ rearrangement. The error then splits into two parts: phase dispersion, the only cost of sharing, and cross-phase leakage, which a shared predictor cannot remove. The experiments agree. On all seven benchmarks, leakage is far larger than dispersion, and separate predictors per phase bring no gain. Adding a small coupling between phases improves on the cores in almost every setting, under both least-squares fitting and end-to-end training.

\paragraph{Implications for design.} Our results suggest that a decompose-and-share forecaster gains more from letting its components exchange information than from a new decomposition or from separate predictors per component. This costs only a few parameters if the exchange is structured. A dense reference with many more parameters is not better, and a larger budget is better spent on more Kronecker terms than on a richer single coupling. Before a new model is designed, the leakage--dispersion split of a fitted dense reference shows where parameters should go: to coupling if leakage dominates, and to the predictor if dispersion dominates. The convolutions of SparseTSF and SWIFT can be read as partial ways of supplying such interaction. KL-SF-B spends the same budget on a global coupling at the output instead, which helps most where leakage is large, as on ETTh, and least where it is small, as on Electricity and Traffic. Compared with lightweight models outside the family, KL-SF matches CycleNet and comes close to FITS, and KL-SF-B, the smallest variant, has the lowest latency of all models. The remaining gap to FITS on Weather, where FITS fits each channel separately with many more parameters, suggests combining the coupling with channel-specific components.

\paragraph{Limitations.} (1) The theory covers linear, channel-independent models; keeping the coupling with a small nonlinear predictor would extend it to models such as SWIFT-MLP and FEATHer. (2) The gains are small: KL-SF-K8 +SW trails SWIFT-Linear on ETTh1, ETTh2, and ETTm1 despite a lower validation error, and FITS is more accurate on average, mainly on Weather. Shrinking the coupling toward the identity and tuning the training settings, which KL-SF borrows from SparseTSF and SWIFT, may close part of this gap. (3) End-to-end training omits Traffic, and the reference models keep their own look-back windows. PatchTST~\citep{nie2023patchtst} is taken from its paper, and PhaseFormer and TimeBase are not compared; a comparison at a common look-back would complete the picture. (4) Latency is measured on a desktop CPU; measurements on edge devices are left for future work.

\paragraph{Reproducibility.} Least-squares fitting is deterministic for a fixed seed, and end-to-end runs use five fixed seeds and deterministic data loading. All end-to-end runs were performed on a single NVIDIA RTX 3060 Ti GPU, and the latency was measured on one thread of a 12th Gen Intel Core i7-12700F CPU in the same machine. The code and configurations are available in the repository given under Data Availability.

% ============================
\section{Conclusion}\label{sec:conclusion}
% ============================
We introduced a unified view of decompose-and-share forecasters as structured matrices $S(I_M\kron W)E$, which separates three possible limits: the decomposition, parameter sharing, and the interaction between components. This view shows that changing the decomposition does not increase expressivity and that sharing costs little, whereas the missing interaction between phases, measured by cross-phase leakage, is the main source of error. A sum of $K$ Kronecker terms removes this leakage up to the $K$-th singular value of a rearranged target. Based on this analysis, KL-SF keeps one shared predictor and adds a small learnable coupling between phases, with variants matched to the parameter budgets of SparseTSF and SWIFT-Linear.

On real benchmarks, leakage dominates dispersion, and KL-SF improves on the SparseTSF and SWIFT cores under both training protocols. With the components of the released models, it is on par with SparseTSF, and with SWIFT-Linear on three of the six datasets. For lightweight forecasters, the interactions between components that a model supplies matter more than the choice of decomposition. Future work includes extending the analysis to nonlinear predictors and regularizing the coupling on datasets where its validation gains do not carry over to the test set.

\section*{CRediT Authorship Contribution Statement}
\textbf{Hoang-Thang Ta}: Conceptualization, Methodology, Software, Validation, Formal analysis, Investigation, Writing -- Original Draft, Writing -- Review \& Editing, Visualization.

\section*{Declaration of Competing Interest}
The author declares that he has no known competing financial interests or personal relationships that could have appeared to influence the work reported in this paper.

\section*{Compliance with Ethical Standards}
This article does not contain any studies with human participants or animals performed by the author.

\section*{Acknowledgements}
This research was supported by the VNUHCM-University of Information Technology's Scientific Research Support Fund.

\section*{Data Availability}
The benchmark datasets are publicly available. The code and configurations are available at \url{https://github.com/hoangthangta/KL-SF-Forecaster}.

\section*{Declaration of Generative AI and AI-assisted Technologies in the Manuscript Preparation Process}
During the preparation of this work, the author used Claude (Anthropic) in order to edit the manuscript text and to help prepare the plotting scripts and the code documentation. After using this tool, the author carefully reviewed and edited the content as needed and takes full responsibility for the content of the published article.

\bibliographystyle{elsarticle-num-names}
\bibliography{elsarticle-template-num-names}

@inproceedings{lin2024sparsetsf,
  author    = {Lin, Shengsheng and Lin, Weiwei and Wu, Wentai and Chen, Haojun and Yang, Junjie},
  title     = {{SparseTSF: Modeling Long-term Time Series Forecasting with 1k Parameters}},
  booktitle = {Proceedings of the 41st International Conference on Machine Learning (ICML)},
  series    = {Proceedings of Machine Learning Research},
  volume    = {235},
  pages     = {30211--30226},
  publisher = {PMLR},
  year      = {2024}
}

@inproceedings{lin2024cyclenet,
  author    = {Lin, Shengsheng and Lin, Weiwei and Hu, Xinyi and Wu, Wentai and Mo, Ruichao and Zhong, Haocheng},
  title     = {{CycleNet: Enhancing Time Series Forecasting through Modeling Periodic Patterns}},
  booktitle = {Advances in Neural Information Processing Systems (NeurIPS)},
  volume    = {37},
  year      = {2024},
  doi       = {10.52202/079017-3373}
}

@inproceedings{ma2024mixlinear,
  author    = {Ma, Aitian and Luo, Dongsheng and Sha, Mo},
  title     = {{MixLinear: Extreme Low Resource Multivariate Time Series Forecasting with 0.1K Parameters}},
  booktitle = {International Conference on Learning Representations (ICLR)},
  year      = {2026}
}

@misc{xie2025swift,
  author        = {Xie, Wenxuan and Cao, Fanpu},
  title         = {{SWIFT: Mapping Sub-series with Wavelet Decomposition Improves Time Series Forecasting}},
  year          = {2025},
  eprint        = {2501.16178},
  archivePrefix = {arXiv},
  primaryClass  = {cs.LG}
}

@misc{lee2026feather,
  author        = {Lee, Jaehoon and Lee, Seungwoo and Kim, Younghwi and Kim, Dohee and Sim, Sunghyun},
  title         = {{FEATHer: Fourier-Efficient Adaptive Temporal Hierarchy Forecaster for Time-Series Forecasting}},
  year          = {2026},
  eprint        = {2601.11350},
  archivePrefix = {arXiv},
  primaryClass  = {cs.LG}
}

@inproceedings{zeng2023dlinear,
  author    = {Zeng, Ailing and Chen, Muxi and Zhang, Lei and Xu, Qiang},
  title     = {{Are Transformers Effective for Time Series Forecasting?}},
  booktitle = {Proceedings of the AAAI Conference on Artificial Intelligence},
  volume    = {37},
  pages     = {11121--11128},
  year      = {2023},
  doi       = {10.1609/aaai.v37i9.26317}
}

@inproceedings{xu2024fits,
  author    = {Xu, Zhijian and Zeng, Ailing and Xu, Qiang},
  title     = {{FITS: Modeling Time Series with 10k Parameters}},
  booktitle = {International Conference on Learning Representations (ICLR)},
  year      = {2024}
}

@inproceedings{nie2023patchtst,
  author    = {Nie, Yuqi and Nguyen, Nam H. and Sinthong, Phanwadee and Kalagnanam, Jayant},
  title     = {{A Time Series is Worth 64 Words: Long-term Forecasting with Transformers}},
  booktitle = {International Conference on Learning Representations (ICLR)},
  year      = {2023}
}

@inproceedings{murad2025wpmixer,
  author    = {Murad, Md Mahmuddun Nabi and Aktukmak, Mehmet and Yilmaz, Yasin},
  title     = {{WPMixer: Efficient Multi-Resolution Mixing for Long-Term Time Series Forecasting}},
  booktitle = {Proceedings of the AAAI Conference on Artificial Intelligence},
  volume    = {39},
  pages     = {19581--19588},
  year      = {2025},
  doi       = {10.1609/aaai.v39i18.34156}
}

@article{yu2024adawavenet,
  author  = {Yu, Han and Guo, Peikun and Sano, Akane},
  title   = {{AdaWaveNet: Adaptive Wavelet Network for Time Series Analysis}},
  journal = {Transactions on Machine Learning Research},
  year    = {2024}
}

@inproceedings{zhou2021informer,
  author    = {Zhou, Haoyi and Zhang, Shanghang and Peng, Jieqi and Zhang, Shuai and Li, Jianxin and Xiong, Hui and Zhang, Wancai},
  title     = {{Informer: Beyond Efficient Transformer for Long Sequence Time-Series Forecasting}},
  booktitle = {Proceedings of the AAAI Conference on Artificial Intelligence},
  volume    = {35},
  pages     = {11106--11115},
  year      = {2021},
  doi       = {10.1609/aaai.v35i12.17325}
}

@inproceedings{wu2021autoformer,
  author    = {Wu, Haixu and Xu, Jiehui and Wang, Jianmin and Long, Mingsheng},
  title     = {{Autoformer: Decomposition Transformers with Auto-Correlation for Long-Term Series Forecasting}},
  booktitle = {Advances in Neural Information Processing Systems (NeurIPS)},
  volume    = {34},
  pages     = {22419--22430},
  year      = {2021}
}

@inproceedings{zhou2022fedformer,
  author    = {Zhou, Tian and Ma, Ziqing and Wen, Qingsong and Wang, Xue and Sun, Liang and Jin, Rong},
  title     = {{FEDformer: Frequency Enhanced Decomposed Transformer for Long-term Series Forecasting}},
  booktitle = {Proceedings of the 39th International Conference on Machine Learning (ICML)},
  series    = {Proceedings of Machine Learning Research},
  volume    = {162},
  pages     = {27268--27286},
  publisher = {PMLR},
  year      = {2022}
}

@inproceedings{liu2024itransformer,
  author    = {Liu, Yong and Hu, Tengge and Zhang, Haoran and Wu, Haixu and Wang, Shiyu and Ma, Lintao and Long, Mingsheng},
  title     = {{iTransformer: Inverted Transformers Are Effective for Time Series Forecasting}},
  booktitle = {International Conference on Learning Representations (ICLR)},
  year      = {2024}
}

@inproceedings{wu2023timesnet,
  author    = {Wu, Haixu and Hu, Tengge and Liu, Yong and Zhou, Hang and Wang, Jianmin and Long, Mingsheng},
  title     = {{TimesNet: Temporal 2D-Variation Modeling for General Time Series Analysis}},
  booktitle = {International Conference on Learning Representations (ICLR)},
  year      = {2023}
}

@inproceedings{oreshkin2020nbeats,
  author    = {Oreshkin, Boris N. and Carpov, Dmitri and Chapados, Nicolas and Bengio, Yoshua},
  title     = {{N-BEATS: Neural Basis Expansion Analysis for Interpretable Time Series Forecasting}},
  booktitle = {International Conference on Learning Representations (ICLR)},
  year      = {2020}
}

@misc{li2023rlinear,
  author        = {Li, Zhe and Qi, Shiyi and Li, Yiduo and Xu, Zenglin},
  title         = {{Revisiting Long-term Time Series Forecasting: An Investigation on Linear Mapping}},
  year          = {2023},
  eprint        = {2305.10721},
  archivePrefix = {arXiv},
  primaryClass  = {cs.LG}
}

@inproceedings{kim2022revin,
  author    = {Kim, Taesung and Kim, Jinhee and Tae, Yunwon and Park, Cheonbok and Choi, Jang-Ho and Choo, Jaegul},
  title     = {{Reversible Instance Normalization for Accurate Time-Series Forecasting against Distribution Shift}},
  booktitle = {International Conference on Learning Representations (ICLR)},
  year      = {2022}
}

@inproceedings{lai2018lstnet,
  author    = {Lai, Guokun and Chang, Wei-Cheng and Yang, Yiming and Liu, Hanxiao},
  title     = {{Modeling Long- and Short-Term Temporal Patterns with Deep Neural Networks}},
  booktitle = {Proceedings of the 41st International ACM SIGIR Conference on Research and Development in Information Retrieval},
  pages     = {95--104},
  publisher = {ACM},
  year      = {2018},
  doi       = {10.1145/3209978.3210006}
}

@article{li2002filterbank,
  author  = {Li, Ta-Hsin and Hinich, Melvin J.},
  title   = {{A Filter Bank Approach for Modeling and Forecasting Seasonal Patterns}},
  journal = {Technometrics},
  volume  = {44},
  number  = {1},
  pages   = {1--14},
  year    = {2002}
}

@book{vaidyanathan1993multirate,
  author    = {Vaidyanathan, P. P.},
  title     = {{Multirate Systems and Filter Banks}},
  publisher = {Prentice Hall},
  year      = {1993}
}

@book{strang1996wavelets,
  author    = {Strang, Gilbert and Nguyen, Truong},
  title     = {{Wavelets and Filter Banks}},
  publisher = {Wellesley-Cambridge Press},
  year      = {1996}
}

@article{gladyshev1961periodically,
  author  = {Gladyshev, E. G.},
  title   = {{Periodically Correlated Random Sequences}},
  journal = {Soviet Mathematics Doklady},
  volume  = {2},
  pages   = {385--388},
  year    = {1961},
  note    = {English translation of Dokl. Akad. Nauk SSSR 137(5):1026--1029}
}

@article{pagano1978periodic,
  author  = {Pagano, Marcello},
  title   = {{On Periodic and Multiple Autoregressions}},
  journal = {The Annals of Statistics},
  volume  = {6},
  number  = {6},
  pages   = {1310--1317},
  year    = {1978},
  doi     = {10.1214/aos/1176344376}
}

@article{chen2021mar,
  author  = {Chen, Rong and Xiao, Han and Yang, Dan},
  title   = {{Autoregressive Models for Matrix-Valued Time Series}},
  journal = {Journal of Econometrics},
  volume  = {222},
  number  = {1},
  pages   = {539--560},
  year    = {2021},
  doi     = {10.1016/j.jeconom.2020.07.015}
}

@incollection{vanloan1993kron,
  author    = {Van Loan, Charles F. and Pitsianis, Nikos},
  title     = {{Approximation with Kronecker Products}},
  booktitle = {Linear Algebra for Large Scale and Real-Time Applications},
  editor    = {Moonen, Marc S. and Golub, Gene H. and De Moor, Bart L. R.},
  series    = {NATO ASI Series E},
  volume    = {232},
  pages     = {293--314},
  publisher = {Kluwer},
  year      = {1993},
  doi       = {10.1007/978-94-015-8196-7_17}
}

@article{eckart1936approximation,
  author  = {Eckart, Carl and Young, Gale},
  title   = {{The Approximation of One Matrix by Another of Lower Rank}},
  journal = {Psychometrika},
  volume  = {1},
  number  = {3},
  pages   = {211--218},
  year    = {1936}
}

@article{izenman1975rrr,
  author  = {Izenman, Alan Julian},
  title   = {{Reduced-Rank Regression for the Multivariate Linear Model}},
  journal = {Journal of Multivariate Analysis},
  volume  = {5},
  number  = {2},
  pages   = {248--264},
  year    = {1975},
  doi     = {10.1016/0047-259X(75)90042-1}
}

@book{velu1998rrr,
  author    = {Velu, Raja and Reinsel, Gregory C.},
  title     = {{Multivariate Reduced-Rank Regression: Theory and Applications}},
  series    = {Lecture Notes in Statistics},
  volume    = {136},
  publisher = {Springer},
  year      = {1998}
}

@book{horn2013matrix,
  author    = {Horn, Roger A. and Johnson, Charles R.},
  title     = {{Matrix Analysis}},
  edition   = {Second},
  publisher = {Cambridge University Press},
  year      = {2013}
}

@inproceedings{niu2026phaseformer,
  title     = {{PhaseFormer: From Patches to Phases for Efficient and Effective Time Series Forecasting}},
  author    = {Niu, Yiming and Deng, Jinliang and Tong, Yongxin},
  booktitle = {International Conference on Learning Representations (ICLR)},
  year      = {2026}
}

@misc{yeh2025ultrastf,
  author        = {Yeh, Chin-Chia Michael and Fan, Xiran and Jiang, Zhimeng and Fan, Yujie and Chen, Huiyuan and Saini, Uday Singh and Lai, Vivian and Dai, Xin and Wang, Junpeng and Zhuang, Zhongfang and Wang, Liang and Zheng, Yan},
  title         = {{UltraSTF: Ultra-Compact Model for Large-Scale Spatio-Temporal Forecasting}},
  year          = {2025},
  eprint        = {2502.20634},
  archivePrefix = {arXiv},
  primaryClass  = {cs.LG}
}

@inproceedings{huang2025timebase,
  title     = {{TimeBase: The Power of Minimalism in Efficient Long-term Time Series Forecasting}},
  author    = {Huang, Qihe and Zhou, Zhengyang and Yang, Kuo and Yi, Zhongchao and Wang, Xu and Wang, Yang},
  booktitle = {Proceedings of the 42nd International Conference on Machine Learning},
  series    = {Proceedings of Machine Learning Research},
  volume    = {267},
  pages     = {26227--26246},
  year      = {2025}
}

@article{zheng2025dr,
  title   = {{Probabilistic Traffic Forecasting with Dynamic Regression}},
  author  = {Zheng, Vincent Zhihao and Choi, Seongjin and Sun, Lijun},
  journal = {Transportation Science},
  volume  = {59},
  number  = {4},
  pages   = {689--707},
  year    = {2025}
}

@inproceedings{toner2024analysis,
  title     = {{An Analysis of Linear Time Series Forecasting Models}},
  author    = {Toner, William and Darlow, Luke Nicholas},
  booktitle = {Proceedings of the 41st International Conference on Machine Learning},
  series    = {Proceedings of Machine Learning Research},
  volume    = {235},
  pages     = {48404--48427},
  year      = {2024}
}

@article{lin2026sparsetsf,
  title   = {{SparseTSF: Lightweight and Robust Time Series Forecasting via Sparse Modeling}},
  author  = {Lin, Shengsheng and Lin, Weiwei and Wu, Wentai and Chen, Haojun and Chen, C. L. Philip},
  journal = {IEEE Transactions on Pattern Analysis and Machine Intelligence},
  volume  = {48},
  number  = {1},
  pages   = {170--183},
  year    = {2026},
  doi     = {10.1109/TPAMI.2025.3602445}
}

\newpage
\appendix

% ============================
\section{Notation}\label[appendix]{app:notation}
% ============================
\Cref{tab:notation} lists the symbols used in the paper, grouped by topic.

\begin{table*}[!tp]
\centering
\caption{Notation used throughout the paper, grouped by topic.}\label{tab:notation}
\small
\renewcommand{\arraystretch}{1.1}
\begin{tabular}{@{}p{2.4cm}p{3.2cm}p{9.2cm}@{}}
\toprule
Symbol & Space & Meaning\\
\midrule
\multicolumn{3}{@{}l}{\textbf{Forecasting problem}}\\
$L,\;H$ & integers & Look-back length and forecast horizon.\\
$\nrm{\cdot},\;\fro{\cdot}$ & & Euclidean norm (spectral norm for matrices); Frobenius norm.\\
$X,\;Y$ & $\R^L,\;\R^H$ & Mean-removed input window $(x_1,\dots,x_L)^\top$ and future values $(x_{L+1},\dots,x_{L+H})^\top$.\\
$A$ & $\R^{H\times L}$ & Matrix of a linear forecaster, $\widehat Y=AX$. Each model yields a set of such matrices.\\
$A^\star$ & $\R^{H\times L}$ & Target linear forecaster, used to measure what a model class can represent.\\
$\Sigma_X$ & $\R^{L\times L}$ & Second moment $\E[XX^\top]$ of the input.\\
\midrule
\multicolumn{3}{@{}l}{\textbf{DSF operator}}\\
$M,\;n,\;r$ & integers & Number of components (the same for input and output) and input/output length per component.\\
$E,\;E_i$ & $\R^{Mn\times L},\;\R^{n\times L}$ & Analysis map and its $i$-th block; $Z_i=E_iX$ is the input of component $i$.\\
$W$ & $\R^{r\times n}$ & Predictor shared by all components.\\
$S,\;S_i$ & $\R^{H\times Mr},\;\R^{H\times r}$ & Synthesis map and its $i$-th block.\\
$T_i$ & $\R^{r}$ & Target of component $i$ in coefficient space.\\
$\F(\Ecal,\mathcal S)$ & sets of $A$ & DSF model class; $\F_{E,S}$ fixes $E,S$.\\
$p,\;q_E,\;q_S$ & integers & Parameter counts of predictor, analysis, and synthesis.\\
\midrule
\multicolumn{3}{@{}l}{\textbf{Periodic rearrangement}}\\
$w$ & integer & Period; for periodic rearrangement $M=w$, $n=L/w$, $r=H/w$. Components (phases) are indexed by $i,j$ and positions within a phase by $a,b$.\\
$P_{\rm in},\,P_{\rm out}$ & $\{0,1\}^{L\times L}$, $\{0,1\}^{H\times H}$ & Periodic rearrangements of input and output, both permutation matrices.\\
$\widetilde A,\;\widetilde A_{ij}$ & $\R^{H\times L},\;\R^{r\times n}$ & Phase-block form of $A$; block $\widetilde A_{ij}$ maps input phase $j$ to output phase $i$.\\
$A_P,\;\widetilde A_P$ & $\R^{H\times L}$ & SparseTSF core $P_{\rm out}^\top(I_w\kron W)P_{\rm in}$ and its phase-block form $I_w\kron W$.\\
$\F_P$ & sets of $A$ & SparseTSF core class, $\F_P=\F_P^{(w)}$.\\
\midrule
\multicolumn{3}{@{}l}{\textbf{KL-SF coupling}}\\
$G,\,G_\ell$; $U,V$ & $\R^{M\times M}$ & Cross-phase coupling $G=VU$ (one coupling $G_\ell$ per Kronecker term); input and output phase mixing.\\
$\F_{\rm kron},\;\F_{\rm kron}^{(K)}$ & sets of $A$ & Kronecker-lifted classes with one and $K$ terms.\\
$K$ & integer & Number of Kronecker terms $G_\ell\kron W_\ell$, $\ell=1,\dots,K$.\\
$c,\;v$ & $\R,\;\R^{M}$ & Parameters of the broadcast coupling $G=cI+\mathbf 1v^\top$.\\
$q$ & integer & Rank of a low-rank predictor $W_\ell=B_\ell A_\ell$, $B_\ell\in\R^{r\times q}$, $A_\ell\in\R^{q\times n}$.\\
$D,\;k$ & $\R^{M\times M}$, integer & Low-rank part of $G=I+D$ and its rank bound, $\rank D\le k$.\\
$G_1,\;G_2$ & $\R^{M_1\times M_1},\;\R^{M_2\times M_2}$ & Kronecker factors of $G=G_1\kron G_2$ when $M=M_1M_2$.\\
\midrule
\multicolumn{3}{@{}l}{\textbf{Cost of sharing}}\\
$\Sigma_i,\;C_i$ & $\R^{n\times n},\;\R^{r\times n}$ & Moments $\E[Z_iZ_i^\top]$ and $\E[T_iZ_i^\top]$ of component $i$.\\
$W_i^\star,\;\overline W$ & $\R^{r\times n}$ & Best private and best shared predictor.\\
$\mathcal R_i(W),\;\Delta(W)$ & $\R_{\ge0}$ & Risk on component $i$; excess risk caused by sharing.\\
\bottomrule
\end{tabular}
\end{table*}

% ============================
\section{Proofs}\label[appendix]{app:proofs}
% ============================

\paragraph{Notation reminder.} All symbols are those of \Cref{tab:notation}. A forecaster is $\widehat Y=AX$ with $A\in\R^{H\times L}$; a DSF operator is $A=S(I_M\kron W)E$ with analysis $E\in\R^{Mn\times L}$, stacked as $E=[E_1;\dots;E_M]$ with $E_i\in\R^{n\times L}$, shared predictor $W\in\R^{r\times n}$, and synthesis $S\in\R^{H\times Mr}$. For a period $w$ ($M=w$, $n=L/w$, $r=H/w$), $P_{\rm in}$ and $P_{\rm out}$ are the periodic rearrangements, $\widetilde A=P_{\rm out}AP_{\rm in}^\top$ is the phase-block form, and $\widetilde A_{ij}\in\R^{r\times n}$ is the block from input phase $j$ to output phase $i$. $\F_P$ is the SparseTSF core class $\{P_{\rm out}^\top(I_w\kron W)P_{\rm in}\}$, and $\F_{\rm kron}$ is the class $\{P_{\rm out}^\top(G\kron W)P_{\rm in}\}$.

Two facts are used throughout. First, $P_{\rm in}$ and $P_{\rm out}$ are permutation matrices, hence orthogonal, and the Frobenius norm does not change under multiplication by orthogonal matrices: $\fro{Q_1BQ_2}=\fro{B}$. Second, the Frobenius norm of a block matrix is the sum of the squared norms of its blocks. This appendix gives the proofs of \Cref{sec:theory}, except those of \Cref{cor:matched,cor:swift}, which are short and given in the main text.

\subsection{Proof of \Cref{prop:absorb} (absorption)}\label[appendix]{app:absorb}

\Cref{prop:absorb} states that every DSF operator has rank at most $Mr$, and that with unconstrained $E$ and $S$ (and $r\le n$) every matrix of that rank is a DSF operator.

\begin{proof}
Upper bound. By the rank rule (K2)~\citep{horn2013matrix}, $\rank(I_M\kron W)=M\rank W\le Mr$, because $W$ has only $r$ rows. The rank of a product never exceeds the rank of any factor, so $\rank\big(S(I_M\kron W)E\big)\le Mr$, and trivially also $\le\min(H,L)$. Hence every DSF operator has rank at most $\min(H,L,Mr)$.

Every such matrix is reachable. Let $\rank A=\rho\le\min(H,L,Mr)$. Any matrix of rank $\rho$ factors as $A=SB$ with $S\in\R^{H\times\rho}$ and $B\in\R^{\rho\times L}$, for example from its singular value decomposition. Padding $S$ with zero columns and $B$ with zero rows, we may take $S\in\R^{H\times Mr}$ and $B\in\R^{Mr\times L}$, and split $B=[B_1;\dots;B_M]$ into blocks $B_i\in\R^{r\times L}$. Now choose the predictor $W=[I_r\;\,0]\in\R^{r\times n}$, which keeps the first $r$ of its $n$ inputs and is well defined because $r\le n$, and choose the analysis blocks $E_i=[B_i;\,0]\in\R^{n\times L}$. Then $WE_i=B_i$ for every $i$, so $(I_M\kron W)E=[WE_1;\dots;WE_M]=B$ and $S(I_M\kron W)E=SB=A$.
\end{proof}
In this construction, the whole forecaster is stored in $E$ and $S$, and the shared predictor only selects rows. This is why unconstrained transforms make sharing meaningless and must be replaced by structured ones.

\subsection{Proof of \Cref{thm:leak} (leakage and dispersion)}\label[appendix]{app:leak}
\begin{proof}
Every $A\in\F_P$ has the form $A=P_{\rm out}^\top(I_w\kron W)P_{\rm in}$, so $P_{\rm out}AP_{\rm in}^\top=I_w\kron W$. Multiplying the error by the two permutations does not change its norm:
\[
\fro{A^\star-A}^2=\fro{P_{\rm out}(A^\star-A)P_{\rm in}^\top}^2=\fro{\widetilde A-I_w\kron W}^2 .
\]
The matrix $I_w\kron W$ has the block $W$ on the diagonal and zero blocks elsewhere. Summing the squared norms block by block therefore gives
\[
\fro{A^\star-A}^2=\sum_{i\neq j}\fro{\widetilde A_{ij}}^2+\sum_{i=1}^{w}\fro{\widetilde A_{ii}-W}^2 .
\]
The first sum does not depend on $W$: no shared or per-phase predictor can reduce it, because the model has no off-diagonal blocks. The second sum is a convex quadratic in $W$ with gradient $2\sum_i(W-\widetilde A_{ii})$, which vanishes at $W=\overline A=\frac1w\sum_i\widetilde A_{ii}$. Substituting $W=\overline A$ gives \Cref{eq:leak}.

For square orthogonal $E$ and $S$, the same argument applies with $\widetilde A=S^\top A^\star E^\top$, since $\fro{A^\star-S(I_M\kron W)E}=\fro{S^\top A^\star E^\top-I_M\kron W}$.
\end{proof}

\subsection{Proof of \Cref{ex:persist} (rank-one cross-phase targets)}\label[appendix]{app:persist}
We prove a slightly more general statement. Let $A^\star=c\,e_L^\top$ with $c\in\R^H$, so that every forecast is a multiple of the last observation, $\hat x_{L+h}=c_hx_L$, and let $c^{(i)}\in\R^r$ collect the entries of $c$ that belong to output phase $i$, that is, $c^{(i)}_a=c_{i+(a-1)w}$. Then
\begin{equation}\label{eq:rank1loss}
\frac{\min_{A\in\F_P}\fro{A^\star-A}^2}{\fro{A^\star}^2}=1-\frac{\nrm{c^{(w)}}^2}{w\,\nrm{c}^2}\;\ge\;1-\frac1w ,
\end{equation}
with equality $1-1/w^2$ for persistence ($c=\mathbf 1_H$).

\begin{proof}
Locate the target. By \Cref{eq:perm}, time step $t=j+(b-1)w$ is position $b$ of input phase $j$, so the last step $L=nw$ is position $n$ of input phase $w$. The only nonzero column of $A^\star$ is therefore in the input-phase-$w$ blocks: $\widetilde A_{iw}=c^{(i)}e_n^\top$ for every output phase $i$, and all other blocks are zero.

Leakage. The off-diagonal nonzero blocks are $\widetilde A_{iw}$ with $i\neq w$, so the leakage is $\sum_{i\neq w}\nrm{c^{(i)}}^2=\nrm{c}^2-\nrm{c^{(w)}}^2$.

Dispersion. The only nonzero diagonal block is $\widetilde A_{ww}=c^{(w)}e_n^\top$, so the mean diagonal block is $\overline A=\widetilde A_{ww}/w$. The block $\widetilde A_{ww}$ differs from the mean by $(1-1/w)\widetilde A_{ww}$, and each of the other $w-1$ diagonal blocks, which are zero, differs from it by $\widetilde A_{ww}/w$. The dispersion is therefore
\[
\nrm{c^{(w)}}^2\Big[\Big(1-\frac1w\Big)^2+\frac{w-1}{w^2}\Big]=\nrm{c^{(w)}}^2\,\frac{w-1}{w}.
\]

Total. Adding the two terms (\Cref{thm:leak}) gives $\nrm{c}^2-\nrm{c^{(w)}}^2/w$; dividing by $\fro{A^\star}^2=\nrm{c}^2$ gives \Cref{eq:rank1loss}. The bound follows from $\nrm{c^{(w)}}\le\nrm{c}$. For persistence, every $c^{(i)}=\mathbf 1_r$, so $\nrm{c^{(w)}}^2=r$, $\nrm{c}^2=wr$, and the ratio is $1-1/w^2$, of which the leakage accounts for $1-1/w$.
\end{proof}

The same family contains the optimal AR(1) forecast $c_h=\phi^h$. Its phase vectors $c^{(i)}=\phi^i(1,\phi^w,\dots,\phi^{(r-1)w})^\top$ are all multiples of one vector, so every nonzero row of $\mathcal R(\widetilde A)$ is a multiple of the same row, $\mathcal R(\widetilde A)$ has rank one, and $\F_{\rm kron}$ represents the forecast exactly (\Cref{thm:kron}). For $0<\phi\le1$, the last phase carries the smallest share of the energy, $\nrm{c^{(w)}}^2\le\nrm{c}^2/w$, so by \Cref{eq:rank1loss} $\F_P$ loses at least $1-1/w^2$ of the energy, more than $99.8\%$ for $w=24$.

\begin{remark}[Window-mean removal]\label{rem:revin}
With window-mean removal, the level of the window is supplied by the normalization, and the core must represent only $c\,(e_L-\mathbf 1_L/L)^\top$. Subtracting $\mathbf 1_L/L$ changes every entry of the target by at most $1/L$ in relative terms, so the error in \Cref{eq:rank1loss} changes only slightly. For persistence with $L=720$ and $w=24$, a direct computation gives a relative error of $0.99832$ instead of $0.99826$.
\end{remark}

\subsection{Proofs of \Cref{thm:kron} and \Cref{cor:kronK} (Kronecker lifting)}\label[appendix]{app:kron}
\begin{proof}[Proof of \Cref{thm:kron}]
The class. With $E=(U\kron I_n)P_{\rm in}$ and $S=P_{\rm out}^\top(V\kron I_r)$, \Cref{eq:mix} shows that the model is $P_{\rm out}^\top(G\kron W)P_{\rm in}$ with $G=VU$. Taking $U=I$ and $V=G$ shows that every $G\in\R^{M\times M}$ is reachable, so the class is $\F_{\rm kron}$; taking $G=I$ shows $\F_P\subseteq\F_{\rm kron}$.

The error. As in \Cref{app:leak}, $\fro{A^\star-A}^2=\fro{\widetilde A-G\kron W}^2$. Block $(i,j)$ of $G\kron W$ is $G_{ij}W$, so
\[
\begin{aligned}
\fro{\widetilde A-G\kron W}^2&=\sum_{i,j}\fro{\widetilde A_{ij}-G_{ij}W}^2\\
&=\sum_{i,j}\nrm{\vect(\widetilde A_{ij})-G_{ij}\vect(W)}^2 .
\end{aligned}
\]
The right-hand side compares, row by row, the matrix $\mathcal R(\widetilde A)$, whose row $(i,j)$ is $\vect(\widetilde A_{ij})^\top$, with the matrix whose row $(i,j)$ is $G_{ij}\vect(W)^\top$, that is, with the outer product $\vect(G)\vect(W)^\top$. Hence
\[
\fro{\widetilde A-G\kron W}^2=\fro{\mathcal R(\widetilde A)-\vect(G)\vect(W)^\top}^2 .
\]
As $G$ and $W$ vary, $\vect(G)\vect(W)^\top$ ranges over all matrices of rank at most one in $\R^{M^2\times rn}$. By the Eckart--Young theorem~\citep{eckart1936approximation}, the best such approximation is $\sigma_1u_1v_1^\top$, with error $\sum_{k\ge2}\sigma_k^2$ (see also~\citep{vanloan1993kron}).

Strict inclusion. For persistence, $\widetilde A_{ij}=\mathbf 1_re_n^\top$ if $j=w$ and $0$ otherwise, so $\widetilde A=(\mathbf 1_Me_M^\top)\kron(\mathbf 1_re_n^\top)\in\F_{\rm kron}$, whereas its error in $\F_P$ is $1-1/w^2>0$ (\Cref{app:persist}).
\end{proof}

\begin{proof}[Proof of \Cref{cor:kronK}]
The error. The argument above applies term by term:
\[
\begin{aligned}
&\fro{\widetilde A-\textstyle\sum_\ell G_\ell\kron W_\ell}^2\\
&\quad=\fro{\mathcal R(\widetilde A)-\textstyle\sum_\ell\vect(G_\ell)\vect(W_\ell)^\top}^2 .
\end{aligned}
\]
A sum of $K$ outer products ranges over all matrices of rank at most $K$, so by Eckart--Young the minimum is $\sum_{k>K}\sigma_k^2$, attained by the $K$ leading singular triplets.

The DSF form. Stack the $K$ predictors into $W'=[W_1;\dots;W_K]\in\R^{Kr\times n}$. Applied to every phase, $I_M\kron W'$ produces, for each phase, the $K$ forecasts $W_1Z_j,\dots,W_KZ_j$. The matrix $e_\ell^\top\kron I_r\in\R^{r\times Kr}$ selects the $\ell$-th of them, $(e_\ell^\top\kron I_r)W'=W_\ell$. By (K1),
\[
\begin{aligned}
&\big(G_\ell\kron(e_\ell^\top\kron I_r)\big)(I_M\kron W')\\
&\quad=G_\ell\kron\big((e_\ell^\top\kron I_r)W'\big)=G_\ell\kron W_\ell .
\end{aligned}
\]
Summing over $\ell$ and applying $P_{\rm out}^\top$ shows that the model is a DSF operator with analysis $P_{\rm in}$, the single shared predictor $W'$, and synthesis $S=P_{\rm out}^\top\sum_\ell\big(G_\ell\kron e_\ell^\top\kron I_r\big)$.
\end{proof}

\subsection{Proof of \Cref{prop:share} (price of sharing)}\label[appendix]{app:share}
Recall the setting of \Cref{sec:sharecost}: $E$ and $S$ are fixed, component $i$ has input $Z_i=E_iX\in\R^n$ and target $T_i\in\R^r$, $\mathcal R_i(W)=\E\nrm{T_i-WZ_i}^2$, $\Sigma_i=\E[Z_iZ_i^\top]\succ0$, $C_i=\E[T_iZ_i^\top]$, and $W_i^\star=C_i\Sigma_i^{-1}$ is the best private predictor of component $i$.

\begin{proof}
Split the error. Adding and subtracting the private optimum gives $T_i-WZ_i=\varepsilon_i+B_iZ_i$, with $\varepsilon_i=T_i-W_i^\star Z_i$, the error that even the best private predictor makes, and $B_i=W_i^\star-W$. Expanding the square,
\[
\mathcal R_i(W)=\E\nrm{\varepsilon_i}^2+2\,\E[\varepsilon_i^\top B_iZ_i]+\E\nrm{B_iZ_i}^2 .
\]

The cross term vanishes. Using $a^\top Bz=\tr(B\,za^\top)$,
\[
\begin{gathered}
\E[\varepsilon_i^\top B_iZ_i]=\tr\big(B_i\,\E[Z_i\varepsilon_i^\top]\big),\\
\E[Z_i\varepsilon_i^\top]=C_i^\top-\Sigma_iW_i^{\star\top}=0,
\end{gathered}
\]
because $W_i^\star\Sigma_i=C_i$: the residual of the best private predictor is uncorrelated with its input.

The quadratic term. $\E\nrm{B_iZ_i}^2=\tr(B_i\Sigma_iB_i^\top)=\fro{B_i\Sigma_i^{1/2}}^2$. Since $\E\nrm{\varepsilon_i}^2=\mathcal R_i(W_i^\star)$, summing over $i$ gives \Cref{eq:share}.

The best shared predictor. $\Delta(W)$ is a convex quadratic with gradient $2\sum_i(W-W_i^\star)\Sigma_i$; setting it to zero gives $\overline W=\big(\sum_iW_i^\star\Sigma_i\big)\big(\sum_i\Sigma_i\big)^{-1}$. For the empirical risks, replace every expectation by a sample average; each step remains valid.
\end{proof}

Two consequences make the result concrete. First, since $\lambda_{\min}(\Sigma)\fro{B}^2\le\tr(B\Sigma B^\top)\le\lambda_{\max}(\Sigma)\fro{B}^2$,
\[
\begin{aligned}
\textstyle\sum_i\lambda_{\min}(\Sigma_i)\fro{\overline W-W_i^\star}^2&\le\Delta(\overline W)\\
&\le\textstyle\sum_i\lambda_{\max}(\Sigma_i)\fro{\overline W-W_i^\star}^2 ,
\end{aligned}
\]
so the cost of sharing is the spread of the private optima, weighted by the input energy of each component. Second, in the scalar case $n=r=1$, component $i$ is a regression $T_i\approx\beta_iZ_i$ with input variance $\sigma_i^2$. Then $W_i^\star=\beta_i$, the shared optimum is the variance-weighted mean $\overline\beta=\sum_i\sigma_i^2\beta_i/\sum_i\sigma_i^2$, and $\Delta(\overline\beta)=\sum_i\sigma_i^2(\beta_i-\overline\beta)^2$ is a weighted variance of the slopes. Sharing is cheap when the slopes are similar, or when the components with differing slopes carry little energy.

% ============================
\section{Extensions and parameter counts}\label[appendix]{app:extparam}
% ============================

\subsection{Interpretation and extensions of Kronecker lifting}\label[appendix]{app:ext}
In KL-SF, the phase-block form is $\widetilde A=G\kron W$: the scalar $G_{ij}$ is a learned weight from input phase $j$ to output phase $i$, and all phase pairs share one predictor $W$. SparseTSF is the fixed choice $G=I$. In terms of \Cref{thm:kron}, the energy $\sigma_1^2$ is what one predictor with phase-dependent gains can capture, and $\sum_{k\ge2}\sigma_k^2$ requires further terms.
\begin{remark}\label{rem:ext}
The construction extends in four directions.
(a) Sums $\sum_{\ell=1}^{K}G_\ell\kron W_\ell$ cover every $\widetilde A$ with $\rank\mathcal R(\widetilde A)\le K$ (\Cref{cor:kronK}). They interpolate between SparseTSF ($K=1$, $G_1=I$) and the dense reference ($K=\min(M^2,rn)$); KL-SF-K2 and KL-SF-K8 use $K=2$ and $K=8$.
(b) Polyphase matrices with memory, $U(z)=\sum_{m=0}^{d}U_mz^{-m}$ of order $d$, give block-Toeplitz couplings. Because the delay acts along cycles, $W$ no longer commutes with the mixing, and \Cref{cor:matched} no longer applies.
(c) Structured couplings trade richness for parameters: the broadcast coupling $G=cI+\mathbf 1v^\top$ (KL-SF-B) costs $M+1$ parameters and contains both $I$ and persistence; the low-rank coupling $G=I+D$ with $\rank D\le k$ costs $2Mk$ (KL-SF-R1 uses $k=1$); the banded Toeplitz coupling costs $2\lfloor w/2\rfloor+1$.
(d) For a composite period $M=M_1M_2$, for example $96=24\times4$ for 15-minute data, the factored coupling $G=G_1\kron G_2$ costs $M_1^2+M_2^2$ and couples phases hierarchically: $G_1$ across hours and $G_2$ across quarter-hours within an hour.
\end{remark}
In matrix form, with the window arranged as $Z\in\R^{M\times n}$ (row $j$ is phase $j$, columns are cycles) and the horizon as $T\in\R^{M\times r}$, KL-SF reads $\widehat T=GZW^\top$. This is the matrix autoregressive model of~\citep{chen2021mar} applied to a univariate series folded along its period, with a rectangular right factor; alternating least squares and nearest-Kronecker-product projection are standard estimators for it.

\subsection{Parameter complexity}\label[appendix]{app:param}
A shared model has one predictor of $p$ parameters and transforms $E$ and $S$ of $q_E+q_S$ parameters, so it has $p+q_E+q_S$ parameters. An unshared model uses a separate predictor for each of the $M$ components and has $Mp+q_E+q_S$. The relative saving therefore tends to $1$ as $M$ grows only if $q_E+q_S=o(Mp)$, that is, only if the transforms are much cheaper than the predictors they replace. \Cref{tab:param} splits the parameters of each structure into these two parts.

All single-term KL-SF variants keep the predictor of the SparseTSF core ($p=nr$) and differ only in the cost of the coupling. In the example, KL-SF-B and KL-SF-banded add $25$ parameters to the core, exactly the taps of the SparseTSF convolution, so all three have the same budget. Full coupling adds $M^2=576$, more than the predictor itself. These costs depend only on $M$, not on $L$ or $H$, so their share of the parameters shrinks as the horizon grows. Multi-term variants pay for a predictor and a coupling in every term. KL-SF-K2 costs about ten times the core, and KL-SF-K8 uses rank-$q$ predictors, with $q$ the largest rank that keeps it within the SWIFT budget $LH/4$: $q=10$ at $H=96$ and $q=44$ at $H=720$ ($126{,}848$ against $129{,}600$ parameters). For full coupling, the effective number of parameters is one less than listed, since $G\kron W=(aG)\kron(W/a)$ for any $a\neq0$.

\begin{table*}[!tp]
\centering
\caption{Parameters of the predictor and of the transforms for each structure. Example: total for $w=M=24$ and $nr=120$ ($L=720$, $H=96$); for KL-SF-K8, $w=4$ and $q=10$. Factored coupling uses $M=M_1M_2$, and polyphase mixing has order $d$ (\Cref{rem:ext}(b)). $p$: parameters of the shared predictor; $q_E+q_S$: parameters of the analysis and synthesis transforms; --: structure not used in the experiments.}\label{tab:param}
\small
\begin{tabular}{@{}llllr@{}}
\toprule
Structure & Model & Predictor $p$ & Transforms $q_E+q_S$ & Example\\
\midrule
Unshared predictors & per-phase & $Mnr$ & $0$ & 2{,}880\\
Periodic core & SparseTSF core & $nr$ & $0$ & 120\\
\quad + input convolution & SparseTSF & $nr$ & $2\lfloor w/2\rfloor+1$ & 145\\
Haar + shared predictor & SWIFT core & $LH/4$ & $0$ & 17{,}280\\
Broadcast coupling & KL-SF-B & $nr$ & $M+1$ & 145\\
Banded coupling & KL-SF-banded & $nr$ & $2\lfloor w/2\rfloor+1$ & 145\\
Rank-$k$ coupling & KL-SF-R1 ($k=1$) & $nr$ & $2Mk$ & 168\\
Full coupling & KL-SF-full & $nr$ & $M^2$ & 696\\
Factored coupling & -- & $nr$ & $M_1^2+M_2^2$ & --\\
Polyphase mixing & -- & $nr$ & $M^2(d+1)$ & --\\
$K$ full-rank terms & KL-SF-K2 & $Knr$ & $KM^2$ & 1{,}392\\
$K$ rank-$q$ terms & KL-SF-K8 & $Kq(n+r)$ & $KM^2$ & 16{,}448\\
\bottomrule
\end{tabular}
\end{table*}

\begin{table*}[!tp]
\centering
\caption{Number of parameters at $H=96$ / $H=720$ ($L=720$), excluding RevIN. The released period is $w=24$ on ETTh, Electricity, and Traffic and $w=4$ on ETTm and Weather. Ranges: the kernel size $\kappa$ of SWIFT-Linear and the hidden size of SWIFT-MLP depend on the dataset.}\label{tab:params}
\footnotesize
\begin{tabular}{@{}llcc@{}}
\toprule
Track & Model & $w=24$ datasets & $w=4$ datasets\\
\midrule
\multirow{5}{*}{A} & SparseTSF core & 120 / 900 & 4{,}320 / 32{,}400\\
 & SWIFT core & 17{,}280 / 129{,}600 & 17{,}280 / 129{,}600\\
 & KL-SF-B & 145 / 925 & 4{,}325 / 32{,}405\\
 & KL-SF-K2 & 1{,}392 / 2{,}952 & 8{,}672 / 64{,}832\\
 & KL-SF-K8 & 16{,}448 / 126{,}848 & 16{,}448 / 126{,}848\\
\midrule
\multirow{6}{*}{B} & SparseTSF & 145 / 925 & 4{,}325 / 32{,}405\\
 & SWIFT-Linear & 17{,}340--17{,}428 / 129{,}972--130{,}060 & 17{,}340--17{,}428 / 129{,}972--130{,}060\\
 & SWIFT-MLP & 52{,}412--52{,}500 / 369{,}524--369{,}612 & 52{,}412--52{,}500 / 369{,}524--369{,}612\\
 & KL-SF-B +ST & 170 / 950 & 4{,}330 / 32{,}410\\
 & KL-SF-K2 +SW & 1{,}400 / 3{,}012 & 8{,}720 / 65{,}192\\
 & KL-SF-K8 +SW & 16{,}640 / 128{,}288 & 16{,}640 / 128{,}288\\
\midrule
\multirow{3}{*}{Ablation} & KL-SF-banded & 145 / 925 & 4{,}325 / 32{,}405\\
 & KL-SF-R1 & 168 / 948 & 4{,}328 / 32{,}408\\
 & KL-SF-full & 696 / 1{,}476 & 4{,}336 / 32{,}416\\
\bottomrule
\end{tabular}
\end{table*}

%A shared model with a predictor of $p$ parameters and transforms of $q_E$ and $q_S$ parameters has $p+q_E+q_S$ parameters, against $Mp+q_E+q_S$ for an unshared one. The relative saving therefore tends to $1$ as $M$ grows only if $q_E+q_S=o(Mp)$, that is, only if the transforms are much cheaper than the predictors they replace. For the transforms in this paper, with $p=nr$:
%\begin{itemize}[leftmargin=*,itemsep=1pt]
%\item the periodic core has $q_E+q_S=0$;
%\item full coupling has $M^2$ (effective dimension $nr+M^2-1$, since $G\kron W=(aG)\kron(W/a)$ for any $a\neq0$);
%\item broadcast coupling has $M+1$, banded coupling $2\lfloor w/2\rfloor+1$, and low-rank coupling $G=I+D$ with $\rank D\le k$ has $2Mk$;
%\item Kronecker-factored coupling for $M=M_1M_2$ has $M_1^2+M_2^2$, and polyphase mixing of order $d$ (\Cref{rem:ext}(b)) has $M^2(d+1)$;
%\item a sum of $K$ terms costs $K(nr+M^2)$ with full-rank predictors and $K\big(q(n+r)+M^2\big)$ with rank-$q$ predictors.
%\end{itemize}
%With $w=M=24$ and $nr=120$ ($L=720$, $H=96$), full coupling ($M^2=576$) dominates the parameter budget, whereas broadcast coupling costs $25$, exactly the taps of the SparseTSF convolution. For KL-SF-K8 ($w=4$, $n=180$), the SWIFT budget $LH/4=17{,}280$ at $H=96$ ($r=24$) allows $q=10$, that is $8(10\cdot204+16)=16{,}448$ parameters, and the budget $129{,}600$ at $H=720$ ($r=180$) allows $q=44$, that is $126{,}848$ parameters.

% ============================
\section{Details of the least-squares fitting}\label[appendix]{app:als}
% ============================
\Cref{alg:als} fits KL-SF by alternating least squares. It takes the training windows arranged by phase, $Z^{(s)}\in\R^{M\times n}$, and their targets $T^{(s)}\in\R^{M\times r}$, and proceeds as follows.
\begin{enumerate}[label=(\arabic*),leftmargin=*,itemsep=1pt]
\item Initialize. The first coupling starts at $G_1=I$, so the first term is initially the SparseTSF core; the other terms start from small random values.
\item Isolate one term. Each sweep visits the terms one at a time. For term $\ell$, the forecasts of all other terms are subtracted from the targets, giving the residual $R^{(s)}$ that this term must explain.
\item Fit the predictor. With $G_\ell$ fixed, $W_\ell$ is fitted to the residual by ridge regression. This is the SparseTSF regression applied to phase-mixed inputs, followed by a rank-$q$ projection for KL-SF-K8.
\item Fit the coupling. With $W_\ell$ fixed, $G_\ell$ is fitted by regressing the residual of each output phase on the $M$ per-phase forecasts $W_\ell Z^{(s)}_j$, a small problem with at most $M^2$ unknowns.
\item Repeat. Sweeps continue until the training objective stops decreasing. The ridge strength $\lambda$ is chosen on the validation split.
\end{enumerate}

\begin{algorithm*}[!tp]
\caption{ALS for the Kronecker-lifted shared forecaster}\label{alg:als}
\KwIn{phase-arranged inputs $Z^{(s)}\in\R^{M\times n}$, targets $T^{(s)}\in\R^{M\times r}$, $s=1,\dots,N$; number of terms $K$; ridge $\lambda$; predictor set $\mathcal W$ (all matrices, or rank-$q$ for KL-SF-K8) and coupling set $\mathcal G$}
Initialize $G_1\leftarrow I$; $G_\ell,W_\ell\leftarrow$ small random for $\ell>1$\;
\Repeat{converged}{
 \For{$\ell=1,\dots,K$}{
  $R^{(s)}\leftarrow T^{(s)}-\sum_{m\neq \ell}G_mZ^{(s)}W_m^\top$ \tcp*{residual target}
  $W_\ell\leftarrow\argmin_{W\in\mathcal W}\sum_s\fro{R^{(s)}-(G_\ell Z^{(s)})W^\top}^2+\lambda\fro{W}^2$ \tcp*{shared predictor}
  $G_\ell\leftarrow\argmin_{G\in\mathcal G}\sum_s\fro{R^{(s)}-G\,(Z^{(s)}W_\ell^\top)}^2+\lambda\,\Omega(G)$ \tcp*{phase coupling}
 }
}
\end{algorithm*}

The rest of this section gives the exact form of each update. Each update is a least-squares problem.

\paragraph{Data layout.} For sample $s$, row $j$ of $Z^{(s)}$ is $Z_j^{(s)\top}$, the $n$ inputs of phase $j$. Row $i$ of $T^{(s)}$ and of $R^{(s)}$ holds the $r$ targets of phase $i$. In this layout, the model $P_{\rm out}^\top(G\kron W)P_{\rm in}X$ is written as $GZW^\top$.

\paragraph{Predictor update.} Fix $G_\ell$ and define the mixed inputs $u^{(s)}_i=\sum_jG_{\ell,ij}Z^{(s)}_j\in\R^n$. Output phase $i$ then satisfies $R^{(s)\top}_i\approx W_\ell u^{(s)}_i$. This is the SparseTSF regression with mixed inputs, and its ridge solution $\widehat W$ is the update for a full-rank predictor. For KL-SF-K8, $\mathcal W$ is the set of rank-$q$ matrices, and the update is a reduced-rank regression~\citep{izenman1975rrr,velu1998rrr}. Let $\Sigma_u=\sum_{s,i}u^{(s)}_iu^{(s)\top}_i$, and let $\Psi_q$ hold the top-$q$ eigenvectors of $\widehat W\Sigma_u\widehat W^\top$. Then $W_\ell=\Psi_q\Psi_q^\top\widehat W$, so $B_\ell=\Psi_q$ and $A_\ell=\Psi_q^\top\widehat W$.

\paragraph{Coupling update.} Fix $W_\ell$ and define the per-phase forecasts $Q^{(s)}=Z^{(s)}W_\ell^\top\in\R^{M\times r}$, whose row $j$ is $(W_\ell Z^{(s)}_j)^\top$. Output phase $i$ then satisfies $R^{(s)}_i\approx\sum_jG_{\ell,ij}Q^{(s)}_j$. This regresses the target of phase $i$ on the $M$ per-phase forecasts. The couplings differ only in this update:
\begin{itemize}[leftmargin=*,itemsep=1pt]
\item \textbf{Full} (KL-SF-K2, KL-SF-K8, KL-SF-full). With $\mathcal G=\R^{M\times M}$ and $\Omega(G)=\fro{G}^2$, the update has the closed form $G=\big(\sum_sR^{(s)}Q^{(s)\top}\big)\big(\sum_sQ^{(s)}Q^{(s)\top}+\lambda I\big)^{-1}$.
\item \textbf{Broadcast} (KL-SF-B). With $G=cI+\mathbf 1v^\top$, row $i$ of $GQ^{(s)}$ is $cQ^{(s)}_i+\sum_jv_jQ^{(s)}_j$. The update is a ridge regression with $M+1$ unknowns $(c,v)$.
\item \textbf{Banded} (KL-SF-banded). With $G=I+\Gamma_G$, row $i$ of $\Gamma_GQ^{(s)}$ is $\sum_{|d|\le\lfloor w/2\rfloor}\gamma_dQ^{(s)}_{i+d}$, with zero outside $1,\dots,M$. The update is a ridge regression with $2\lfloor w/2\rfloor+1$ unknowns, initialized at $\gamma=0$.
\item \textbf{Rank-one} (KL-SF-R1). With $G=I+D$, $D$ of rank one, and $\Omega(G)=\fro{D}^2$, the residual satisfies $R-Q\approx DQ$, which is a reduced-rank regression initialized at $D=0$. Let $\widehat D$ be its ridge solution, $\Sigma_Q=\sum_sQ^{(s)}Q^{(s)\top}$, and $\phi$ the top eigenvector of $\widehat D\Sigma_Q\widehat D^\top$. Then $D=\phi\phi^\top\widehat D$.
\end{itemize}

\paragraph{Convergence and cost.} The full, broadcast, and banded updates, and the full-rank predictor update, minimize the penalized objective exactly over their variables. With these updates, the training objective does not increase across sweeps. The reduced-rank updates are exact only when $\lambda=0$. For $\lambda>0$ they are approximations, and the objective may increase slightly. Because the joint problem in $(G_\ell,W_\ell)$ is not convex, ALS reaches a stationary point that depends on the initialization, not necessarily the global optimum. Starting from $G_1=I$ ensures that, with the exact updates, the training objective of KL-SF is never above that of the SparseTSF core. For each term, a sweep costs $O\big(NM(n^2+nr+Mn+Mr)\big)$ to form the normal equations and $O(n^3+M^3)$ to solve them with the full coupling. The structured couplings cost less.

% ============================
\section{Additional experimental details}\label[appendix]{app:expdetails}
% ============================
This appendix gives the settings and the per-setting results behind \Cref{sec:exp}, in the order of the questions (E1)--(E5). Question (E1) needs no further material: the synthetic results and the numerical checks of the equivalences are reported in full in \Cref{sec:synthver,sec:real}.

\subsection{Training settings}\label[appendix]{app:hparams}
All end-to-end runs use the released scripts of SparseTSF (commit 956823c) and SWIFT (commit f1f4be7). What the scripts do not set follows the defaults of their training code: Adam on the mean squared error, at most $30$ epochs with early stopping (patience $5$), and a learning rate that is constant for two epochs and then decays by a factor $0.8$ per epoch. SparseTSF uses the same settings at every horizon: learning rate $0.02$ and batch size $256$ on ETTh1, ETTm1, ETTm2, and Weather, $0.03$ and $256$ on ETTh2, and $0.02$ and $128$ on Electricity. KL-SF and KL-SF-B +ST use these settings, and the +SW variants use those of SWIFT-Linear.

\Cref{tab:hparams} lists the settings of the SWIFT scripts, used for SWIFT-Linear, the SWIFT core, and SWIFT-MLP. The kernel size $\kappa$ of the cross-band convolution differs between datasets, which is why the MACs of the SWIFT models differ between ETTh1 and ETTm1 in \Cref{tab:cost}. SWIFT has a released SWIFT-MLP script only for Electricity and Traffic. On the other datasets, SWIFT-MLP uses the settings of SWIFT-Linear with the hidden sizes of the Electricity script ($128$, $188$, $256$, and $512$ for $H=96$, $192$, $336$, and $720$).

\begin{table*}[!tp]
\centering
\caption{Learning rate / batch size of the released SWIFT scripts per dataset and horizon, with the kernel size $\kappa$ of the cross-band convolution and the dropout rate. $^a$: $\kappa=5$ at $H=192$; $^b$: no dropout at $H=96$; $^c$: no dropout at $H=720$.}\label{tab:hparams}
\footnotesize
\setlength{\tabcolsep}{4pt}
\begin{tabular}{@{}lccccccc@{}}
\toprule
Dataset & $H=96$ & $H=192$ & $H=336$ & $H=720$ & $\kappa$ & Dropout & RevIN\\
\midrule
ETTh1 & 0.02 / 256 & 0.03 / 256 & 0.01 / 128 & 0.03 / 256 & 13 & 0.4 & no\\
ETTh2 & 0.02 / 128 & 0.025 / 256 & 0.003 / 64 & 0.001 / 32 & 13 & 0.1 & no\\
ETTm1 & 0.001 / 64 & 0.005 / 256 & 0.005 / 256 & 0.01 / 256 & 3 & 0.1 & no\\
ETTm2 & 0.01 / 256 & 0.003 / 128 & 0.005 / 128 & 0.005 / 128 & 17$^a$ & 0.02 & no\\
Weather & 0.001 / 16 & 0.001 / 16 & 0.001 / 16 & 0.001 / 16 & 25 & 0.01 & yes\\
Electricity & 0.001 / 4 & 0.001 / 4 & 0.02 / 256 & 0.005 / 16 & 25 & 0.02$^b$ & yes\\
Traffic & 0.01 / 32 & 0.005 / 16 & 0.01 / 16 & 0.01 / 32 & 25 & 0.01$^c$ & yes\\
\bottomrule
\end{tabular}
\end{table*}

\subsection{Leakage and dispersion at every horizon (E2)}\label[appendix]{app:diagH}
\Cref{tab:diagH} gives the diagnostics of \Cref{fig:diag}(a) for all four horizons. Leakage makes up at least $98\%$ of the $\F_P$ error in every row, so the cost of sharing is negligible at every horizon. It is smaller at $H=720$ than at $H=96$ on six benchmarks and stays near $0.2$ on Traffic, and the share of the $\F_P$ error that one Kronecker term removes decreases on average, from $53\%$ at $H=96$ to $38\%$ at $H=720$.

\Cref{tab:diagmodels} gives the leakage learned by each fitted model at $H=96$, and \Cref{tab:diagmodelsH} its average at every horizon over the four datasets on which the models use the daily period. The models keep the same grouping at every horizon: SparseTSF and KL-SF-B learn little interaction between phases, while KL-SF-K2, KL-SF-K8, and the SWIFT models learn most of it. SWIFT-Linear on ETTh2 at $H=720$ is the only outlier: its learned leakage ($0.97$) exceeds that of the dense reference, which raises its average in the last column.

\begin{table*}[!tp]
\centering
\caption{Diagnostics of the dense reference forecaster at every horizon (daily period, fractions of $\fro{A}^2$). $H_d=\lceil H/w\rceil w$ is the horizon used by the diagnostic. Leakage, dispersion, and $\F_P$ error: the terms of \Cref{eq:leak}. Share: leakage divided by the $\F_P$ error. $\F_{\rm kron}$, $K=1$ and $K=2$: error of the best approximation with one and two Kronecker terms (\Cref{eq:kronerr,eq:kronK}). Outside: energy that does not fit the phase grid when the period does not divide the window or the horizon. Daily period $w=24$ on ETTh, Electricity, and Traffic, $96$ on ETTm, and $144$ on Weather.}\label{tab:diagH}
\small
\begin{tabular}{@{}lrrccccccc@{}}
\toprule
Dataset & $H$ & $H_d$ & Leakage & Dispersion & $\F_P$ error & Share & $\F_{\rm kron}$, $K=1$ & $K=2$ & Outside\\
\midrule
ETTh1 & 96 & 96 & 0.582 & 0.004 & 0.586 & 0.993 & 0.461 & 0.184 & 0.000\\
 & 192 & 192 & 0.540 & 0.004 & 0.544 & 0.993 & 0.435 & 0.203 & 0.000\\
 & 336 & 336 & 0.528 & 0.004 & 0.531 & 0.993 & 0.425 & 0.219 & 0.000\\
 & 720 & 720 & 0.532 & 0.003 & 0.535 & 0.993 & 0.426 & 0.244 & 0.000\\
\midrule
ETTh2 & 96 & 96 & 0.794 & 0.013 & 0.807 & 0.983 & 0.347 & 0.159 & 0.000\\
 & 192 & 192 & 0.743 & 0.012 & 0.754 & 0.984 & 0.442 & 0.194 & 0.000\\
 & 336 & 336 & 0.705 & 0.011 & 0.715 & 0.985 & 0.514 & 0.227 & 0.000\\
 & 720 & 720 & 0.664 & 0.009 & 0.673 & 0.987 & 0.605 & 0.285 & 0.000\\
\midrule
ETTm1 & 96 & 96 & 0.779 & 0.002 & 0.780 & 0.998 & 0.325 & 0.049 & 0.018\\
 & 192 & 192 & 0.686 & 0.002 & 0.688 & 0.997 & 0.448 & 0.083 & 0.024\\
 & 336 & 384 & 0.616 & 0.002 & 0.618 & 0.997 & 0.468 & 0.107 & 0.031\\
 & 720 & 768 & 0.556 & 0.002 & 0.558 & 0.997 & 0.408 & 0.118 & 0.044\\
\midrule
ETTm2 & 96 & 96 & 0.903 & 0.004 & 0.906 & 0.996 & 0.199 & 0.039 & 0.021\\
 & 192 & 192 & 0.882 & 0.004 & 0.886 & 0.995 & 0.248 & 0.053 & 0.029\\
 & 336 & 384 & 0.851 & 0.004 & 0.855 & 0.996 & 0.320 & 0.068 & 0.036\\
 & 720 & 768 & 0.808 & 0.003 & 0.812 & 0.996 & 0.384 & 0.081 & 0.054\\
\midrule
Weather & 96 & 144 & 0.993 & 0.002 & 0.995 & 0.998 & 0.202 & 0.073 & 0.000\\
 & 192 & 288 & 0.990 & 0.002 & 0.993 & 0.998 & 0.307 & 0.130 & 0.000\\
 & 336 & 432 & 0.987 & 0.002 & 0.989 & 0.998 & 0.370 & 0.161 & 0.000\\
 & 720 & 720 & 0.980 & 0.002 & 0.982 & 0.998 & 0.420 & 0.142 & 0.000\\
\midrule
Electricity & 96 & 96 & 0.273 & 0.002 & 0.275 & 0.993 & 0.196 & 0.047 & 0.000\\
 & 192 & 192 & 0.229 & 0.002 & 0.231 & 0.993 & 0.161 & 0.047 & 0.000\\
 & 336 & 336 & 0.203 & 0.001 & 0.205 & 0.993 & 0.140 & 0.045 & 0.000\\
 & 720 & 720 & 0.193 & 0.001 & 0.194 & 0.994 & 0.126 & 0.043 & 0.000\\
\midrule
Traffic & 96 & 96 & 0.221 & 0.001 & 0.221 & 0.997 & 0.116 & 0.048 & 0.000\\
 & 192 & 192 & 0.196 & 0.000 & 0.197 & 0.998 & 0.092 & 0.047 & 0.000\\
 & 336 & 336 & 0.194 & 0.000 & 0.195 & 0.998 & 0.081 & 0.043 & 0.000\\
 & 720 & 720 & 0.220 & 0.000 & 0.220 & 0.999 & 0.078 & 0.040 & 0.000\\
\bottomrule
\end{tabular}
\end{table*}

\begin{table*}[!tp]
\centering
\caption{Cross-phase leakage learned by each fitted forecaster (daily period, $H=96$; $H=144$ on Weather; fraction of $\fro{A}^2$ that couples different phases, least-squares fitting). On ETTm and Weather, the models use $w=4$, which differs from the daily period.}\label{tab:diagmodels}
\small
\begin{tabular}{@{}lccccccc@{}}
\toprule
Model & ETTh1 & ETTh2 & ETTm1 & ETTm2 & Weather & Electricity & Traffic\\
\midrule
SWIFT core & 0.479 & 0.771 & 0.700 & 0.838 & 0.982 & 0.187 & 0.075\\
SWIFT-Linear & 0.511 & 0.771 & 0.862 & 0.837 & 0.994 & 0.201 & 0.162\\
SparseTSF core & 0.000 & 0.000 & 0.628 & 0.766 & 0.952 & 0.000 & 0.000\\
SparseTSF & 0.099 & 0.241 & 0.687 & 0.763 & 0.974 & 0.015 & 0.040\\
KL-SF-B & 0.106 & 0.346 & 0.746 & 0.766 & 0.987 & 0.007 & 0.000\\
KL-SF-K2 & 0.365 & 0.728 & 0.711 & 0.913 & 0.988 & 0.150 & 0.130\\
KL-SF-K8 & 0.470 & 0.765 & 0.751 & 0.915 & 0.992 & 0.223 & 0.174\\
\bottomrule
\end{tabular}
\end{table*}

\begin{table*}[!tp]
\centering
\caption{Cross-phase leakage learned by each fitted forecaster at every horizon (least-squares fitting, fraction of $\fro{A}^2$), averaged over ETTh1, ETTh2, Electricity, and Traffic, where all models use the daily period $w=24$. Bold: highest value among the non-dense models. At $H=720$, the value of SWIFT-Linear is raised by ETTh2, where its learned leakage ($0.97$) exceeds that of the dense reference.}\label{tab:diagmodelsH}
\small
\begin{tabular}{@{}lcccc@{}}
\toprule
Model & $H=96$ & $H=192$ & $H=336$ & $H=720$\\
\midrule
Dense reference & 0.467 & 0.427 & 0.407 & 0.402\\
SWIFT core & 0.378 & 0.341 & 0.321 & 0.309\\
SWIFT-Linear & \textbf{0.411} & \textbf{0.374} & \textbf{0.347} & \textbf{0.427}\\
SparseTSF core & 0.000 & 0.000 & 0.000 & 0.000\\
SparseTSF & 0.099 & 0.096 & 0.079 & 0.089\\
KL-SF-B & 0.115 & 0.092 & 0.083 & 0.085\\
KL-SF-K2 & 0.343 & 0.290 & 0.273 & 0.269\\
KL-SF-K8 & 0.408 & 0.359 & 0.340 & 0.325\\
\bottomrule
\end{tabular}
\end{table*}

\subsection{Accuracy per horizon under least-squares fitting (E3)}\label[appendix]{app:perH}
\Cref{tab:perH} gives the test MSE of least-squares fitting for every dataset and horizon; \Cref{tab:accA} reports its averages over the four horizons. A KL-SF variant is the best non-dense model in $26$ of the $28$ settings: KL-SF-K8 in $18$, KL-SF-B in $4$, KL-SF-K2 in $3$, and KL-SF-B +ST in $1$. KL-SF-B is best at every horizon of ETTh1, and KL-SF-K8 at every horizon of ETTm1, ETTm2, Electricity, and Traffic. SWIFT-Linear is best in the remaining $2$ settings, both on Weather, where KL-SF-K8 equals it to four decimals. \Cref{tab:e2eA} gives the averages of end-to-end training in track A, which \Cref{sec:acc} summarizes.

\begin{table*}[!tp]
\centering
\caption{Track A, end-to-end training: test MSE averaged over horizons and five seeds, average rank over the $24$ settings among the five models, and number of settings in which the model is best. Bold: best per dataset. $\downarrow$: lower is better; $\uparrow$: higher is better.}\label{tab:e2eA}
\footnotesize
\setlength{\tabcolsep}{4pt}
\begin{tabular}{@{}lcccccccc@{}}
\toprule
 & \multicolumn{6}{c}{Test MSE ($\downarrow$)} & & \\
\cmidrule(lr){2-7}
Model & ETTh1 & ETTh2 & ETTm1 & ETTm2 & Weather & Elec. & Rank$\downarrow$ & Best$\uparrow$\\
\midrule
SparseTSF core & 0.4155 & 0.3488 & 0.3675 & 0.2533 & 0.2433 & 0.1667 & 4.62 & 0\\
SWIFT core & 0.4230 & 0.3401 & 0.3640 & 0.2503 & 0.2409 & 0.1634 & 3.54 & 2\\
KL-SF-B & \textbf{0.4014} & 0.3410 & 0.3628 & 0.2498 & 0.2400 & 0.1671 & 2.92 & 4\\
KL-SF-K2 & 0.4085 & 0.3373 & 0.3619 & 0.2494 & 0.2399 & 0.1627 & 2.17 & 4\\
KL-SF-K8 & 0.4087 & \textbf{0.3353} & \textbf{0.3615} & \textbf{0.2490} & \textbf{0.2395} & \textbf{0.1624} & 1.75 & 14\\
\bottomrule
\end{tabular}
\end{table*}

\begin{table*}[!tp]
\centering
\caption{Test MSE of least-squares fitting for every dataset and horizon ($L=720$). Dense: dense reference forecaster. Bold: best non-dense model. Ties at the shown precision are resolved with more decimals. $\downarrow$: lower is better.}\label{tab:perH}
\vspace{3pt}
\scriptsize
\setlength{\tabcolsep}{2.5pt}
\begin{tabular}{@{}llccccccccc@{}}
\toprule
 & & \multicolumn{9}{c}{Test MSE ($\downarrow$)}\\
\cmidrule(l){3-11}
 & $H$ & \makecell{SparseTSF\\core} & \makecell{SWIFT\\core} & \makecell{KL-SF\\-B} & \makecell{KL-SF\\-K2} & \makecell{KL-SF\\-K8} & SparseTSF & \makecell{SWIFT\\-Linear} & \makecell{KL-SF\\-B +ST} & Dense\\
\midrule
\multirow{4}{*}{ETTh1} & 96 & 0.3712 & 0.3744 & \textbf{0.3595} & 0.3687 & 0.3707 & 0.3622 & 0.3745 & 0.3614 & 0.3706\\
 & 192 & 0.4150 & 0.4056 & \textbf{0.3991} & 0.4079 & 0.4072 & 0.4024 & 0.4108 & 0.4015 & 0.4071\\
 & 336 & 0.4402 & 0.4322 & \textbf{0.4259} & 0.4270 & 0.4264 & 0.4299 & 0.4342 & 0.4318 & 0.4348\\
 & 720 & 0.4261 & 0.4250 & \textbf{0.4195} & 0.4220 & 0.4219 & 0.4227 & 0.4266 & 0.4238 & 0.4273\\
\midrule
\multirow{4}{*}{ETTh2} & 96 & 0.2932 & 0.2683 & 0.2758 & \textbf{0.2657} & 0.2671 & 0.2818 & 0.2679 & 0.2679 & 0.2668\\
 & 192 & 0.3438 & 0.3292 & 0.3341 & \textbf{0.3278} & 0.3286 & 0.3367 & 0.3290 & 0.3293 & 0.3284\\
 & 336 & 0.3600 & 0.3516 & 0.3547 & \textbf{0.3515} & 0.3517 & 0.3552 & 0.3517 & 0.3522 & 0.3514\\
 & 720 & 0.3829 & 0.3761 & 0.3779 & 0.3761 & 0.3760 & 0.3787 & 0.3769 & \textbf{0.3757} & 0.3760\\
\midrule
\multirow{4}{*}{ETTm1} & 96 & 0.3123 & 0.3086 & 0.3098 & 0.3067 & \textbf{0.3065} & 0.3104 & 0.3068 & 0.3087 & 0.3065\\
 & 192 & 0.3396 & 0.3373 & 0.3385 & 0.3363 & \textbf{0.3359} & 0.3382 & 0.3362 & 0.3375 & 0.3360\\
 & 336 & 0.3674 & 0.3658 & 0.3667 & 0.3650 & \textbf{0.3648} & 0.3663 & 0.3650 & 0.3659 & 0.3649\\
 & 720 & 0.4158 & 0.4146 & 0.4154 & 0.4142 & \textbf{0.4138} & 0.4148 & 0.4141 & 0.4147 & 0.4140\\
\midrule
\multirow{4}{*}{ETTm2} & 96 & 0.1645 & 0.1618 & 0.1631 & 0.1615 & \textbf{0.1612} & 0.1634 & 0.1616 & 0.1628 & 0.1608\\
 & 192 & 0.2176 & 0.2158 & 0.2168 & 0.2156 & \textbf{0.2154} & 0.2169 & 0.2157 & 0.2166 & 0.2151\\
 & 336 & 0.2690 & 0.2676 & 0.2684 & 0.2676 & \textbf{0.2673} & 0.2685 & 0.2675 & 0.2683 & 0.2671\\
 & 720 & 0.3496 & 0.3485 & 0.3491 & 0.3486 & \textbf{0.3484} & 0.3491 & 0.3485 & 0.3490 & 0.3482\\
\midrule
\multirow{4}{*}{Weather} & 96 & 0.1724 & 0.1694 & 0.1681 & 0.1679 & 0.1679 & 0.1701 & \textbf{0.1679} & 0.1680 & 0.1679\\
 & 192 & 0.2147 & 0.2125 & 0.2116 & 0.2115 & 0.2114 & 0.2129 & \textbf{0.2114} & 0.2116 & 0.2115\\
 & 336 & 0.2595 & 0.2579 & 0.2573 & 0.2571 & \textbf{0.2571} & 0.2581 & 0.2571 & 0.2572 & 0.2571\\
 & 720 & 0.3215 & 0.3207 & 0.3202 & 0.3200 & \textbf{0.3200} & 0.3206 & 0.3200 & 0.3201 & 0.3202\\
\midrule
\multirow{4}{*}{Electricity} & 96 & 0.1401 & 0.1342 & 0.1385 & 0.1335 & \textbf{0.1331} & 0.1385 & 0.1333 & 0.1381 & 0.1331\\
 & 192 & 0.1524 & 0.1486 & 0.1513 & 0.1482 & \textbf{0.1478} & 0.1510 & 0.1480 & 0.1508 & 0.1479\\
 & 336 & 0.1675 & 0.1645 & 0.1665 & 0.1642 & \textbf{0.1638} & 0.1661 & 0.1639 & 0.1660 & 0.1639\\
 & 720 & 0.2063 & 0.2036 & 0.2054 & 0.2034 & \textbf{0.2029} & 0.2048 & 0.2031 & 0.2048 & 0.2030\\
\midrule
\multirow{4}{*}{Traffic} & 96 & 0.3928 & 0.3884 & 0.3925 & 0.3860 & \textbf{0.3851} & 0.3891 & 0.3854 & 0.3891 & 0.3847\\
 & 192 & 0.4018 & 0.3989 & 0.4016 & 0.3973 & \textbf{0.3965} & 0.3987 & 0.3967 & 0.3987 & 0.3961\\
 & 336 & 0.4145 & 0.4122 & 0.4143 & 0.4107 & \textbf{0.4097} & 0.4113 & 0.4100 & 0.4114 & 0.4096\\
 & 720 & 0.4513 & 0.4508 & 0.4511 & 0.4485 & \textbf{0.4479} & 0.4490 & 0.4482 & 0.4491 & 0.4479\\
\bottomrule
\end{tabular}
\end{table*}

\subsection{Ablation per dataset (E3)}\label[appendix]{app:abl}
\Cref{tab:abl} gives the test MSE of each coupling at $K=1$ under least-squares fitting, averaged over the horizons; \Cref{tab:ablcmp} in \Cref{sec:ablation} summarizes the comparisons.

\begin{table*}[!tp]
\centering
\caption{Ablation of the coupling at $K=1$ (track A, least-squares fitting): test MSE averaged over horizons. Bold: best per dataset. Ties at the shown precision are resolved with more decimals. $\downarrow$: lower is better.}\label{tab:abl}
\footnotesize
\setlength{\tabcolsep}{4pt}
\begin{tabular}{@{}lccccccc@{}}
\toprule
 & \multicolumn{7}{c}{Test MSE ($\downarrow$)}\\
\cmidrule(l){2-8}
Model & ETTh1 & ETTh2 & ETTm1 & ETTm2 & Weather & Elec. & Traffic\\
\midrule
SparseTSF core & 0.4131 & 0.3450 & 0.3588 & 0.2502 & 0.2420 & 0.1666 & 0.4151\\
KL-SF-banded & 0.4096 & 0.3400 & 0.3582 & 0.2497 & 0.2402 & 0.1658 & 0.4134\\
KL-SF-B & 0.4010 & 0.3356 & 0.3576 & 0.2494 & \textbf{0.2393} & 0.1654 & 0.4149\\
KL-SF-R1 & \textbf{0.4005} & 0.3353 & 0.3575 & 0.2492 & 0.2408 & 0.1655 & 0.4148\\
KL-SF-full & 0.4009 & \textbf{0.3348} & \textbf{0.3569} & \textbf{0.2486} & 0.2393 & \textbf{0.1649} & \textbf{0.4121}\\
Per-phase predictors & 0.4131 & 0.3450 & 0.3588 & 0.2502 & 0.2420 & 0.1666 & 0.4151\\
\bottomrule
\end{tabular}
\end{table*}

\subsection{Validation and test MSE in track B (E4)}\label[appendix]{app:valtest}
All variants were selected by validation MSE. \Cref{tab:valtest} shows, for the largest budget cell, how the validation advantage carries over to the test set. KL-SF-K8 +SW reaches a lower validation MSE than SWIFT-Linear in $21$ of $24$ settings, but a lower test MSE in only $9$, all on ETTm2, Weather, and Electricity. On ETTh1, ETTh2, and ETTm1, the small validation gains do not carry over, so KL-SF-K8 +SW trails SWIFT-Linear slightly on these datasets (\Cref{sec:accB}).

\begin{table*}[!tp]
\centering
\caption{Validation and test MSE of SWIFT-Linear and KL-SF-K8 +SW (end-to-end training, mean of five seeds). Bold: lower value of the pair. Ties at the shown precision are resolved with more decimals. $\downarrow$: lower is better.}\label{tab:valtest}
\footnotesize
\begin{tabular}{@{}lrcccc@{}}
\toprule
 & & \multicolumn{2}{c}{Validation MSE ($\downarrow$)} & \multicolumn{2}{c}{Test MSE ($\downarrow$)}\\
\cmidrule(lr){3-4}\cmidrule(l){5-6}
Dataset & $H$ & SWIFT-Linear & KL-SF-K8 +SW & SWIFT-Linear & KL-SF-K8 +SW\\
\midrule
ETTh1 & 96 & 0.70030 & \textbf{0.69247} & \textbf{0.3663} & 0.3681\\
 & 192 & \textbf{0.94201} & 0.94562 & \textbf{0.3989} & 0.4026\\
 & 336 & 1.19222 & \textbf{1.18829} & \textbf{0.4238} & 0.4291\\
 & 720 & 1.42654 & \textbf{1.41645} & \textbf{0.4355} & 0.4467\\
\midrule
ETTh2 & 96 & 0.20517 & \textbf{0.20417} & \textbf{0.2709} & 0.2730\\
 & 192 & 0.27255 & \textbf{0.26889} & \textbf{0.3332} & 0.3345\\
 & 336 & 0.36386 & \textbf{0.35701} & \textbf{0.3545} & 0.3577\\
 & 720 & 0.61929 & \textbf{0.60106} & \textbf{0.3843} & 0.3907\\
\midrule
ETTm1 & 96 & 0.39004 & \textbf{0.38950} & \textbf{0.3090} & 0.3111\\
 & 192 & 0.50848 & \textbf{0.50599} & \textbf{0.3381} & 0.3414\\
 & 336 & 0.65001 & \textbf{0.64678} & \textbf{0.3674} & 0.3696\\
 & 720 & 0.92911 & \textbf{0.92773} & \textbf{0.4157} & 0.4194\\
\midrule
ETTm2 & 96 & 0.11351 & \textbf{0.11293} & 0.1619 & \textbf{0.1613}\\
 & 192 & 0.15055 & \textbf{0.15025} & \textbf{0.2159} & 0.2164\\
 & 336 & 0.19132 & \textbf{0.19054} & \textbf{0.2676} & 0.2676\\
 & 720 & 0.25861 & \textbf{0.25732} & 0.3495 & \textbf{0.3493}\\
\midrule
Weather & 96 & \textbf{0.40701} & 0.40766 & 0.1673 & \textbf{0.1671}\\
 & 192 & 0.46982 & \textbf{0.46945} & 0.2108 & \textbf{0.2105}\\
 & 336 & 0.53046 & \textbf{0.53032} & 0.2566 & \textbf{0.2563}\\
 & 720 & \textbf{0.61342} & 0.61344 & 0.3209 & \textbf{0.3201}\\
\midrule
Electricity & 96 & 0.11230 & \textbf{0.11224} & 0.1336 & \textbf{0.1334}\\
 & 192 & 0.12475 & \textbf{0.12449} & 0.1487 & \textbf{0.1485}\\
 & 336 & 0.14053 & \textbf{0.14047} & \textbf{0.1650} & 0.1650\\
 & 720 & 0.17354 & \textbf{0.17257} & 0.2061 & \textbf{0.2045}\\
\bottomrule
\end{tabular}
\end{table*}

\subsection{Comparison with other lightweight forecasters per horizon (E5)}\label[appendix]{app:sotaH}
\Cref{tab:sotaH} gives the test MSE of every setting behind \Cref{tab:sota}, averaged over five seeds. FITS is best in $9$ of the $24$ settings, including all of Weather, CycleNet in $8$, including all of Electricity, and DLinear in $2$. A KL-SF variant is best in $4$ settings (KL-SF-B in $3$, all on ETTh1, and KL-SF-K8 in $1$), and SWIFT-Linear in $1$. Where CycleNet is best, it uses $16$ to $850$ times more parameters than KL-SF-B and $4$ to $7$ times more than KL-SF-K8 +SW. FITS varies more in size: where it is best, it ranges from about half to $19$ times the size of KL-SF-K8 +SW, and it is smaller than KL-SF-K8 +SW on ETTm1 at $H=336$ and ETTm2 at $H=720$.

\begin{table*}[!tp]
\centering
\caption{Test MSE per setting of the reference forecasters, the released baselines, and KL-SF (end-to-end training, mean of five seeds). SWIFT-L.: SWIFT-Linear; K2 +SW, K8, and K8 +SW: KL-SF-K2 +SW, KL-SF-K8, and KL-SF-K8 +SW. Bold: best per setting. Ties at the shown precision are resolved with more decimals. $\downarrow$: lower is better.}\label{tab:sotaH}
\footnotesize
\setlength{\tabcolsep}{2.5pt}
\begin{tabular}{@{}lrccccccccc@{}}
\toprule
 & & \multicolumn{9}{c}{Test MSE ($\downarrow$)}\\
\cmidrule(l){3-11}
Dataset & $H$ & DLinear & FITS & CycleNet & SparseTSF & SWIFT-L. & KL-SF-B & K2 +SW & K8 & K8 +SW\\
\midrule
ETTh1 & 96 & 0.384 & 0.372 & 0.382 & 0.364 & 0.366 & \textbf{0.359} & 0.365 & 0.371 & 0.368\\
 & 192 & 0.424 & 0.404 & 0.419 & 0.401 & 0.399 & \textbf{0.398} & 0.399 & 0.407 & 0.403\\
 & 336 & 0.457 & 0.427 & 0.448 & 0.430 & \textbf{0.424} & 0.427 & 0.425 & 0.430 & 0.429\\
 & 720 & 0.490 & 0.424 & 0.483 & 0.426 & 0.435 & \textbf{0.423} & 0.442 & 0.426 & 0.447\\
\midrule
ETTh2 & 96 & 0.295 & 0.271 & 0.275 & 0.286 & 0.271 & 0.279 & 0.273 & \textbf{0.269} & 0.273\\
 & 192 & 0.380 & \textbf{0.331} & 0.334 & 0.342 & 0.333 & 0.337 & 0.332 & 0.334 & 0.335\\
 & 336 & 0.467 & \textbf{0.354} & 0.366 & 0.363 & 0.355 & 0.363 & 0.356 & 0.357 & 0.358\\
 & 720 & 0.729 & \textbf{0.378} & 0.420 & 0.381 & 0.384 & 0.385 & 0.392 & 0.382 & 0.391\\
\midrule
ETTm1 & 96 & \textbf{0.302} & 0.303 & 0.312 & 0.318 & 0.309 & 0.316 & 0.311 & 0.317 & 0.311\\
 & 192 & \textbf{0.336} & 0.337 & 0.343 & 0.343 & 0.338 & 0.346 & 0.340 & 0.344 & 0.341\\
 & 336 & 0.371 & \textbf{0.366} & 0.369 & 0.372 & 0.367 & 0.371 & 0.368 & 0.370 & 0.370\\
 & 720 & 0.432 & 0.415 & \textbf{0.413} & 0.418 & 0.416 & 0.418 & 0.418 & 0.415 & 0.419\\
\midrule
ETTm2 & 96 & 0.168 & 0.162 & \textbf{0.160} & 0.164 & 0.162 & 0.162 & 0.162 & 0.162 & 0.161\\
 & 192 & 0.232 & 0.217 & \textbf{0.214} & 0.218 & 0.216 & 0.217 & 0.216 & 0.216 & 0.216\\
 & 336 & 0.299 & 0.268 & \textbf{0.267} & 0.270 & 0.268 & 0.269 & 0.268 & 0.268 & 0.268\\
 & 720 & 0.416 & \textbf{0.349} & 0.352 & 0.351 & 0.350 & 0.351 & 0.350 & 0.350 & 0.349\\
\midrule
Weather & 96 & 0.175 & \textbf{0.144} & 0.167 & 0.171 & 0.167 & 0.169 & 0.168 & 0.169 & 0.167\\
 & 192 & 0.217 & \textbf{0.187} & 0.209 & 0.213 & 0.211 & 0.212 & 0.211 & 0.212 & 0.210\\
 & 336 & 0.262 & \textbf{0.237} & 0.256 & 0.259 & 0.257 & 0.257 & 0.258 & 0.256 & 0.256\\
 & 720 & 0.325 & \textbf{0.308} & 0.321 & 0.321 & 0.321 & 0.321 & 0.321 & 0.321 & 0.320\\
\midrule
Electricity & 96 & 0.140 & 0.135 & \textbf{0.128} & 0.139 & 0.134 & 0.145 & 0.134 & 0.133 & 0.133\\
 & 192 & 0.154 & 0.149 & \textbf{0.143} & 0.151 & 0.149 & 0.151 & 0.149 & 0.148 & 0.149\\
 & 336 & 0.169 & 0.165 & \textbf{0.160} & 0.166 & 0.165 & 0.167 & 0.165 & 0.164 & 0.165\\
 & 720 & 0.204 & 0.204 & \textbf{0.198} & 0.205 & 0.206 & 0.206 & 0.205 & 0.204 & 0.204\\
\bottomrule
\end{tabular}
\end{table*}

\subsection{Latency, MACs, and training time (E3--E5)}\label[appendix]{app:cost}
\Cref{tab:latency} gives the latency values of \Cref{fig:latency}, and \Cref{tab:cost} the MACs and the training time. The MACs are counted analytically and include the linear parts only (convolutions, linear layers, and the wavelet transforms of SWIFT), not RevIN or activations. Within each track, KL-SF-B costs about the same as SparseTSF, KL-SF-K2 needs about the MACs of SWIFT or fewer, and KL-SF-K8 needs about twice the MACs of the SWIFT core and trains slower. KL-SF-B and the SparseTSF core are the cheapest models, and SWIFT-MLP needs the most MACs. In track B, KL-SF-K2 +SW trains much faster than all other models and needs the fewest MACs on ETTh1 at $H=96$. The training times include data loading and are meant only for comparison between models.

\begin{table*}[!tp]
\centering
\caption{CPU inference latency: median time in milliseconds of one forecast of all channels (batch $1$, one CPU thread, $200$ timed calls after $20$ warm-up calls). A and B: tracks; Ref.: reference models outside the decompose-and-share family, which use their released look-back windows. Bold: fastest. $\downarrow$: lower is better.}\label{tab:latency}
\footnotesize
\begin{tabular}{@{}llcccc@{}}
\toprule
 & & \multicolumn{2}{c}{ETTh1 ($7$ channels), ms $\downarrow$} & \multicolumn{2}{c}{Electricity ($321$ channels), ms $\downarrow$}\\
\cmidrule(lr){3-4}\cmidrule(l){5-6}
 & Model & $H=96$ & $H=720$ & $H=96$ & $H=720$\\
\midrule
\multirow{5}{*}{A} & SparseTSF core & 0.089 & 0.093 & 2.53 & 2.24\\
 & SWIFT core & 0.274 & 0.338 & 4.27 & 4.27\\
 & KL-SF-B & \textbf{0.061} & \textbf{0.068} & \textbf{0.296} & \textbf{0.647}\\
 & KL-SF-K2 & 0.064 & 0.074 & 0.459 & 0.921\\
 & KL-SF-K8 & 0.207 & 0.285 & 1.62 & 4.74\\
\midrule
\multirow{6}{*}{B} & SparseTSF & 0.091 & 0.093 & 2.13 & 2.08\\
 & SWIFT-Linear & 0.288 & 0.352 & 5.71 & 5.26\\
 & SWIFT-MLP & 0.326 & 0.460 & 5.83 & 7.91\\
 & KL-SF-B +ST & 0.156 & 0.166 & 2.24 & 2.53\\
 & KL-SF-K2 +SW & 0.071 & 0.084 & 1.71 & 2.42\\
 & KL-SF-K8 +SW & 0.225 & 0.319 & 2.82 & 6.46\\
\midrule
\multirow{4}{*}{Ref.} & DLinear & 0.074 & 0.186 & 0.551 & 2.49\\
 & FITS & 0.076 & 0.099 & 5.94 & 6.44\\
 & CycleNet & 0.092 & 0.215 & 1.69 & 3.88\\
 & PatchTST & 1.09 & 1.21 & 409 & 414\\
\bottomrule
\end{tabular}
\end{table*}

\begin{table*}[!tp]
\centering
\caption{Computational cost. MACs on ETTh1 ($w=24$) and ETTm1 ($w=4$): thousands of multiply--accumulate operations per forecast of one channel ($L=720$). Training time on ETTh1 and Electricity: seconds per epoch on one RTX 3060 Ti, averaged over horizons and seeds. $\downarrow$: lower is better. Bold: lowest value within each track.}\label{tab:cost}
\footnotesize
\setlength{\tabcolsep}{4pt}
\begin{tabular}{@{}llcccccc@{}}
\toprule
 & & \multicolumn{4}{c}{MACs ($\times10^3$) per channel $\downarrow$} & \multicolumn{2}{c}{Sec./epoch $\downarrow$}\\
\cmidrule(lr){3-6}\cmidrule(l){7-8}
 & & \multicolumn{2}{c}{ETTh1} & \multicolumn{2}{c}{ETTm1} & & \\
\cmidrule(lr){3-4}\cmidrule(lr){5-6}
Track & Model & $H=96$ & $H=720$ & $H=96$ & $H=720$ & ETTh1 & Elec.\\
\midrule
\multirow{5}{*}{A} & SparseTSF core & \textbf{2.9} & \textbf{21.6} & \textbf{17.3} & \textbf{129.6} & \textbf{0.13} & 13.4\\
 & SWIFT core & 36.0 & 260.6 & 36.0 & 260.6 & 0.16 & 18.7\\
 & KL-SF-B & 3.2 & 23.8 & 17.6 & 131.8 & 0.14 & \textbf{12.9}\\
 & KL-SF-K2 & 10.4 & 77.8 & 35.3 & 265.0 & 0.14 & 13.9\\
 & KL-SF-K8 & 68.4 & 529.9 & 68.4 & 529.9 & 0.28 & 23.1\\
\midrule
\multirow{6}{*}{B} & SparseTSF & 20.9 & \textbf{39.6} & \textbf{20.9} & \textbf{133.2} & 0.32 & 33.3\\
 & SWIFT-Linear & 54.7 & 279.4 & 40.3 & 265.0 & 0.29 & 34.1\\
 & SWIFT-MLP & 124.6 & 757.4 & 110.2 & 743.0 & 0.32 & 36.1\\
 & KL-SF-B +ST & 21.2 & 41.8 & 21.2 & 135.4 & 0.33 & 33.2\\
 & KL-SF-K2 +SW & \textbf{10.4} & 77.8 & 35.3 & 265.0 & \textbf{0.16} & \textbf{20.0}\\
 & KL-SF-K8 +SW & 68.4 & 529.9 & 68.4 & 529.9 & 0.31 & 38.0\\
\bottomrule
\end{tabular}
\end{table*}

\end{document}